\pdfoutput=1
\PassOptionsToPackage{table,dvipsnames}{xcolor}
\documentclass{article}
\usepackage[preprint]{en/internvla_a2}   

\usepackage{graphicx}
\usepackage{float}
\usepackage{hyperref}                 
\usepackage{url}
\usepackage[margin=1.25in]{geometry}
\makeatletter
\def\scriptsize{\@setsize\scriptsize{9.6pt}\viiipt\@viiipt}
\makeatother
\AtBeginEnvironment{table}{\linespread{1}\selectfont\renewcommand{\arraystretch}{1.12}\hyphenpenalty=9999\exhyphenpenalty=9999\let\scriptsize\tablefont\let\footnotesize\tablefont\let\tiny\tablefont\let\small\tablefont}
\usepackage{caption}
\DeclareCaptionFont{capfont}{\fontsize{8.5}{10.5}\selectfont}
\usepackage{mathtools}
\usepackage{bm}
\usepackage{wrapfig}
\usepackage{adjustbox}
\usepackage{enumitem}
\usepackage{booktabs}
\usepackage{needspace}
\usepackage{csquotes}
\usepackage{array}
\usepackage{tabularx}
\usepackage{makecell}
\usepackage{xspace}
\usepackage{multirow}
\usepackage{subcaption}
\usepackage{microtype}
\usepackage{colortbl}
\usepackage{pifont}
\usepackage{xurl}

\setcitestyle{numbers,square,citesep={,}}
\usepackage{tikz}
\usetikzlibrary{arrows.meta,positioning,fit,backgrounds,calc,shapes.geometric,shapes.symbols,decorations.pathreplacing}
\usepackage{pgfplots}
\pgfplotsset{compat=1.17}
\usepackage[most]{tcolorbox}
\usepackage{forest}
\usepackage{ragged2e}
\usepackage{placeins}
\newcolumntype{Q}[1]{>{\RaggedRight\arraybackslash}p{#1}}
\newcolumntype{Z}{>{\RaggedRight\arraybackslash}X}
\setlist[itemize]{leftmargin=1.5em, labelsep=0.4em, itemsep=0pt, parsep=0pt, topsep=2pt, partopsep=0pt}
\definecolor{revcyan}{RGB}{0,160,200}
\newcommand{\rev}[1]{#1}

\usepackage{xspace}
\ifdefined\XeTeXrevision
\newfontfamily\figfont{CourierNew}[Path=fonts/, Extension=.ttf, Ligatures=TeX, UprightFont=*-Regular, BoldFont=*-Bold,
  ItalicFont=*-Italic, BoldItalicFont=*-BoldItalic]
\else
\newcommand{\figfont}{\fontfamily{pcr}\selectfont}
\fi
\tikzset{every picture/.append style={execute at begin picture={\figfont\hyphenpenalty=10000\exhyphenpenalty=10000}}}
\definecolor{szero}{RGB}{14,122,110}
\definecolor{sone}{RGB}{43,80,200}
\definecolor{stwo}{RGB}{138,62,201}
\definecolor{inkgray}{RGB}{90,96,108}
\newcommand{\hz}{\,Hz\xspace}
\newcommand{\khz}{\,kHz\xspace}
\newcommand{\cmark}{\ding{51}}
\newcommand{\xmark}{\ding{55}}
\newcommand{\pmark}{$\circ$}
\newcommand{\lead}[1]{\textbf{#1}\ }

\colorlet{viewc}{stwo!75!black}
\colorlet{sumc}{inkgray!85!black}
\newtcolorbox{viewbox}[1][]{enhanced, colback=inkgray!6, colframe=sumc, boxrule=0pt, leftrule=2.4pt,
  arc=0pt, outer arc=0pt, left=6pt, right=6pt, top=3pt, bottom=3pt, fontupper=\small, before skip=8pt, after skip=8pt, #1}
\newcommand{\viewpoint}[2]{\begin{viewbox}\textbf{\textcolor{sumc}{View~#1}}\quad #2\end{viewbox}}

\newcommand{\tabnote}[1]{\par\vspace{2pt}{\scriptsize\noindent #1\par}}

\renewcommand{\tabnote}[1]{\par\vspace{2pt}{\fontsize{6.5}{8}\selectfont\noindent #1\par}}

\usepackage{flafter}


\title{Hierarchical Policy Learning for Dexterous\\Manipulation: Status and Future}
\newcommand{\au}[2]{\mbox{#1\textsuperscript{#2}}}
\newcommand{\af}[2]{\mbox{\textsuperscript{#1}#2}}
\author{%
  {\fontsize{10.5}{15}\selectfont\centering
  \au{Yunsong Zhou}{1,*}, \au{Kailin Li}{1,*}, \au{Xiaosong Jia}{2}, \au{Xuekun Jiang}{1}, \au{Hangxu Liu}{1}, \au{Chaojian Shi}{1},
  \au{Kaipeng Fang}{1}, \au{Jinchuan Shi}{1}, \au{Kaifeng Zhang}{3}, \au{Yunzhe Pan}{4}, \au{Guanqi He}{4}, 
  \au{Letian Wang}{5}, \au{Jianyu Chen}{5}, \au{Lixin Xu}{6}, \au{Hongyang Li}{7}, \au{Dong Wang}{1}, \au{Lue Fan}{8},
  \au{Lixin Yang}{9}, \au{Hongzi Zhu}{9}, \au{Minyi Guo}{9}, \au{Cewu Lu}{9}, \au{Junchi Yan}{9}, \au{Yugang Jiang}{2},
  \au{Zhaoxiang Zhang}{8}, \au{Bin Zhao}{1,10,\textdagger}, \au{Weinan Zhang}{1,9,\textdagger}\endgraf}
  \vskip 8pt
  {\fontsize{8.5}{12}\selectfont\centering\color{black!70}
  \af{1}{Shanghai Artificial Intelligence Laboratory}\quad
  \af{2}{Fudan University}\quad
  \af{3}{Sharpa}\quad
  \af{4}{Wuji Technology}\quad
  \af{5}{RobotEra}\quad
  \af{6}{BrainCo}\quad
  \af{7}{The University of Hong Kong}\quad
  \af{8}{Institute of Automation, Chinese Academy of Sciences}\quad
  \af{9}{Shanghai Jiao Tong University}\quad
  \af{10}{Northwestern Polytechnical University}\endgraf
  \vskip 3pt
  *\,Equal contribution\qquad \textdagger\,Corresponding authors\endgraf}
  \vskip 8pt
  \links{\link{homepage}{sage-physicalai.github.io/dexmanip\_survey.github.io}{https://sage-physicalai.github.io/dexmanip_survey.github.io/}}
}
\date{}

\begin{document}
\raggedbottom
\setlength{\parskip}{5pt}
\setlength{\parfillskip}{0pt plus 0.62\textwidth}
\tolerance=400
\vspace*{-20pt}
\maketitle
{\renewcommand{\thefootnote}{}%
\footnotetext{\textdagger\,Corresponding authors: \href{mailto:bin@nwpu.edu.cn}{bin@nwpu.edu.cn}, \href{mailto:wnzhang@sjtu.edu.cn}{wnzhang@sjtu.edu.cn}}}

\begin{abstract}
Modeled on the human hand, multi-fingered dexterous hands can directly reuse the tools and manipulation strategies designed for human hands, and are therefore regarded as the key end effector for \rev{general-purpose embodied manipulation, whether mounted on humanoid robots or on robot arms}. In recent years, simulation-based reinforcement learning, learning from demonstration, and foundation models such as vision-language-action (VLA) models and \rev{world action models} (WAMs) have each \rev{driven the development of} dexterous manipulation; however, these works act on different levels of the system, and existing surveys have rarely examined them from a system perspective. This survey divides a dexterous manipulation system into System~2 for task decision-making, System~1 for motion generation, and System~0 for contact execution. We review representative methods at each layer and the interfaces linking adjacent layers, then examine how task annotations, motion trajectories and contact data support training at each layer. On this basis, we put forward three views: a dexterous manipulation system should be layered by responsibility and feedback-loop structure, with System~1 and System~0 separated by the interaction-feedback loop and System~2 and System~1 separated by responsibility; the capability bottleneck of dexterous manipulation is moving down from task understanding at the upper layers to contact execution at the lowest layer; and contact data will become the key resource constraining further progress. Finally, we discuss the construction of a reusable contact-execution layer and the corresponding data and evaluation infrastructure, with the aim of informing future research.

\vspace{4pt}\noindent\textbf{Keywords:} dexterous manipulation, multi-fingered hands, hierarchical control, tactile sensing, policy models, embodied data\rev{, vision-language-action models}
\end{abstract}

\section{Introduction}
\label{sec:intro}

With the rapid progress of humanoid robots, robots are moving from structured industrial settings into everyday human environments~\cite{bjorck2025gr00t,he2024omnih2o}. Most tools and objects in human environments are designed around the structure and grasps of the human hand. Parallel-jaw grippers can complete many tasks with dedicated strategies and fixtures, but remain clearly limited in tasks such as in-hand pose adjustment and using human tools. Multi-fingered dexterous hands, modeled on the human hand, can directly reuse human tools and manipulation strategies; they are regarded as the key end effector for \rev{general-purpose embodied manipulation (on humanoids or robot arms)}, and their manipulation capability largely delimits the tasks \rev{embodied robots} can perform~\cite{zhao2026robotic}. Against this background, China has designated intelligent robots, key humanoid components, and embodied intelligence as priority areas~\cite{guowuyuan2017ai,miit2023humanoid,gov2025report}, and low-cost dexterous hands~\cite{shaw2023leap} have let more research groups study dexterous manipulation.

Nevertheless, dexterous manipulation remains a hard problem in robotics, fundamentally because of the complex contact interactions between hand and object. A dexterous hand typically has 6--22 actuated degrees of freedom. During manipulation, the number and locations of hand--object contacts change with relative motion, and a local contact may switch from sticking to sliding. The contact region is often occluded by the hand itself, so contact forces and slip are hard to observe from vision. Meanwhile, dexterous hands differ markedly in kinematics, actuation, and sensing, and data with contact information are scarce. These factors hinder the direct transfer of perception and control algorithms developed for parallel-jaw grippers to dexterous hands, and have led researchers to approach dexterous manipulation from different angles.

\input{en/figures/fig_roadmap}

Over the past decade or so, dexterous manipulation has advanced along roughly four routes (Fig.~\ref{fig:roadmap}); they emerged in succession but still develop in parallel and converge. The first route centers on mechanism design and analytical models: grasp analysis and contact planning provide the basic mathematical description of dexterous manipulation~\cite{carpin2016multi,chavandafle2017sampling}, while compliant underactuated hands use elastic finger structures to conform passively to object surfaces during grasping~\cite{odhner2013compliant}. The second route is represented by reinforcement learning in simulation: with large-scale domain randomization, policies trained only in simulation achieved in-hand reorientation and Rubik's cube solving on a real Shadow Hand~\cite{openai2018dexterous,akkaya2019rubik}, and later work extended this to over two thousand objects~\cite{chen2021system} and to proprioception-only object rotation~\cite{qi2022hand}. The third route is represented by learning from demonstration: low-cost dexterous hands, teleoperation, portable motion capture, and diffusion policies have made learning dexterous skills from human demonstrations viable~\cite{shaw2023leap,qin2023anyteleop,wang2024dexcap,ze20243d}. The fourth route is represented by foundation models: vision-language-action (VLA) models~\cite{bjorck2025gr00t,wen2025dexvla}, \rev{world action models} (WAMs)~\cite{pai2025mimicvideo,yuan2026dextacwam}, and large-scale human videos~\cite{hoque2025egodex,zheng2026egoscale} have greatly expanded the pretraining data of dexterous manipulation models and given them language-instruction capability. Meanwhile, learning-based dexterous-hand controllers have also emerged, converting upper-layer targets such as fingertip keypoints or object poses into joint commands~\cite{yin2025dexteritygen,li2026teledexter}.

Although all these routes have advanced dexterous manipulation, they address problems at different levels. The first two study how fingers control an object through contact, mostly with task-specific methods, such as a reinforcement learning policy that turns a Rubik's cube by a given move sequence. The latter two focus on generating the hand motions a skill requires, and some foundation models can also select and orchestrate skills from language instructions. Real-robot evaluations of existing VLAs and WAMs cover pick-and-place, tool use, and bimanual coordination, but rarely in-hand manipulation. Without a unified layering, methods targeting different levels are often compared directly, and the same term means different things in different works (Appendix~\ref{supp:relation}), so it is hard to tell which layer's capability a result reflects. Existing surveys of dexterous manipulation are mostly organized by timeline or method category~\cite{zhao2026robotic,li2025developments,an2025dexterous,welte2025interactive,weinberg2024survey,shilati2026benchmarking}. VLA models, world models for manipulation, tactile and force-aware learning, and embodied data ecosystems also have dedicated surveys~\cite{shao2025large,wang2026world,shan2026physical,ye2026pyramid}. How a dexterous manipulation system should be layered, what each layer is responsible for, which feedback closes its loop, which data it learns from, and how interfaces between adjacent layers should be defined remain to be systematically examined.

\begin{figure}[tp]
\centering
\begin{adjustbox}{max width=\linewidth}\begin{tikzpicture}[font=\scriptsize,
  layer/.style={draw=#1, fill=#1!6, rounded corners=3pt, line width=0.8pt, minimum height=1.55cm, text width=8.1cm, align=flush left, inner sep=5pt},
  rate/.style={text width=2.9cm, align=flush right, font=\scriptsize},
  ex/.style={text width=4.0cm, align=flush left, font=\scriptsize, text=black!70},
  arr/.style={-{Stealth[length=2.2mm]}, line width=0.7pt}]
\node[layer=stwo] (s2) {\textbf{\textcolor{stwo}{System 2 | task-semantic layer}}\\[2pt]
  \textbf{What task to do}: decompose instructions, sequence skills, preview scenes\\[1pt]
  {\color{black!60}Out: subtasks, object goals or future frames; feedback: scene change / progress\\Data: Internet-scale pretraining}};
\node[layer=sone, below=0.5cm of s2] (s1) {\textbf{\textcolor{sone}{System 1 | motion-policy layer}}\\[2pt]
  \textbf{One skill}: approach pose, contact hand shape, object goal; action chunks, open-loop within chunk\\[1pt]
  {\color{black!60}Out: wrist + finger action chunks; loop: vision + proprioception\\Data: robot demos, human video, sim synthesis}};
\node[layer=szero, below=0.5cm of s1] (s0) {\textbf{\textcolor{szero}{System 0 | contact-execution layer}}\\[2pt]
  Between upper-layer updates: feedback $\to$ finger commands, \textbf{regulating hand--object contact}\\[1pt]
  {\color{black!60}Out: joint torques / high-rate joint targets\\Loop: joints, torques, touch, object state; data: mainly sim + real robot}};
\node[draw=black!45, dashed, rounded corners=3pt, minimum height=0.65cm, text width=8.1cm, align=flush center, inner sep=3pt, below=0.45cm of s0] (hw)
  {Dexterous-hand hardware: mechanism, actuation, tactile + force sensing};
\node[rate, left=0.3cm of s2] {Event-driven\\or 1--10\,Hz};
\node[rate, left=0.3cm of s1] {Chunk 10--200\,Hz\\replan 1--10\,Hz};
\node[rate, left=0.3cm of s0] {Policy 20\,Hz--1\,kHz\\servo 0.5--1\,kHz};
\node[ex, right=0.3cm of s2] {VLM planners, video-generation previews, foundation models (GPT, Claude, Gemini)};
\node[ex, right=0.3cm of s1] {Diffusion / flow-matching policies, VLA + WAM action outputs, dexterous grasping};
\node[ex, right=0.3cm of s0] {Force / impedance control, sim-RL in-hand policies, learned hand controllers (DexterityGen, TeleDexter)};
\draw[arr] ([xshift=-1.4cm]s2.south) -- node[left, font=\scriptsize]{subtask} ([xshift=-1.4cm]s1.north);
\draw[arr] ([xshift=-1.4cm]s1.south) -- node[left, font=\scriptsize]{intent} ([xshift=-1.4cm]s0.north);
\draw[arr] ([xshift=-1.4cm]s0.south) -- node[left, font=\scriptsize]{control commands} ([xshift=-1.4cm]hw.north);
\draw[arr] ([xshift=1.4cm]s1.north) -- node[right, font=\scriptsize]{progress} ([xshift=1.4cm]s2.south);
\draw[arr, dashed] ([xshift=1.4cm]s0.north) -- node[right, font=\scriptsize]{contact state} ([xshift=1.4cm]s1.south);
\draw[arr] ([xshift=1.4cm]hw.north) -- node[right, font=\scriptsize]{sensing} ([xshift=1.4cm]s0.south);
\end{tikzpicture}\end{adjustbox}
\caption{The three-layer view of dexterous manipulation. Subtasks are translated downward into motion intents and then into control commands. System~1 can report progress to System~2; few systems yet provide the dashed interface through which System~0 reports contact state to System~1.}
\label{fig:framework}
\end{figure}
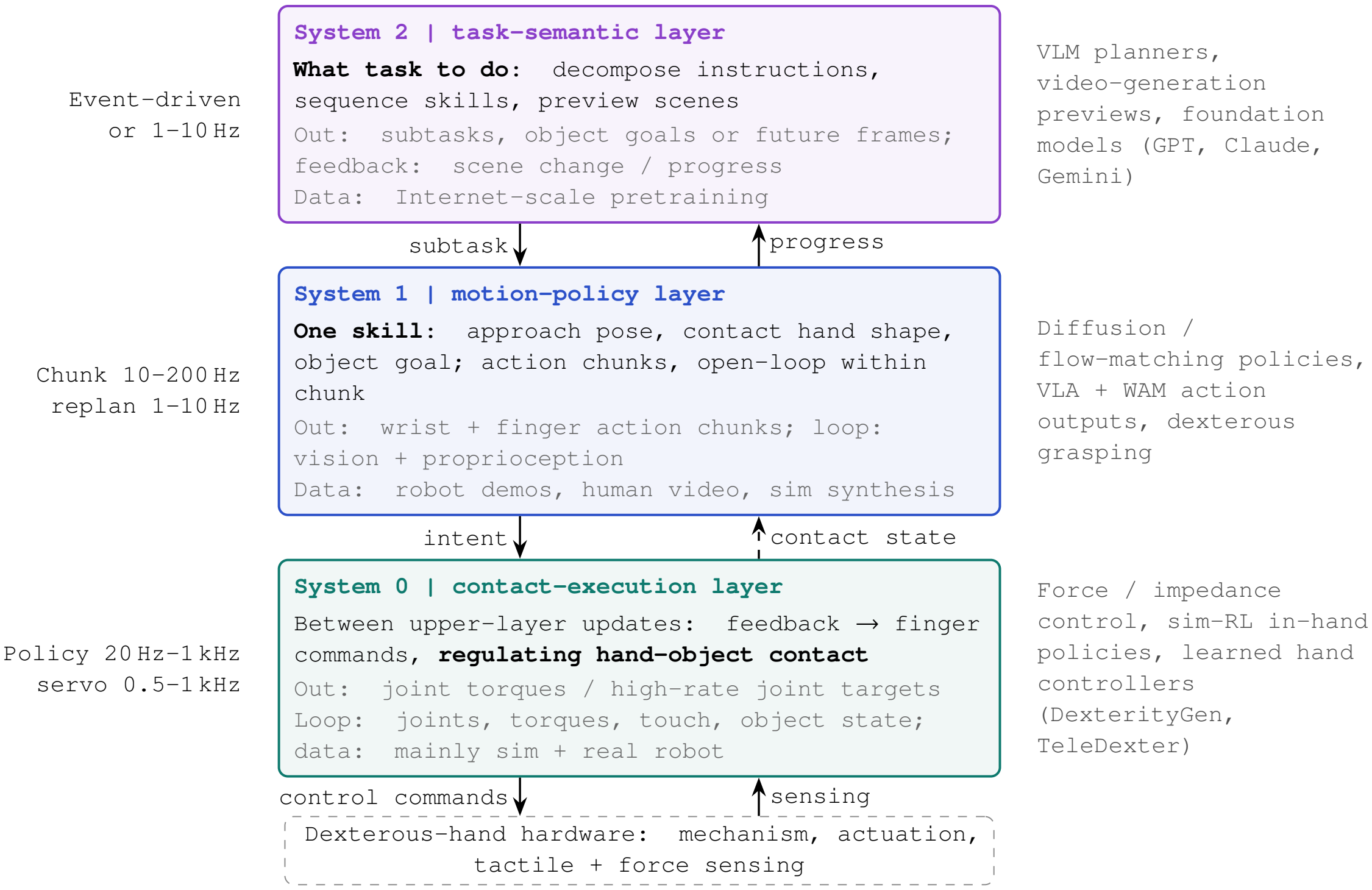

To this end, drawing on hierarchical control for humanoid robots~\cite{figure2025helix,bjorck2025gr00t,figure2026helix02}, we divide a dexterous manipulation system into three layers (Fig.~\ref{fig:framework}); the names ``System~0/1/2'' come from dual-process theory in cognitive science~\cite{kahneman2011thinking}. \emph{System~2} is the task-semantic layer: it decides which task to perform from the language instruction and scene information, and handles instruction decomposition and skill orchestration. \emph{System~1} is the motion-policy layer: it takes mainly vision and proprioception as input and outputs the wrist and finger motion intents for a single skill, usually as action chunks. \emph{System~0} is the contact-execution layer: it regulates the hand--object contact state according to upper-layer motion intents. Between two System~1 updates, it adjusts finger control commands based on feedback such as joint states, torques, touch, and object state. The layers are defined by \rev{runtime responsibilities and feedback loops rather than by model architecture}; for end-to-end models that take on several layers' responsibilities, we analyze by function which layers they merge\rev{, and discuss the responsibilities of their parts in the corresponding sections}.

Existing datasets provide different training information for the three layers. Human videos with step annotations can be used to learn skill sequences, and human hand trajectories extracted from videos can be retargeted to train motion policies. In evaluation, picking the wrong object, an unsuitable grasp, or the object slipping from the hand can all appear as a task failure, so success rate alone can hardly reveal which layer needs improvement.

Our main contributions are as follows:
\begin{itemize}
\item[(1)] We propose a three-layer framework for dexterous manipulation. Starting from hand--object dynamics, we justify the layering and delimit layer boundaries by each layer's responsibility and feedback loop. We analyze the interfaces between adjacent layers, including the subtasks and motion intents issued by upper layers, and \rev{execution information such as} contact state and execution progress that lower layers can report \rev{to upper layers} (Sec.~\ref{sec:formulation}).
\item[(2)] We review dexterous manipulation models and their capability limits layer by layer. At the contact-execution layer, we compare task-specific reinforcement learning policies trained in simulation with dexterous-hand controllers that different upper-layer policies can invoke. At the motion-generation and task-decision layers, we review specialist policies for a single task or a family of similar tasks, VLAs, WAMs, dual-system models, and general-purpose foundation models. Using representative works, we analyze how System~1 updates action chunks from new visual observations, and how System~0 \rev{promptly} adjusts finger commands during action-chunk execution based on proprioceptive, tactile, \rev{object-state,} and other feedback (Secs.~\ref{sec:s0}--\ref{sec:s2}).
\item[(3)] We analyze dexterous manipulation data by layer. Based on task annotations, action-label sources, and contact recordings, we explain which layers each dataset can train, and compare representative real-robot contact datasets and human-video datasets by collection duration. Focusing on building a reusable contact-execution layer, we discuss the required interfaces and data, and propose layer-wise evaluation, for example fixing the motion policy and swapping the contact controller to compare recovery after slip (Secs.~\ref{sec:data} and~\ref{sec:next}).
\end{itemize}

Our analysis is distilled into three core views, one per contribution above; their supporting arguments are given in the ``View'' boxes of the corresponding sections.

\begin{tcolorbox}[enhanced, colback=stwo!3, colframe=viewc, boxrule=0.6pt, arc=2pt, left=6pt, right=6pt, top=4pt, bottom=4pt,
  title={Core views of this survey}, coltitle=white, colbacktitle=viewc, fonttitle=\small, fontupper=\small]
\par\noindent\hangindent=3.6em\hangafter=1\makebox[3.6em][l]{\textbf{\textcolor{viewc}{View 1}}}\textbf{A dexterous manipulation system should be layered by responsibility and feedback loop: System~1 and System~0 are separated by the interaction-feedback loop, System~2 and System~1 by responsibility.} (Sec.~\ref{sec:formulation})\vspace{2pt}
\par\noindent\hangindent=3.6em\hangafter=1\makebox[3.6em][l]{\textbf{\textcolor{viewc}{View 2}}}\textbf{The capability bottleneck of dexterous manipulation is shifting from task understanding at the upper layer to contact execution at the lowest layer.} (Secs.~\ref{sec:s0}--\ref{sec:s2})\vspace{2pt}
\par\noindent\hangindent=3.6em\hangafter=1\makebox[3.6em][l]{\textbf{\textcolor{viewc}{View 3}}}\textbf{Contact data will become the key resource constraining the progress of dexterous manipulation.} (Sec.~\ref{sec:data})
\end{tcolorbox}

\section{Problem Formulation and Hierarchical Framework}
\label{sec:formulation}

Most existing manipulation policies use a parallel-jaw gripper as the end effector, whose action consists only of the wrist pose and an opening width; once the grasp closes, the object usually moves with the wrist, and the contact itself hardly needs separate regulation. A multi-fingered dexterous hand in a stable grasp can likewise carry the object with the wrist. In in-hand manipulation, the fingers regulate the motion of the object relative to the palm through contact forces. The contact surface between finger pads and object is often occluded, so external cameras can hardly tell whether a local contact has formed~\cite{xu2025dexumi}. Even when the object is visible, local slip may occur between two updates of a visual policy, and touch can then provide earlier feedback for finger adjustment~\cite{jian2026slipsense}. Therefore, besides deciding which task to perform and how the hand moves, a dexterous manipulation system needs a stage that rapidly adjusts finger actions based on contact feedback; this is the starting point of our layering. This section first analyzes the rationale for layering from hand--object dynamics, then defines the three layers\rev{, their boundaries,} and their interfaces.

\subsection{Hand--Object Dynamics and the Rationale for Layering}
\label{sec:form-dynamics}

We draw on hierarchical control for humanoid robots because in-hand manipulation and legged locomotion have similar dynamics. For a legged robot, joint torques do not act directly on the floating base. The rate of change of the robot's linear momentum equals the net external force, including gravity and ground reaction forces, and the rate of change of angular momentum about the center of mass equals the net external moment about it~\cite{orin2013centroidal}. For a dexterous hand, the fingers apply forces to the object through contacts, and the object is also subject to gravity and possibly environmental contact forces.

\begin{samepage}
To examine finger--object interaction in isolation, we assume below that the arm holds the wrist pose fixed. Denoting the object's spatial velocity by $\bm{\nu}_{\rm o}\in\mathbb{R}^6$ and the finger joint coordinates by $\bm{q}_{\rm h}$, we have
\begin{equation}
\bm{M}_{\rm o}\dot{\bm{\nu}}_{\rm o}+\bm{b}_{\rm o}=\bm{G}(\bm{q}_{\rm h},\bm{x}_{\rm o})\,\bm{f}_{\mathcal{K}}+\bm{w}_{\rm ext},
\qquad
\bm{M}_{\rm h}(\bm{q}_{\rm h})\ddot{\bm{q}}_{\rm h}+\bm{b}_{\rm h}=\bm{\tau}-\bm{J}_{{\rm h},\mathcal{K}}^{\rm T}\bm{f}_{\mathcal{K}},
\label{eq:hand-object}
\end{equation}
\end{samepage}
\rev{where the left equation is the object's equation of motion: its acceleration is determined by the net wrench of the finger contact forces together with the environmental wrench; the right equation is the finger joint dynamics: besides driving finger motion, the joint torques must balance the reaction of the contact forces transmitted back to the joints through the contact Jacobian. The two equations are coupled through the same contact forces $\bm{f}_{\mathcal{K}}$. In the left equation,} $\bm{M}_{\rm o}$ and $\bm{b}_{\rm o}$ are the \rev{object's} spatial inertia and bias wrench (including gravity and Coriolis terms); $\bm{f}_{\mathcal{K}}$ stacks the contact forces applied by the hand to the object over the active contact set $\mathcal{K}$, and the grasp matrix $\bm{G}$ maps them to the net wrench on the object\rev{, varying with the finger configuration and the object pose $\bm{x}_{\rm o}$}; $\bm{w}_{\rm ext}$ is the contact wrench applied to the object by the table, tools, etc. \rev{In the right equation,} $\bm{M}_{\rm h}$ and $\bm{b}_{\rm h}$ are the fingers' joint-space inertia matrix and bias force, $\bm{\tau}$ is the joint torque, and the finger contact Jacobian $\bm{J}_{{\rm h},\mathcal{K}}$ maps joint velocities to the velocities of the finger-side contact points~\cite{lynch2017modern}. If the arm moves the wrist, the contact-point velocities also include the wrist motion, and the finger dynamics must include inertial terms from the wrist velocity and acceleration. Denoting the tangential and normal components of the $k$-th contact force by $\bm{f}_{k,t}$ and $f_{k,n}$ and the friction coefficient by $\mu_k$, each contact force must satisfy the unilateral contact and friction constraints $f_{k,n}\geqslant 0$ and $\|\bm{f}_{k,t}\|\leqslant\mu_k f_{k,n}$ (i.e., lie within the friction cone). Equation~(\ref{eq:hand-object}) assumes rigid bodies, point contacts, Coulomb friction, and independently applicable joint torques; for linkage-coupled or non-backdrivable hands, contact forces also depend on position servoing and structural compliance. Thus, finger joint torques affect object motion through the established hand--object contacts. For a given contact configuration, the contact-force components in the null space of $\bm{G}$ form the internal forces of the grasp. Regulating internal forces can change the friction margin at each contact while keeping the net wrench on the object unchanged~\cite{bicchi1994forces}. Fig.~\ref{fig:floating} illustrates this analogy\rev{ and marks the floating base and contact forces in both systems}.

\input{en/figures/fig_floating}

Equation~(\ref{eq:hand-object}) yields two corollaries used throughout this survey. First, the contact set $\mathcal{K}$ is part of the state. When a finger pad rolls or slides on the object, the contact location can migrate along the surface. Making or breaking a contact also changes the contact set. The grasp matrix $\bm{G}$ and the contact Jacobian $\bm{J}_{{\rm h},\mathcal{K}}$ vary with contact geometry, just as footholds change the support Jacobian of a walking robot. Second, joint configuration alone does not determine the interaction state. The same finger configuration may correspond to a firm grasp, an imminent slip, or over-squeezing. Under position servoing, the actual contact forces also depend on servo gains, structural compliance, and external loads. Moreover, beyond the dynamics of Eq.~(\ref{eq:hand-object}), there is an observation problem. In-hand contacts are often occluded by the fingers or palm; contact locations can then be estimated\rev{, slip detected, and contact stability judged} by combining visible object motion, proprioception, and touch.

\lead{Differences from humanoid whole-body control.} Compared with humanoid robots, low-level control of dexterous hands faces three distinct difficulties. First, legged locomotion control targets a given robot body and can adapt to environmental changes with onboard sensors; for example, Gallant perceives terrain with LiDAR, and Ada-BFM adds egocentric depth observations to reference-motion tracking~\cite{ben2026gallant,xu2026ada}. Dexterous manipulation must also adapt to the mass, shape, and surface friction of the manipulated object. Some policies explicitly track the object pose, while others achieve in-hand rotation from finger proprioception history alone~\cite{openai2018dexterous,qi2022hand}. Second, finger actuators are small, and with high-ratio transmissions, transmission friction and torque saturation can both make the output torque deviate from the command. Third, a legged robot can identify stance feet from foot-sole normal forces, or estimate whether a foot bears load from joint torques and a dynamics model~\cite{camurri2020pronto}. Hand contacts, in contrast, are distributed over fingertips, phalanges, and palm, and sensing ranges widely from motor current to fingertip tactile images. With tactile sensors only on the fingertips, forces on the phalanges and palm are hard to measure directly.

This analysis shows that dexterous manipulation needs a dedicated mechanism to regulate hand--object contact. Fingers can adapt to contact passively through mechanical compliance (some compliant hands can perform in-hand manipulation open-loop~\cite{odhner2013compliant,bhatt2022surprisingly}). Joint impedance or a separate feedback controller can regulate contact actively. When object properties are unknown, task goals vary, or contact changes must be handled between two motion-policy updates, passive compliance and open-loop action chunks alone can hardly ensure robustness. In the last case, a separate fast controller can adjust finger actions based on interaction feedback, or this loop can be closed inside the motion policy. Above this layer, a mainly vision-based policy provides skill-level motion intent, and a module grounded in language and scene understanding decides which task to perform. \rev{We define the three layers accordingly below.}

\subsection{Definition of the Three Layers}
\label{sec:form-layers}

\begin{figure}[tp]
\centering
\colorlet{tknoise}{black!30}\colorlet{tkobj}{orange!70!black}\colorlet{tktq}{szero!60!black}
\begin{adjustbox}{max width=\linewidth}\begin{tikzpicture}[font=\scriptsize,
  tok/.style={draw=#1!75!black, fill=#1!22, rounded corners=1.2pt, line width=0.4pt, minimum width=0.3cm, minimum height=0.27cm, inner sep=0pt},
  tok/.default=black,
  net/.style={draw=#1, fill=#1!9, rounded corners=3pt, line width=0.8pt, minimum height=0.95cm, align=flush center, font=\scriptsize\bfseries},
  io/.style={font=\tiny, text=black!70, align=flush center, inner sep=1pt},
  sub/.style={font=\tiny, text=#1!80!black, align=flush center},
  arr/.style={-{Stealth[length=1.5mm]}, line width=0.55pt, black!70},
  ttl/.style={font=\scriptsize\bfseries, text=#1}]
\newcommand{\tkrow}[4]{\foreach \i in {1,...,#3} {\node[tok=#4] at ({#1+(\i-1)*0.36},#2) {};}}
\draw[dotted, line width=0.8pt, black!40] (4.6,2.2) -- (4.6,-2.2);
\draw[densely dashed, black!40] (9.8,2.2) -- (9.8,-2.2);
\node[io, text=black!60] at (4.6,-2.6) {Weakening boundary (some works):\\two towers, one model};
\node[io, text=black!60] at (9.8,-2.6) {Functional boundary:\\open-loop chunks $\rightarrow$ contact-feedback correction};
\node[ttl=stwo, anchor=south] at (2.1,1.75) {System~2 \textbar\ task decisions};
\node[net=stwo, minimum width=3.8cm] (n2) at (2.1,0) {VLM / reasoning tower};
\node[sub=stwo] at ([yshift=-0.3cm]n2.center) {next-token prediction};
\tkrow{0.4}{0.95}{3}{inkgray} \tkrow{1.6}{0.95}{4}{stwo} \tkrow{3.15}{0.95}{2}{black}
\node[io, anchor=south] at (0.76,1.12) {image\\patches};
\node[io, anchor=south] at (2.14,1.12) {instr.\\tokens};
\node[io, anchor=south] at (3.33,1.12) {task\\history};
\foreach \x in {0.76,2.14,3.33} \draw[arr] (\x,0.8) -- (\x,0.5);
\tkrow{0.6}{-0.95}{3}{stwo} \tkrow{1.9}{-0.95}{2}{orange} \tkrow{2.85}{-0.95}{3}{inkgray}
\node[io, anchor=north] at (0.96,-1.1) {\strut subtask};
\node[io, anchor=north] at (2.08,-1.1) {\strut goal};
\node[io, anchor=north] at (3.21,-1.1) {\strut frames};
\draw[arr] (2.1,-0.5) -- (2.1,-0.8);
\node[io, text=stwo!80!black] at (2.1,-1.95) {event-triggered / low-rate};
\node[ttl=sone, anchor=south] at (7.1,1.75) {System~1 \textbar\ one skill};
\node[net=sone, minimum width=3.8cm] (n1) at (7.1,0) {Action expert / generator};
\node[sub=sone] at ([yshift=-0.3cm]n1.center) {flow / diffusion denoising};
\tkrow{5.2}{0.95}{2}{inkgray} \tkrow{6.2}{0.95}{2}{stwo} \tkrow{7.15}{0.95}{2}{sone} \tkrow{8.0}{0.95}{3}{tknoise}
\node[io, anchor=south] at (5.38,1.12) {image\\patches};
\node[io, anchor=south] at (6.38,1.12) {S2\\feat.};
\node[io, anchor=south] at (7.33,1.12) {joint\\state};
\node[io, anchor=south] at (8.36,1.12) {noisy\\actions};
\foreach \x in {5.38,6.38,7.33,8.36} \draw[arr] (\x,0.8) -- (\x,0.5);
\tkrow{5.7}{-0.95}{6}{sone}
\node[font=\tiny] at (7.83,-0.95) {$\cdots$};
\node[io, anchor=north] at (6.75,-1.1) {action chunk $\bm{a}_{t:t+H-1}$};
\draw[arr] (7.1,-0.5) -- (7.1,-0.8);
\node[io, text=sone!80!black] at (7.1,-1.95) {actions 10--200\,Hz, replan 1--10\,Hz};
\draw[{Stealth[length=1.5mm]}-{Stealth[length=1.5mm]}, line width=0.7pt, stwo!70!sone] (n2.east) -- (n1.west);
\node[io, text=black!80, fill=white, inner sep=1.5pt] at (4.6,-0.82) {joint\\attention};
\node[ttl=szero, anchor=south] at (12.4,1.75) {System~0 \textbar\ hand--object contact};
\node[net=szero, minimum width=4.0cm] (n0) at (12.4,0) {Contact controller};
\node[sub=szero] at ([yshift=-0.3cm]n0.center) {analytic / learned control};
\tkrow{10.45}{0.95}{1}{sone} \tkrow{11.3}{0.95}{2}{szero} \tkrow{12.35}{0.95}{2}{tktq} \tkrow{13.4}{0.95}{3}{orange}
\node[io, anchor=south] at (10.45,1.12) {intent\\$\bm{a}_t$};
\node[io, anchor=south] at (11.48,1.12) {joints\\$\bm{q},\dot{\bm{q}}$};
\node[io, anchor=south] at (12.53,1.12) {torque\\touch};
\node[io, anchor=south, text=tkobj] at (13.76,1.12) {object\\state};
\foreach \x in {10.45,11.48,12.53,13.76} \draw[arr] (\x,0.8) -- (\x,0.5);
\tkrow{12.04}{-0.95}{3}{szero}
\node[io, anchor=north] at (12.4,-1.12) {control commands $\bm{u}^{(0)}_t$\\(torques / high-rate targets)};
\draw[arr] (12.4,-0.5) -- (12.4,-0.8);
\draw[arr, dashed, szero!80!black] (12.95,-0.95) -- (14.6,-0.95) -- (14.6,0.95) -- (14.3,0.95);
\node[io, text=szero!80!black, anchor=west] at (14.65,0) {per-cycle\\feedback};
\node[io, text=szero!80!black] at (12.4,-1.95) {policy 20\,Hz--1\,kHz, servo 0.5--1\,kHz};
\draw[arr, line width=0.7pt, sone] (8.08,-0.95) -- (9.25,-0.95) .. controls (9.85,-0.95) and (9.55,0.95) .. (10.27,0.95);
\end{tikzpicture}\end{adjustbox}
\caption{Inputs and outputs of the three layers, illustrated as tokens. Some works have begun to implement System~2 and System~1 as two towers of a single model connected by joint attention, which blurs the boundary between them; the boundary between System~1 and System~0 is currently the clearest: action chunks are usually executed open-loop within a chunk, whereas System~0 corrects execution from interaction feedback between upper-layer updates.}
\label{fig:tokens}
\end{figure}
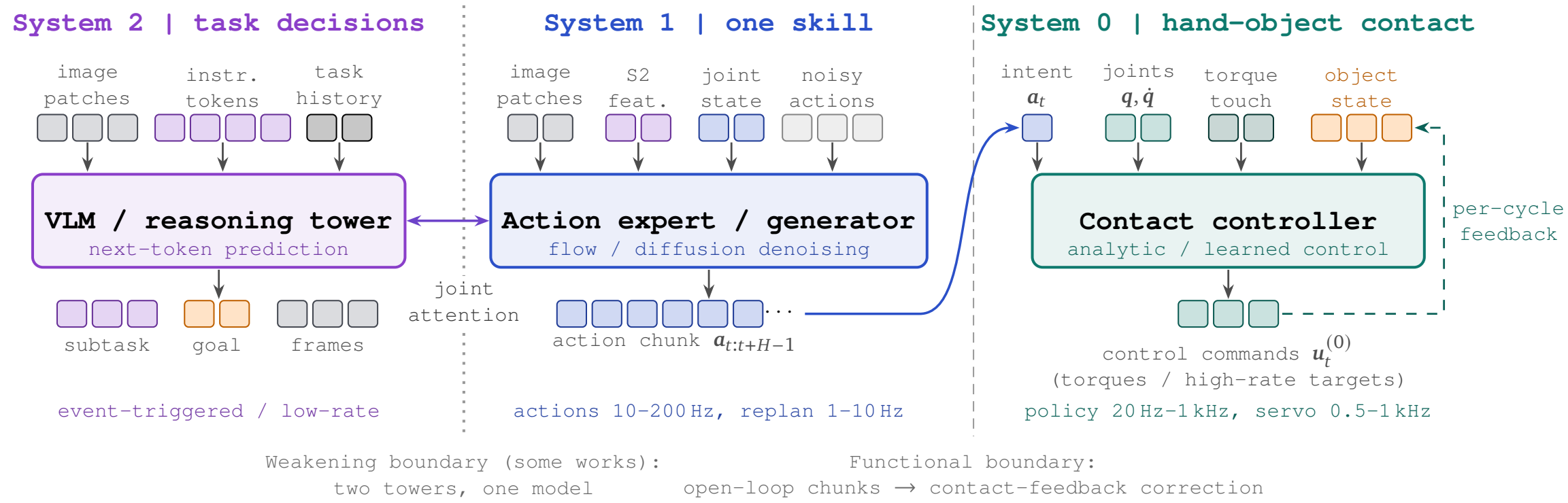

Existing dexterous manipulation systems design the inputs, outputs, and responsibility boundaries of each layer differently (see Appendix~\ref{supp:relation} for how ``System~0/1/2'' is used across works). We define the three layers here (Figs.~\ref{fig:framework} and~\ref{fig:tokens}); all later classifications and comparisons follow these definitions.

\lead{System~0: contact-execution layer (execution layer).} This layer interacts directly with the physical world: it receives the motion or interaction intent from System~1 (e.g., wrist and finger targets, fingertip targets, or object targets), adjusts finger actions based on interaction feedback between two System~1 command updates, and outputs position, velocity, or torque commands to joint servos or actuators. Its responsibility is to regulate finger--object contact locations and forces, and to reduce the risk of unintended slip, drops, and over-squeezing. Interaction feedback is of two kinds. One is local signals such as joint positions and velocities, torques or motor currents, and touch and force, which usually update fast; the other is \emph{the state of the object relative to the hand and environment}, which indicates whether a contact has formed and whether finger contact locations need adjusting (Sec.~\ref{sec:form-dynamics}). Object state is usually estimated by external vision or motion capture (MoCap), updates more slowly, and can be input asynchronously. When the object is occluded, the controller can also estimate its state from past observations. Common object-state representations are given in Appendix~\ref{supp:sensing}, and the feedback used by each work is listed in Table~\ref{tab:s0-census}. A fixed-gain position servo forms the simplest execution layer but has no contact awareness by itself. System~0 is implemented through analytical control, mechanical compliance (passively handling part of the contact adaptation), simulation-based reinforcement learning, and learning from demonstration.

\lead{System~1: motion-policy layer (motion layer).} This layer generates the motion for a single skill, for example reaching for a cup and pinching its handle with three fingers. We call it the motion-policy layer because it outputs motion intent; invocable lower-level contact skills (such as in-hand rotation primitives) belong to System~0. Its inputs are egocentric or wrist-camera images, joint states, and the subtask from System~2 (language, intermediate features, or object goals); its output is execution intent, typically an action chunk of wrist poses and finger joint or fingertip targets, or a motion goal such as a grasp pose, keyframes, an object trajectory, or a contact goal. Specialist policies and the action outputs of VLAs and WAMs fulfill this role, trained on \rev{diverse sources} such as real-robot demonstrations and post-training, retargeted human hand motion, and simulated synthetic data\rev{ (Sec.~\ref{sec:data})}.

\lead{System~2: task-semantic layer (semantic layer).} This layer makes task decisions from language instructions and scene information: it decomposes instructions into subtasks, selects the objects and parts to manipulate, orders skill execution, or first generates future frames for lower layers to execute. When it updates depends on the implementation. For example, Helix updates the semantic features used by its action policy at 7--9\hz~\cite{figure2025helix}. In the agent framework The Harness, the upper-layer model is called only when a task starts, the current program ends, or an event occurs that the program cannot handle~\cite{xuharness}. Task-semantic models can be pretrained on large-scale image--text, video, and cross-embodiment data; typical implementations include vision-language model (VLM) planners, video generation models, and general-purpose foundation models.

\lead{Formalization.} Taking the policy cycle of System~0 as the discrete time step, let $t$ be the step index (``per cycle'' hereafter means per policy cycle), $\bm{I}_t$ the image, $\ell$ the language instruction, $\bm{q}_t,\dot{\bm{q}}_t$ the joint state, $\bm{\tau}^{\rm m}_t$ the measured joint torque or that estimated from signals such as motor currents, and $\bm{s}_t$ and $\bm{o}_t$ the latest available tactile signal and object state (both may be slower than the policy cycle, delayed, or missing). With action chunks as motion commands, the three layers can be written as three policies on different time scales
\begin{equation}
\underbrace{\bm{g}_k\sim\mu_2(\bm{g}\mid\bm{I}_{t_k},\ell,\bm{h}_k)}_{\text{System 2: updated at $t_k$}},\qquad
\underbrace{\bm{a}_{t:t+H-1}\sim\mu_1(\bm{a}\mid\bm{I}_t,\bm{q}_t,\bm{g}_k)}_{\text{System 1: once every $H_{\rm e}$ steps}},\qquad
\underbrace{\bm{u}^{(0)}_t=\mu_0(\bm{q}_t,\dot{\bm{q}}_t,\bm{\tau}^{\rm m}_t,\bm{s}_t,\bm{o}_t;\,\bm{a}_t)}_{\text{System 0: once per policy cycle}},
\label{eq:layers}
\end{equation}
where $t_k$ is the time of the $k$-th System~2 update, $\bm{g}_k$ is the subgoal it gives (e.g., a language subtask, an object goal, or generated future frames), $\bm{h}_k$ is the task history, and $\bm{a}_{t:t+H-1}$ is an action chunk of length $H$; many policies execute only its first $H_{\rm e}\leqslant H$ steps before updating on new observations. The inputs of $\mu_1$ here are only the current image, joint state, and upper-layer subgoal for illustration; actual works may also use other observations or history. The observations of $\mu_0$ are likewise chosen by task and sensor configuration. At each policy cycle, $\mu_0$ reads the latest available feedback and updates the control command $\bm{u}^{(0)}_t$, which may be a torque or a joint position, velocity, or task-space reference executed by a faster servo loop. $\mu_0$ can also estimate contact and object state from past observations; \rev{the interface form of} the contact state and progress passed bottom-up is discussed below\rev{ (Sec.~\ref{sec:form-interfaces})} and in Appendix~\ref{supp:interfaces}.

\lead{Observation modalities.} We treat touch and force as contact observations of the same kind as joint torque and give them no separate layer; which layer an observation enters depends on whether its measured quantity and bandwidth match that layer's responsibility. Contact observations such as joint states, torques, and touch are closed mainly in System~0. Vision is the main input of Systems~1 and~2, and for System~0 mainly provides object state. When the next action depends on contact that vision cannot resolve (e.g., whether occluded fingers have picked up the object), touch and force also serve as auxiliary inputs to System~1. Appendix~\ref{supp:sensing} gives the physical meaning of each signal.

\lead{Existing methods in the framework.} In the notation of Eq.~(\ref{eq:layers}), most existing methods can be seen as merging or omitting layers: specialist policies, VLAs, and WAMs mainly implement $\mu_1$; some VLAs, dual-system models, and general-purpose foundation models also take on $\mu_2$ with the same network or a separate module; and most of these models simply replace $\mu_0$ with a fixed-gain PD controller. In contrast, simulation-trained reinforcement learning in-hand policies merge $\mu_1$ and $\mu_0$ under a fixed intent, while learning-based dexterous-hand controllers implement $\mu_0$ as a module that different upper layers can invoke. Secs.~\ref{sec:s0}--\ref{sec:s2} review each layer by this correspondence. The value of the three-layer division is whether a failing layer can be identified, evaluated, and replaced on its own (see below and Appendix~\ref{supp:s5}).

\lead{Layer boundaries.}\label{sec:interfaces} The boundary between System~1 and System~0 is functional: \emph{between two System~1 command updates, does the controller change its output based on interaction feedback (e.g., proprioception, contact signals, or object state)?} A module meeting this condition takes on System~0's role, regardless of its frequency, model architecture, or training data. For example, a simulation-trained reinforcement learning in-hand policy that corrects its action at every step from proprioception or object state takes on System~0's role. If a VLA or WAM receives observations only when replanning and executes the planned action chunk between replans, its action-generation part takes on System~1's role. This functional boundary can lie inside a model; for example, T-Rex and ReTouch both correct action chunks within one model from newly arriving tactile feedback~\cite{niu2026trex,zhang2026retouch}. Some works already implement System~2 and System~1 jointly in one model~\cite{bjorck2025gr00t,intelligence202505}, so we distinguish them by their responsibilities of task decision and motion generation (Sec.~\ref{sec:s2}). Interface representations and design principles are given in Sec.~\ref{sec:form-interfaces}.

\subsection{Inter-Layer Interfaces}
\label{sec:form-interfaces}

Each layer must pass down commands the lower layer can execute and pass up state the upper layer can use. Humanoid whole-body control commonly uses base velocity, end-effector poses, or reference motions as commands~\cite{he2024omnih2o,li2025amo}. ScaleBFM can track target poses of selected body links~\cite{zeng2026scaling}, while in ReactiveBFM a planner generates reference motions online from the task instruction and proprioceptive feedback~\cite{chen2026reactivebfm}. Interfaces can also include force targets; for example, FORGE also accepts a desired wrist load besides the wrist pose command~\cite{xing2026forge}. Dexterous-hand interfaces are more fragmented. Existing interface representations range from joint targets to rewards, at varying levels of abstraction. The dimension and meaning of joint targets depend on the hand's kinematics, whereas object goals and language subtasks can be described independently of finger configuration\rev{, which eases reuse across hands} (see Appendix~\ref{supp:interfaces} for a comparison of representations, the interface spectrum, and design principles).

\lead{Interface between System~1 and System~0.} This interface determines whether System~0 can be invoked by different upper layers, and how contact decisions are split between the two layers. The common joint-position target is easy to learn but does not express contact force explicitly. When the object blocks a finger from closing, further increasing the target closure increases the position error, from which the position servo produces joint torque. A policy can regulate contact force indirectly this way, the response depending on servo gains, transmission and torque saturation (Appendix~\ref{supp:drive}).

Learning-based dexterous-hand controllers instead use more abstract commands, and existing works offer roughly four choices. The first is hand-motion references. Human hand motion can be retargeted to fingertip or keypoint targets for the robot hand~\cite{yin2025geometric}. DexterityGen guides diffusion sampling with target finger-keypoint motion and then generates joint commands with an inverse dynamics model~\cite{yin2025dexteritygen}. DexFLEX receives coarse fingertip trajectories, predicts the contact consequences of candidate action chunks from touch and proprioception, trades off command following against contact stability, and is evaluated with perturbed commands, shared teleoperation, and a visuomotor policy~\cite{wan2026dexflex}. The second is object goals. Object-centric goals largely leave finger selection to the lower layer~\cite{liu2026gott,kedia2026simtoolreal,chen2024object}. The feedback depends on the tracked quantity; for example, Dex4D pairs online-tracked object surface points with corresponding points in the target trajectory and guides control with their 3D positions~\cite{kuang2026dex4d}.

The third is joint hand--object motion references. Dex-X receives both retargeted human hand motion references and the target object pose~\cite{chen2026dexx}. ManipTrans learns residual corrections in simulation from human hand and object reference trajectories, and replays the resulting robot trajectories in real-robot experiments~\cite{li2025maniptrans}. In teleoperation, TeleDexter receives fingertip-position and object-pose subgoals from the operator and updates joint targets based on the current robot hand and object state~\cite{li2026teledexter}. In GALATEA, a video generation model produces a hand--object interaction plan executed by a tracking controller learned in simulation; its command is a reference trajectory of wrist pose, hand keypoints, and 6D object pose, and it succeeded in 27/40 trials over four real-robot tasks on Sharpa Wave~\cite{wu2026galatea}. The fourth is skill invocation. MoDE-VLA has a VLA directly invoke an in-hand rotation skill trained by reinforcement learning in simulation~\cite{tang2026modevla}.

Explicit force targets are still rarely used as upper-layer runtime commands. CHORD uses contact wrenches as training rewards, and FOMO-Dex configures force-control parameters per task~\cite{zhu2026dexterous,yuan2026force}; some controllers already accept a scalar grip-force command at runtime~\cite{zhao2026closing}. The more abstract the interface, the more contact decisions are left to System~0, and the less the upper layer needs to know about the hand. Existing controller interfaces are still hard to interchange directly. Even when both accept fingertip targets, swapping controllers still requires checking the target coordinate frame and the required object-state feedback. \rev{The reverse direction is even less mature: System~0 rarely reports a compact contact state to System~1, and DexFLEX's predicted contact consequences of candidate actions serve only internal action selection and are not passed upward as an interface~\cite{wan2026dexflex}.}

\lead{Interface between System~2 and System~1.} Between System~2 and System~1, common interfaces are grasp intents, language subtasks, predicted future frames, and latent representations~\cite{chen2025villa}. Language-conditioned grasp generation often merges System~2 and System~1 into one-shot planning, and latent representations are mostly intermediate quantities inside a single model, limiting independent replacement of upper- and lower-layer modules. \rev{Bottom-up, a task planner can adjust later plans based on skill execution outcomes.} For example, RoboDexVLM checks execution outcomes from depth-map changes and finger positions; when it detects an error, the planner uses the error description, the current scene image, and the executed skill sequence to \rev{regenerate the skill sequence for the remaining subtasks}~\cite{liu2025robodexvlm}\rev{; such feedback is skill-level and does not yet cover contact-level execution state}.

\viewpoint{1}{\textbf{A dexterous manipulation system should be layered by responsibility and feedback loop: System~1 and System~0 are separated by the interaction-feedback loop, System~2 and System~1 by responsibility.} This section gives two grounds. First, the fingers control object motion through contact forces (Eq.~(\ref{eq:hand-object})). Second, local slip may occur between two updates of a visual policy, and touch can then provide feedback for correcting finger actions~\cite{jian2026slipsense}. System~0 is thus responsible for correcting finger actions based on interaction feedback between two System~1 updates. Even when this loop lies inside the motion policy, System~0 can still be identified. System~2 and System~1, in contrast, can be implemented jointly in one model and are best distinguished by their responsibilities of task decision and motion generation.}

\section{System~0: The Contact-Execution Layer}
\label{sec:s0}

System~0 converts the motion and interaction intents issued by upper layers into physically executable joint commands, regulates the hand--object contact state according to interaction feedback, and corrects execution errors. During grasping, it must keep the object from unintentionally slipping or dropping and avoid squeezing it excessively. In-hand manipulation can exploit relative rolling or controlled sliding between fingers and object at the contacts, and can release the object as the task requires. In in-hand manipulation, some fingers can also move in turn to new contact locations while the others maintain the grasp (finger gaiting). Under the Coulomb friction model, each contact force must also satisfy the unilateral-contact and friction constraints in Eq.~(\ref{eq:hand-object})~\cite{lynch2017modern}. For humanoid robots, the corresponding learning-based whole-body controllers have become a relatively independent research direction, typically trained with reinforcement learning (RL) in simulation~\cite{he2024omnih2o,li2025amo}. SuperMimic evaluates the whole-body motion tracking of such controllers on a large-scale reference-motion set~\cite{liao2026supermimic}. By contrast, this layer of the dexterous hand has long lacked a unified name, and related work is scattered across mechanism design, control, simulation RL and tactile sensing.

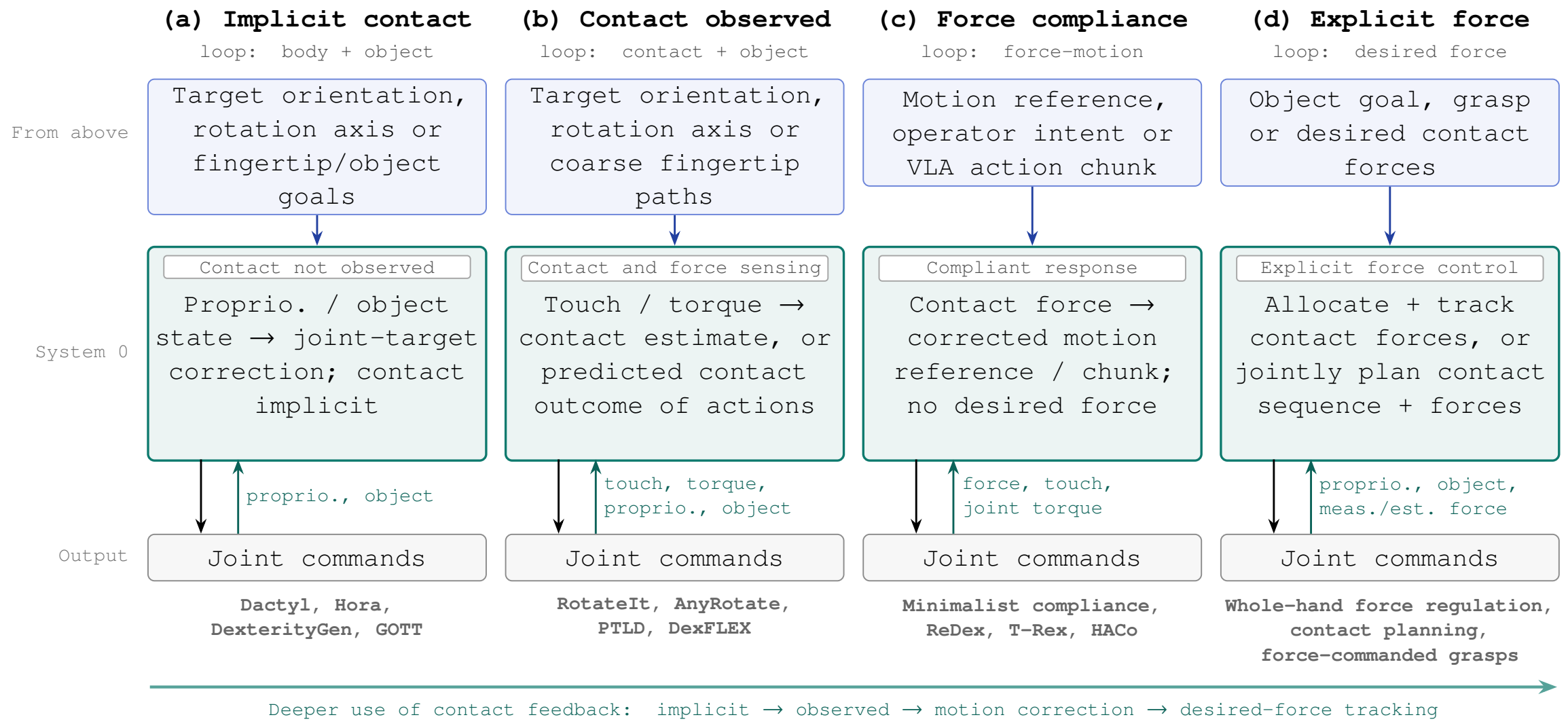
\begin{figure}[tp]
\centering
\resizebox{\linewidth}{!}{%
\begin{adjustbox}{max width=\linewidth}\begin{tikzpicture}[font=\scriptsize,
  ttl/.style={font=\scriptsize\bfseries, text width=3.6cm, align=flush center, inner sep=1pt},
  inbox/.style={draw=sone!70, fill=sone!6, rounded corners=2pt, text width=3.5cm, align=flush center, minimum height=1.15cm, inner sep=2pt},
  ctrl/.style={draw=szero, fill=szero!8, rounded corners=2pt, line width=0.7pt, minimum width=3.64cm, minimum height=2.3cm, inner sep=0pt},
  tag/.style={draw=black!35, fill=white, rounded corners=1pt, font=\tiny, text=black!70, minimum width=3.3cm, align=flush center, inner sep=1.5pt},
  mech/.style={text width=3.5cm, align=flush center, inner sep=0pt},
  outbox/.style={draw=black!45, fill=black!3, rounded corners=2pt, text width=3.5cm, align=flush center, minimum height=0.5cm, inner sep=2pt},
  side/.style={font=\tiny, text=black!55, anchor=east},
  arr/.style={-{Stealth[length=1.6mm]}, line width=0.6pt}]
\foreach \i/\title/\sub/\inp/\mech/\lvl/\fbk/\ex in {
  0/{(a) Implicit contact}/{loop: body + object}/{Target orientation,\\rotation axis or\\fingertip/object goals}/{Proprio.\ / object state $\to$ joint-target correction; contact implicit}/{Contact not observed}/{proprio., object}/{Dactyl, Hora,\\DexterityGen, GOTT},
  1/{(b) Contact observed}/{loop: contact + object}/{Target orientation,\\rotation axis or\\coarse fingertip paths}/{Touch / torque $\to$ contact estimate, or predicted contact outcome of actions}/{Contact and force sensing}/{touch, torque,\\proprio., object}/{RotateIt, AnyRotate,\\PTLD, DexFLEX},
  2/{(c) Force compliance}/{loop: force--motion}/{Motion reference,\\operator intent or\\VLA action chunk}/{Contact force $\to$ corrected motion reference / chunk; no desired force}/{Compliant response}/{force, touch,\\joint torque}/{Minimalist compliance,\\ReDex, T-Rex, HACo},
  3/{(d) Explicit force}/{loop: desired force}/{Object goal, grasp\\or desired contact forces}/{Allocate + track contact forces, or jointly plan contact sequence + forces}/{Explicit force control}/{proprio., object,\\meas./est.\ force}/{Whole-hand force regulation,\\contact planning,\\force-commanded grasps}} {
  \begin{scope}[xshift=\i*3.85cm]
    \node[ttl] (t\i) at (0,0.22) {\title\\[-1pt]{\tiny\mdseries\color{black!70}\sub}};
    \node[inbox, anchor=north] (in\i) at (0,-0.25) {\inp};
    \node[ctrl, anchor=north] (c\i) at (0,-2.05) {};
    \node[tag, anchor=north] at ([yshift=-0.1cm]c\i.north) {\lvl};
    \node[mech, anchor=north] at (0,-2.57) {\mech};
    \node[outbox, anchor=north] (o\i) at (0,-5.15) {Joint commands};
    \draw[arr, sone!80!black] (in\i) -- (c\i);
    \draw[arr] (-1.25,-4.35) -- (-1.25,-5.15);
    \draw[arr, szero!80!black] (-0.85,-5.15) -- (-0.85,-4.35);
    \node[font=\tiny, text=szero!80!black, align=flush left, anchor=west, inner sep=1pt] at (-0.8,-4.75) {\fbk};
    \node[font=\tiny\bfseries, text=black!60, anchor=north, align=flush center] at (0,-5.72) {\ex};
  \end{scope}}
\node[side] at (-1.9,-0.82) {From above};
\node[side] at (-1.9,-3.2) {System~0};
\node[side] at (-1.9,-5.4) {Output};
\draw[-{Stealth[length=2mm]}, line width=0.9pt, szero!70] (-1.8,-6.8) -- (13.35,-6.8)
  node[pos=0.5, below=1pt, font=\tiny, text=szero!80!black] {Deeper use of contact feedback: implicit $\to$ observed $\to$ motion correction $\to$ desired-force tracking};
\end{tikzpicture}\end{adjustbox}%
}
\caption{Four classes of System~0 implementations, ordered by the physical quantity on which contact feedback closes the control loop, from shallow to deep; they correspond one-to-one to the groups in Table~\ref{tab:s0-census} and to Sections~\ref{sec:s0-implicit}--\ref{sec:s0-force}. Each column shows, from top to bottom, the input from the upper layer, the control mechanism (the tag gives the corresponding functional level) and the output; the upward arrow marks the main feedback signals.}
\label{fig:s0routes}
\end{figure}

This section classifies existing System~0 implementations into four categories of increasing depth, according to the physical quantity on which contact feedback closes the control loop (Fig.~\ref{fig:s0routes}): those that do not observe contact explicitly and close the loop on proprioception or object state (Sec.~\ref{sec:s0-implicit}); those that observe contact through tactile or torque signals to estimate state or predict contact outcomes (Sec.~\ref{sec:s0-observe}); those that correct motion according to contact force without specifying a desired force (Sec.~\ref{sec:s0-compliance}); and those that take a desired contact force as the control objective (Sec.~\ref{sec:s0-force}). The last three correspond to three functional levels at which System~0 handles contact: contact and force sensing, force response and compliance, and explicit force control with force--position coordination. These levels deepen progressively in function but are not strictly nested: an underactuated mechanism responds passively without sensing, whereas force tracking presupposes measuring or estimating force. System~0 adjusts finger motion according to interaction feedback between two command updates of System~1 (Sec.~\ref{sec:form-layers}). The four categories further distinguish which physical quantities enter the feedback and how the controller uses them to regulate contact. Table~\ref{tab:s0-census} lists representative works under the same grouping, with their training scheme, feedback signals, upper-layer interface, and generalization. Building on this, Sec.~\ref{sec:s0-reuse} examines the command interfaces and validation scope of these methods to discuss which contact-control capabilities are already reusable across tasks.

\begin{table}[p]
\caption{Representative System~0 works, grouped by what the contact feedback closes the loop on\textsuperscript{a)}}
\label{tab:s0-census}
\scriptsize
\setlength{\tabcolsep}{1.9pt}
\renewcommand{\arraystretch}{1.0}
\begin{tabularx}{\textwidth}{@{}Q{31.5mm}cQ{19mm}Q{23mm}lZccc@{}}
\toprule
Method & Year & Hand & Training & Feedback & Upper-layer interface & Obj. & X-hand & Real \\\midrule
\multicolumn{9}{@{}l}{\textit{Implicit contact handling: loop closed on proprioceptive and object state}} \\
Dactyl~\cite{openai2018dexterous} & 2018 & Shadow & Sim RL & V, O\textsuperscript{c)} & Target orientation & $\circ$ & \xmark & \cmark \\
Rubik's Cube (ADR)~\cite{akkaya2019rubik} & 2019 & Shadow & Sim RL & V, O\textsuperscript{c)} & Cube move sequence & $\circ$ & \xmark & \cmark \\
General reorientation~\cite{chen2021system} & 2021 & Shadow & Sim RL + distill. & P, D & Target orientation & $\bullet$ & \xmark & \xmark \\
DeXtreme~\cite{handa2022dextreme} & 2022 & Allegro & Sim RL & V, P & Target orientation & $\circ$ & \xmark & \cmark \\
Visual Dexterity~\cite{chen2022visual} & 2022 & D'Claw (3/4-finger) & Sim RL + distill. & D, P & Target orientation & $\bullet$ & R & \cmark \\
Hora~\cite{qi2022hand} & 2022 & Allegro & Sim RL & P & Fixed rotation axis & $\bigcirc$ & \xmark & \cmark \\
GET-Zero~\cite{patel2024get} & 2024 & LEAP (+ variants) & Sim RL + distill. & P & Fixed rotation axis & $\circ$ & \cmark & \cmark \\
Pen spinning~\cite{wang2024lessons} & 2024 & Allegro & Sim RL + real FT & P & Fixed rotation axis & $\bigcirc$ & \xmark & \cmark \\
Human2Sim2Robot~\cite{lum2025crossing} & 2025 & Allegro & Sim RL (human video) & P, O & Obj.\ traj.\ from 1 human video & $\circ$ & \xmark & \cmark \\
DexterityGen~\cite{yin2025dexteritygen} & 2025 & Allegro & Sim RL + diffusion & P & Fingertip keypoints & $\bigcirc$ & \xmark & \cmark \\
SPIDER~\cite{pan2025spider} & 2025 & 22-DoF 5-finger & Physics retarget.\ + RL & P, O & Hand + obj.\ ref.\ traj. & $\circ$ & \xmark & \xmark\textsuperscript{d)} \\
TeleDexter~\cite{li2026teledexter} & 2026 & Sharpa, LEAP & Sim RL (per object) & P, O & Target fingertip + obj.\ pose & $\circ$ & R & \cmark \\
Mana~\cite{yin2026manadexterousmanipulationarticulated} & 2026 & Allegro & Sim demos + DP & D, P & Grasp; tool open/close & $\bigcirc$ & \xmark & \cmark \\
SimToolReal~\cite{kedia2026simtoolreal} & 2026 & Sharpa & Sim RL & P, O & Obj.\ pose sequence & $\bigcirc$ & \xmark & \cmark \\
Dex4D~\cite{kuang2026dex4d} & 2026 & LEAP (+ XHAND1 sim) & Sim RL + distill. & P, O & Obj.\ point traj. & $\bullet$ & R & \cmark \\
GOTT~\cite{liu2026gott} & 2026 & XHAND1, Sharpa (+ Allegro sim) & RL contact prim.\ + analytic tracking & D, P, O & Obj.\ traj.\ + approach descr. & $\bullet$ & \cmark\textsuperscript{b)} & \cmark \\
DexTaG~\cite{yang2026dextag} & 2026 & Wuji & Sim RL + distill. (tactile reward) & D, P & Obj.\ traj. & $\circ$ & \xmark & \cmark \\
GALATEA~\cite{wu2026galatea} & 2026 & Sharpa Wave & Sim RL + distill. (gen.\ video) & P, O & Wrist, hand-keypoint + obj.-pose ref. & $\bigcirc$ & \xmark & \cmark \\
\multicolumn{9}{@{}l}{\textit{Contact as observation: loop closed on contact and object state}} \\
Tactile in-hand~\cite{sievers2022purely} & 2022 & DLR Hand-II & Sim RL & P, J & Continuous cube rotation & $\circ$ & \xmark & \cmark \\
RotateIt~\cite{qi2023general} & 2023 & Allegro & Sim RL & D, T, P & Rotation axis & $\bigcirc$ & \xmark & \cmark \\
AnyRotate~\cite{yang2024anyrotate} & 2024 & Allegro & Sim RL & T, P & Rotation axis & $\bigcirc$ & \xmark & \cmark \\
ManipTrans~\cite{li2025maniptrans} & 2025 & Inspire, Shadow, Allegro, etc. & IL + per-traj.\ residual RL & P, O, F & Hand + obj.\ ref.\ traj. & $\circ$ & R & Replay\textsuperscript{d)} \\
CHORD~\cite{zhu2026dexterous} & 2026 & Sharpa Wave$\times$2 & Per-sequence RL & P, O, C & Hand + obj.\ motion ref. & $\circ$ & R & \cmark \\
PTLD~\cite{chen2026ptld} & 2026 & Allegro + Xela tactile & Sim RL + real distill. & T, P & Fixed axis / target orientation & $\circ$ & \xmark & \cmark \\
WM-Craftnet~\cite{yin2026wmcraftnet} & 2026 & Sharpa & Sim RL & D, T, P & Rotation axis & $\bigcirc$ & \xmark & \cmark \\
IMCopilot~\cite{tang2026modevla} & 2026 & Sharpa$\times$2 & Sim RL + distill. & P, F & Skill call (pedal/VLA) + rotation axis & $\circ$ & \xmark & \cmark \\
DexFLEX~\cite{wan2026dexflex} & 2026 & LEAP (+ Sharpa sim) & Sim RL + FM & T, P & Coarse fingertip traj. & $\bigcirc$ & R & \cmark \\
Dex-X~\cite{chen2026dexx} & 2026 & Sharpa Wave & Sim RL + distill. (video recon.) & D, T, P & Retargeted motion ref.\ + target obj.\ pose & $\bigcirc$ & \xmark & \cmark \\
\addlinespace[3pt]
\multicolumn{9}{@{}l}{\textit{Force response and compliance: loop closed on the force--motion relation}} \\
Minimalist compliance~\cite{shi2026minimalist} & 2026 & LEAP & Model-based & P, J & Task-space admittance target (+ wrench cmd.) & $\circ$ & \xmark & \cmark \\
FOMO-Dex~\cite{yuan2026force} & 2026 & Sharpa & Model-based & F, T, J & EE pose + finger joint targets & $\circ$ & \xmark & \cmark \\
ReDex~\cite{li2026redex} & 2026 & XHAND1 & Sim RL + real corr.\ + distill. & F, P & Fixed skills (flip, screwdriving) & $\circ$ & \xmark & \cmark \\
T-Rex fast loop~\cite{niu2026trex} & 2026 & Sharpa$\times$2 & Human video + robot demos & V, T, F, P & VLA action chunks + async tactile corr. & $\bigcirc$ & \xmark & \cmark \\
HACo~\cite{ye2026haco} & 2026 & Sharpa$\times$2 & Compliant demos + FM & V, T, J, P & Compliant arm + hand ref. & $\bigcirc$ & \xmark & \cmark \\
\addlinespace[3pt]
\multicolumn{9}{@{}l}{\textit{Explicit force control: loop closed on the desired force}} \\
Whole-hand force reg.~\cite{kim2026real} & 2026 & Robotis 5F & Model-based & P, O & Grasp + approach & $\bigcirc$ & \xmark & \cmark \\
Contact-implicit MPC~\cite{jiang2024contact} & 2024 & Allegro & Model-based & P, T, O & Long-horizon obj.\ goal & $\circ$ & \xmark & \xmark \\
Contact trust region~\cite{suh2025dexterous} & 2025 & Allegro & Model-based & P, O & Obj.\ goal & $\circ$ & \xmark & \cmark \\
Force-based grasping~\cite{zhao2026closing} & 2026 & XHAND1 & Sim RL & T, J, P, O & Scalar grip-force cmd.; target orientation & $\circ$ & \xmark & \cmark \\
\bottomrule
\end{tabularx}
\tabnote{a) Feedback at execution: V RGB; D depth/point cloud; P proprioception; J joint torque/current; T touch; F force/wrench; C sim contact; O object state. One code may cover different quantities (Appendix~\ref{supp:sensing}). Obj.: $\circ$ one/few; $\bigcirc$ a category; $\bullet$ broad geometries. X-hand: \cmark{} shared weights; R retrained per hand; \xmark{} none. DP diffusion policy; FM flow matching; EE end effector. DexTaG uses touch in training only. b) Shared only for contact-establishment primitives. c) Fingertips from mocap; no joint-angle input. d) Replay of offline-optimized (SPIDER) or sim-policy (ManipTrans) trajectories.}
\end{table}

Table~\ref{tab:s0-census} shows that existing work is unevenly distributed across the four categories. Learning-based methods concentrate in the first two, where most dexterous-hand controllers designed for reuse correct actions using only proprioception or object state and few add tactile observations; the last two are dominated by analytic and task-specific methods, and only recently has work used learning to achieve compliant regulation from contact feedback.

\subsection{Implicit Contact Handling: Closing the Loop on Proprioceptive and Object State}
\label{sec:s0-implicit}

The first category uses proprioception or object state as feedback and updates joint targets from current or historical observations, without observing contact explicitly. Finger or object motion indirectly reflects contact changes. This is currently the most common category, represented mainly by in-hand manipulation policies trained in simulation that adjust finger actions according to feedback at execution time. In simulation, DAPG, a policy-gradient method aided by a few demonstrations, acquired multiple dexterous skills~\cite{rajeswaran2017complex}; later, with domain randomization, policies trained only in simulation achieved in-hand reorientation and Rubik's Cube solving on physical dexterous hands~\cite{openai2018dexterous,akkaya2019rubik}, and were extended to vision-based cube reorientation on the Allegro hand~\cite{handa2022dextreme} and in-hand reorientation of objects of diverse shapes~\cite{chen2021system,chen2022visual}. In these policies, vision mainly supplies object state: with depth point clouds, a policy can also reorient objects whose shapes were unseen in training~\cite{chen2022visual}, and point-cloud representations also aid cross-object generalization~\cite{qin2022dexpoint}; Human2Sim2Robot guides simulation RL with the object trajectory and pre-grasp hand shape from a single human video~\cite{lum2025crossing}.

Even without contact signals, a policy can implicitly infer contact and object properties from proprioceptive history. Using rapid motor adaptation, Hora lets a fingertip controller trained only on cylinders rotate diverse objects from proprioceptive history alone~\cite{qi2022hand}. Whether such policies transfer to real hardware depends mainly on the mismatch in contact and actuator models; prior work directly learns the residual dynamics of actuators and contacts to narrow this gap~\cite{liu2025dexndm,jing2026contact}. However, their upper-layer interfaces are mostly fixed task parameters such as a rotation axis or a target orientation, which makes them hard for different upper-layer \rev{policies to invoke with a unified motion intent}.

To this end, a group of dexterous-hand controllers designed for reuse appeared in 2025--2026; they learn to convert upper-layer commands into joint actions. They sit between the intent source (a teleoperator, an imitation-learning policy, or a policy model such as a VLA or WAM) and the joints, and their training objective extends from completing a specific manipulation to executing a class of parameterizable references or interaction goals. TeleDexter trains a recurrent policy per object on consecutive fingertip and object-pose subgoals, so that the controller learns contact strategies between subgoals~\cite{li2026teledexter}; DexterityGen trains a diffusion prior on finger motions generated by simulation RL, and external commands select among the behaviors the prior supports~\cite{yin2025dexteritygen}; SimToolReal conditions on object pose sequences and Dex4D on object point trajectories~\cite{kedia2026simtoolreal,kuang2026dex4d}; GOTT separates approach, contact establishment, and object motion, establishing contact with shared learned primitives and then tracking the object trajectory with a pose-conditioned controller~\cite{liu2026gott}; and Play2Perfect adapts a prior pretrained in free space to precision insertion~\cite{lum2026play2perfect}. These controllers improve System~0 reusability, but most still correct actions from proprioception or object state alone, not from contact.

\subsection{Contact as Observation: Closing the Loop on Contact and Object State}
\label{sec:s0-observe}

The second category observes contact explicitly through tactile, torque, or current signals and corresponds to the contact and force sensing level: contact information serves to estimate contact and object state or to predict the contact outcomes of candidate actions, while the control objective remains the object orientation, rotation, or an upper-layer motion command. In in-hand manipulation, contact state is a key control variable. Rotating without Seeing uses tactile contact information to support object rotation~\cite{yin2023touch}, RotateIt distills a privileged teacher into depth and tactile observations~\cite{qi2023general}, and AnyRotate transfers tactile policies to real in-hand manipulation~\cite{yang2024anyrotate}; contact can also be estimated indirectly: work on the DLR Hand-II shows that joint position and torque feedback alone can sustain in-hand manipulation under force closure~\cite{sievers2022purely}. Explicit signals can also be combined with implicit inference: without tactile simulation, PTLD first trains a policy with privileged information in simulation, then uses real interaction data to train a latent-state estimator on tactile and proprioceptive histories, which replaces the privileged state at deployment~\cite{chen2026ptld}; WM-Craftnet fuses depth, touch, and proprioception in a recurrent state, providing historical context for object and contact state under occlusion~\cite{yin2026wmcraftnet}. Such skills can also be invoked by upper layers: IMCopilot trains atomic skills such as in-hand rotation with simulation RL, and its student policy, which reads short histories of proprioception and fingertip contact forces, can be invoked by an operator or a VLA~\cite{tang2026modevla}.

All these methods feed contact information to the controller as observations, but their signals represent different physical quantities. Binary signals indicate contact presence or contact region, tactile images and taxel arrays record local deformation or sensor responses, while normal resultant force, shear magnitude, directional tangential components, and local stress distribution are distinct mechanical quantities; forces regressed from tactile images are estimates, whose accuracy can be assessed against known loads or independent force-sensor readings (Appendix~\ref{supp:sensing} lists the measured quantities, estimated quantities, and control uses of each signal type). Information beyond contact, such as object state, can also be obtained by multimodal estimation: supporting contacts are often occluded by the fingers, so vision and touch can be fused to estimate in-hand object pose and shape~\cite{suresh2023neural,dikhale2026visuotactile}, or vision and proprioception combined to reason about contact~\cite{patil2026nocontactnoworries}.

In learning-based dexterous-hand controllers, contact information can describe the current state, predict how candidate actions affect contact, or supervise policy training. DexFLEX predicts the contact outcomes of candidate action chunks from the current tactile and proprioceptive state and selects an action that balances command following and contact stability~\cite{wan2026dexflex}. Dex-X reconstructs human hand--object interactions in simulation and generates tactile supervision from simulated contacts to train a policy; its distilled student still uses point-cloud, tactile, and proprioceptive feedback at deployment, reporting a 93\% success rate on real-robot cube grasping~\cite{chen2026dexx}. DexTaG uses contact patterns recorded by a human tactile glove as RL rewards and then distills a student policy that relies on vision and proprioception at deployment; human touch serves only as training supervision, so its deployment loop belongs to the first category~\cite{yang2026dextag}. A controller that uses newly acquired tactile feedback at deployment to estimate state or predict action outcomes, and adjusts its actions accordingly, forms a tactile closed loop. If touch only constructs training rewards or supervision, the deployed policy can still run on vision and proprioception alone\rev{, without tactile sensors on the real robot}.

Work relying on simulated touch also faces a fidelity problem. From hand--object interaction to control action, simulation errors can arise in four successive stages: hand--object and actuator dynamics, deformation of the sensor's elastic contact layer, generation of optical or electrical signals, and estimation of contact and force from those signals. Object-trajectory agreement reflects how well the simulation reproduces overall motion, whereas contact-layer deformation and sensor output must each be compared with the corresponding real measurements. Assessing how large-scale tactile simulation helps policy transfer requires comparing simulated signals with real sensor outputs and testing the policy in real-robot manipulation (Appendix~\ref{supp:tacsim} details the trade-offs of existing tools and works). Controllers that treat contact as observation mainly use tactile or torque feedback to estimate state and select actions, and usually do not explicitly prescribe how \rev{finger} motion responds to external forces \rev{and changes in contact state}.

\subsection{Force Response and Compliance: Closing the Loop on the Force--Motion Relation}
\label{sec:s0-compliance}

The third category corrects motion directly according to measured or estimated contact forces and corresponds to the force response and compliance level: the loop closes on the relation between force and motion, but a desired force is not the control objective. Impedance control prescribes the dynamic relation between motion deviation and contact force~\cite{hogan1985impedance}; admittance control converts measured or estimated forces into motion corrections; adaptive compliance further tunes stiffness and damping online; and underactuated and elastic structures adapt to contact passively at the mechanism level. Minimalist compliance control estimates the external wrench from motor current or voltage and feeds it to a task-space admittance controller; it suits dexterous hands without force sensors and can adjust motion to external forces while executing motion commands from a VLM, an imitation-learning policy, or a planner~\cite{shi2026minimalist}. Learning-based methods instead correct reference trajectories, joint targets, or action chunks according to tactile, torque, or contact histories. Such correction matters most in two settings. During data collection, the controller adjusts the operator's commands according to interaction feedback, which determines whether demonstrations reflect contact processes the robot can actually achieve. During deployment, it adjusts the action chunks issued by the upper-layer policy according to interaction feedback, which determines whether actions execute stably when contact changes.

In demonstration collection, kinematic retargeting~\cite{qin2023anyteleop,yin2025geometric} provides only a geometric motion reference, leaving grasp establishment and maintenance to the contact-execution layer, which corrects them according to robot feedback. Within this division of labor, where the operator supplies intent and the controller handles contact, FOMO-Dex corrects commands according to force feedback in task-contact coordinates~\cite{yuan2026force}, while ReDex distills a policy after finger-level compliant interactive correction~\cite{li2026redex}. Assisted teleoperation~\cite{yin2025dexteritygen,wan2026dexflex,hsieh2026dexscrew} and shared autonomy~\cite{cui2025sharedautonomy} adopt a similar division of labor, but their low-level controllers belong to the first two categories. Offline physics-aware retargeting can likewise use closed-loop controllers or trajectory optimization to generate executable demonstrations (Sec.~\ref{sec:data-retarget}).

During policy deployment, System~0 can correct action chunks according to newly arriving interaction feedback between two upper-layer replanning steps. T-Rex refines action chunks with an asynchronous tactile expert while a faster low-level thread tracks the arm and hand commands; its ablations show that removing touch lowers task success~\cite{niu2026trex}. HACo achieves active compliance through learning. It produces executable reference actions via compliant teleoperation, uses their discrepancy from the nominal commands and observed states as training supervision, and combines fingertip touch, which reflects the local contact response, with joint torques, which reflect loads transmitted along the finger kinematic chain, to generate compliant motion references, without directly predicting or tracking explicit force setpoints~\cite{ye2026haco}. With 20 trials on each of five contact-force-sensitive real-robot tasks, it reports an average success rate of 83\%, versus 35\% for the strongest baseline. Overall, the third category makes motion respond to external forces, but how much force to apply remains unspecified; this is the starting point of the fourth category.

\subsection{Explicit Force Control: Closing the Loop on the Desired Force}
\label{sec:s0-force}

The fourth category takes the desired contact force as the control objective, closes the loop on force itself, and corresponds to the explicit force control and force--position coordination level. Its theory is the most mature, but it is currently implemented mainly by analytic methods. Classical approaches first compute contact forces that keep the grasp in equilibrium and then track them with force or impedance control: for a given external load and contact locations, adjusting the internal forces in the null space of the grasp matrix changes the friction margin at each contact while keeping the net wrench on the object unchanged (Sec.~\ref{sec:form-dynamics})~\cite{bicchi1994forces}; hybrid force--position control prescribes force along constrained directions and motion along the rest~\cite{raibert1981hybrid}. For dexterous hands, the difficulty is that contacts change continually during manipulation and often occur on links without force sensors. Kim et al.~\cite{kim2026real} estimate contacts on each link from a tracked object model and proprioception and compute, in real time, a contact-force distribution that satisfies friction and actuator constraints, thereby allocating whole-hand contact forces and regulating internal grasp forces. On a 27-degree-of-freedom arm--hand system, the method maintains and recovers grasps under human perturbations. Such model-based methods can serve as standalone execution controllers or generate contact-rich training data~\cite{yang2025physics}.

When the contact mode switches, the contact constraints change, so force--motion coordination is hardest. Planning through contact searches over contact modes under quasi-static or quasi-dynamic assumptions and has been validated mainly on point-contact fingers or two-fingered hands~\cite{cheng2020contact,cheng2021contact}; Contact-implicit MPC~\cite{jiang2024contact}, Contact trust region~\cite{suh2025dexterous}, which respects unilateral contact, and Primitive-informed MPC~\cite{kucuktabak2026primitive} close the loop at control rates. These methods jointly plan contact sequences and contact forces, the most explicit realization of force--motion coordination.

By contrast, policy-learning methods with force as the control objective remain scarce. Zhao et al.~\cite{zhao2026closing} train a grasping policy for XHAND1 conditioned on a scalar grip-force command. Training takes place in simulation, with rewards computed from the target contact force and joint torques corresponding to the command. The policy is deployed directly on the real robot, with feedback including joint torques estimated from motor currents via calibration, and per-fingertip aggregated contact forces and contact centers. This work is among the first to bring an explicit grip-force command into a learning-based dexterous-hand controller, but its force-tracking accuracy has not been validated with independent force sensors. Beyond this, force targets enter learning mainly in two indirect ways: as training rewards, e.g., CHORD guides RL to reproduce human demonstrations with a contact-wrench-space reward~\cite{zhu2026dexterous}, while the deployed policy does not target force; or as policy outputs executed by a model-based compliant controller, e.g., DexForce constructs force-informed fingertip position targets from kinesthetic demonstrations and tracks them with an impedance controller~\cite{chen2025dexforce}, so force realization still relies on an analytic controller. For System~0 to accept both motion and force intents, three questions remain: how to represent the force target (per-finger resultant force, contact wrench, or internal grasp force), how to prioritize it relative to the motion reference, and how to measure force-tracking error independently \rev{without direct force sensing}.

\subsection{Reusability}
\label{sec:s0-reuse}

Among the methods in Table~\ref{tab:s0-census}, the controllers that different upper-layer policies can invoke mostly track motion targets; few regulate contact according to force feedback across multiple tasks. Some learning-based dexterous-hand controllers take fingertip targets, object poses, or object trajectories as commands and can be invoked by teleoperators, imitation-learning policies, or VLAs, but most correct actions using only proprioception or object state (Sec.~\ref{sec:s0-implicit}) and few incorporate tactile observations (Sec.~\ref{sec:s0-observe}); implementations that correct motion according to contact force or target a desired force are mostly analytic controllers or task-specific policies (Secs.~\ref{sec:s0-compliance} and~\ref{sec:s0-force}). All such reusable controllers covered in this survey take motion references or object goals as upper-layer commands (Table~\ref{tab:s0-census}). For learned controllers that take a desired contact force or wrench as the upper-layer command, cross-task reuse still lacks experimental validation. Building a general System~0 that upper layers can invoke therefore hinges on bringing the contact-handling capabilities of the last two categories into reusable dexterous-hand controllers. Sec.~\ref{sec:form-interfaces} describes the interfaces of such controllers, and Appendix~\ref{supp:bench} their reusability \rev{across upper-layer policies} \rev{and the corresponding} evaluation methods.

\section{System~1: The Motion-Policy Layer}
\label{sec:s1}

System~1 generates the motion for a single skill: taking vision and proprioception as its main inputs and conditioned on a skill goal or a subtask from System~2, it outputs wrist and finger motions and interaction intents, including the approach target, the hand shape at contact, and the target object pose (Fig.~\ref{fig:framework}). System~1 is the most studied layer in the dexterous manipulation literature and the main subject of recent research on imitation learning, vision-language-action models, and \rev{world action models}.

\begin{figure}[tp]
\centering
\resizebox{\linewidth}{!}{%
\begin{adjustbox}{max width=\linewidth}\begin{tikzpicture}[font=\scriptsize,
  m/.style={draw, rounded corners=2pt, line width=0.6pt, text width=2.75cm, align=flush center, inner sep=3pt},
  big/.style={m, draw=#1, fill=#1!5, minimum height=2.2cm},
  two/.style={m, draw=stwo, fill=stwo!8, minimum height=0.95cm},
  one/.style={m, draw=sone, fill=sone!8, minimum height=0.65cm},
  zero/.style={m, draw=szero, fill=szero!6, dashed, minimum height=0.8cm},
  io/.style={font=\tiny, text=black!65, align=flush center},
  inl/.style={font=\tiny, text width=2.7cm, align=flush center, inner sep=0pt},
  sub/.style={draw=sone!60, fill=sone!12, rounded corners=1pt, font=\tiny, minimum width=2.2cm, minimum height=0.36cm},
  arr/.style={-{Stealth[length=1.6mm]}, line width=0.55pt},
  ttl/.style={font=\scriptsize\bfseries, text width=3.0cm, align=flush center, inner sep=0pt},
  ex/.style={io, text width=3.0cm, anchor=north},
  grp/.style={font=\footnotesize\bfseries, text=#1}]
\node[grp=sone] at (3.2,1.12) {Motion-policy-centric models};
\node[grp=stwo] at (11.2,1.12) {Planning + skill calls};
\draw[black!40, line width=0.6pt, dash pattern=on 3pt off 2pt] (8.0,1.3) -- (8.0,-5.0);
\foreach \x/\t/\s in {0/{(a) Specialist}/{task-specific}, 3.2/{(b) VLA}/{vision-language-action}, 6.4/{(c) WAM}/{\rev{world action model}},
  9.6/{(d) Dual-system}/{planning / preview}, 12.8/{(e) Agent + tools}/{foundation model}}
  \node[ttl] at (\x,0.42) {\t\\[-1pt]{\tiny\mdseries\color{black!65}\s}};
\begin{scope}[xshift=0cm]
\node[io] (ia) at (0,-0.12) {Image/points + proprio.};
\node[big=sone, anchor=north] (ua) at (0,-0.5) {};
\node[inl, text=sone!80!black, anchor=north] at (0,-0.6) {Image / point encoder};
\node[inl, text=black!50, anchor=north] at (0,-0.9) {reusable pretrained\\representation};
\node[sub] at (0,-2.25) {Action head};
\end{scope}
\begin{scope}[xshift=3.2cm]
\node[io] (ib) at (0,-0.12) {Image + instruction};
\node[big=sone, anchor=north] (ub) at (0,-0.5) {};
\node[inl, text=sone!80!black, anchor=north] at (0,-0.6) {VLM backbone};
\node[inl, text=stwo!80!black, anchor=north] at (0,-0.9) {(optional) language\\subtask};
\node[sub] at (0,-2.25) {Action expert};
\end{scope}
\begin{scope}[xshift=6.4cm]
\node[io] (ic) at (0,-0.12) {Image + instruction};
\node[big=sone, anchor=north] (uc) at (0,-0.5) {};
\node[inl, text=sone!80!black, anchor=north] at (0,-0.6) {Video/world backbone};
\node[draw=sone!50, fill=white, rounded corners=1pt, font=\tiny, minimum width=2.2cm, minimum height=0.36cm, align=center] (fv) at (0,-1.35) {Future states /\\pred.\ features};
\node[sub] (fa) at (0,-2.25) {Actions};
\draw[{Stealth[length=1.2mm]}-{Stealth[length=1.2mm]}, sone!70] (fv) -- (fa);
\end{scope}
\begin{scope}[xshift=9.6cm]
\node[io] (id) at (0,-0.12) {Image + instruction};
\node[two, anchor=north] (ud) at (0,-0.5) {System~2\\{\tiny VLM planner /\\video preview}};
\node[one, anchor=south] (ad) at (0,-2.7) {System~1: policy};
\draw[arr] (ud) -- node[right, io]{plan} (ad);
\end{scope}
\begin{scope}[xshift=12.8cm]
\node[io] (ie) at (0,-0.12) {Image + instruction};
\node[two, anchor=north] (ue) at (0,-0.5) {System~2: agent\\{\tiny foundation model;\\s to tens of s/call}};
\node[one, anchor=south] (ae) at (0,-2.7) {Skills, code,\\waypoints};
\draw[arr] (ue) -- node[right, io]{tool call} (ae);
\draw[arr, dashed, black!45] ([xshift=-1.0cm]ae.north) -- ([xshift=-1.0cm]ue.south);
\end{scope}
\foreach \i/\x/\lab/\ex in {a/0/{action\\chunks}/{DP3, ManiFlow, DexWild, DexUMI},
  b/3.2/{action\\chunks}/{DexVLA, Being-H0, VITRA, EgoScale, UniDex-VLA},
  c/6.4/{action\\chunks}/{mimic-video, TacSushi, DexTacWAM, PointWAM},
  d/9.6/{action\\chunks}/{DexGraspVLA, RoboDexVLM, Large Video Planner, TC-IDM},
  e/12.8/{}/{GPT-6 Astra, Claude Opus 5.5; LLM-written rewards}} {
  \draw[arr] (\x,-0.23) -- (\x,-0.5);
  \node[zero, anchor=north] (z\i) at (\x,-3.4) {System~0 (opt.)\\contact executor};
  \draw[arr] (\x,-2.7) -- node[right, io, inner sep=1.5pt]{\lab} (\x,-3.4);
  \node[ex] at (\x,-4.3) {\ex};
}
\end{tikzpicture}\end{adjustbox}%
}
\caption{Five forms of policy models for dexterous hands. The three forms on the left center on the motion policy and match the groups in Table~\ref{tab:s1-census}; the two forms on the right additionally contain a System~2 (Section~\ref{sec:s2}), with (d) illustrated by explicit planning or foresight. WAMs learn actions through predictive representations or through future-state supervision during training. Dashed boxes: optional, independently attachable System~0 contact-execution modules.}
\label{fig:policy}
\end{figure}
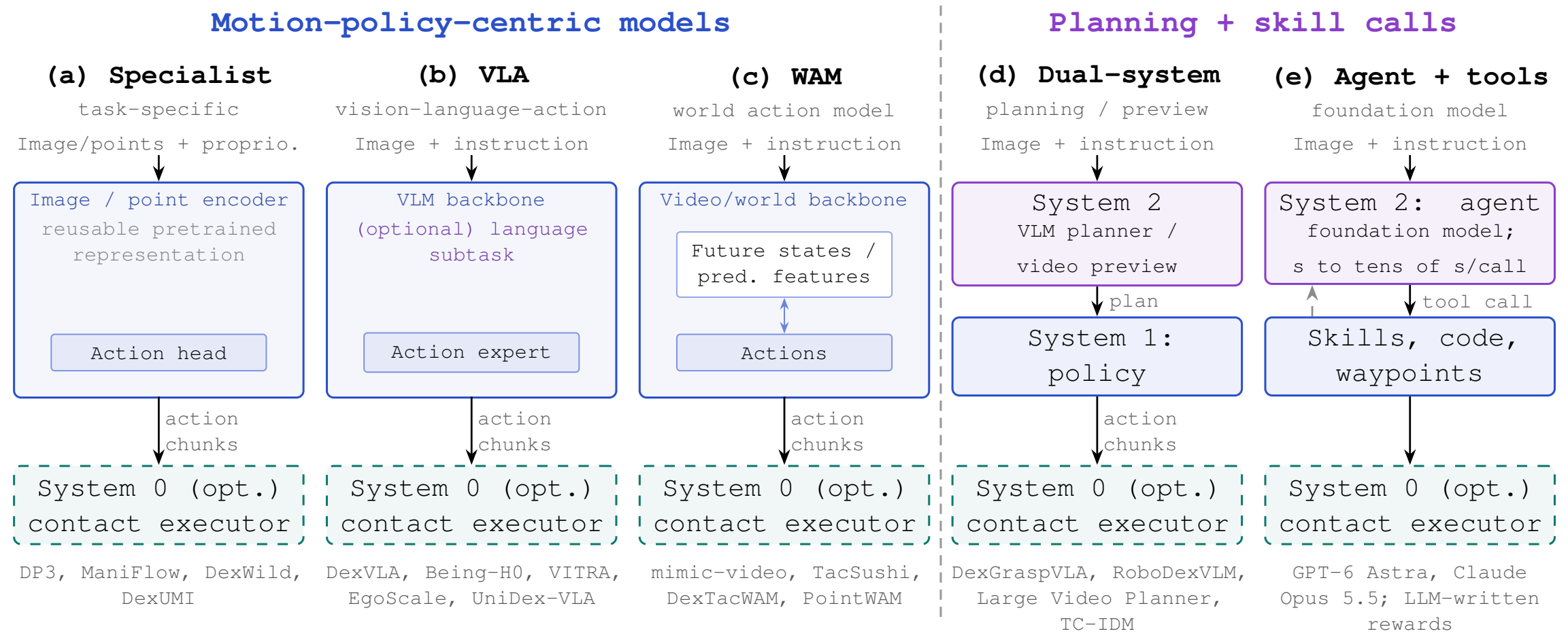

This section reviews specialist policies, vision-language-action (VLA) models, and \rev{world action models} (WAMs) in turn, the three forms on the left of Fig.~\ref{fig:policy}. The dual-system models and general-purpose foundation models on the right of Fig.~\ref{fig:policy} also contain System~2 and are discussed in Sec.~\ref{sec:s2}. In addition, a foundation-model agent can partly take on System~1 by issuing waypoints or code through tool calls in an agent framework (harness), or by invoking post-trained policies (Sec.~\ref{sec:s2-general}). Table~\ref{tab:s1-census} lists the training data, output form, and representative tasks of these three model classes, with tasks in three categories: pick-and-place; tool use or bimanual coordination; and in-hand adjustment. VLAs and WAMs have so far been validated mainly on the first two, whereas in-hand manipulation results come mostly from simulation-based reinforcement learning (Secs.~\ref{sec:s0-implicit} and~\ref{sec:s0-observe}); recent works have also achieved in-hand manipulation through imitation learning, autonomous interaction data, or real-world post-training~\cite{xu2026cgp,he2026playpolicy,zhu2026vlapost}.

\begin{table}[tp]
\caption{Representative System~1 works, grouped by model architecture\textsuperscript{a)}}
\label{tab:s1-census}
\scriptsize
\setlength{\tabcolsep}{1.2pt}
\newcolumntype{Y}{>{\RaggedRight\arraybackslash}X}
\newcolumntype{H}[1]{>{\RaggedRight\arraybackslash}p{#1}}
\newcolumntype{C}[1]{>{\centering\arraybackslash}p{#1}}
\begin{tabularx}{\textwidth}{@{}YcH{14.5mm}H{11.5mm}C{8.5mm}cc@{\hspace{1.6mm}}p{0pt}@{\hspace{1.6mm}}YcH{14.5mm}H{11.5mm}C{8.5mm}cc@{}}
\toprule
Method & Year & Hand & Data & Out. & Task & T/F && Method & Year & Hand & Data & Out. & Task & T/F \\\midrule
\multicolumn{7}{@{}l}{\textit{Specialist policies}} && \multicolumn{7}{@{}l}{\textit{Vision-language-action models (VLA)}} \\
\multicolumn{7}{@{}l}{\hspace{1em}Imitation learning} && Shared autonomy~\cite{cui2025sharedautonomy} & 2025 & XHAND1 & Tele+A+I & Jt & G & T \\
DIME~\cite{arunachalam2022dexterous} & 2022 & Allegro & Tele & Jt & I & \xmark && DexVLA~\cite{wen2025dexvla} & 2025 & Inspire & R+Tele & Jt & G & \xmark \\
DP3~\cite{ze20243d} & 2024 & Allegro, etc. & S+Tele & Jt & M & \xmark && Being-H0~\cite{luo2025being} & 2025 & Inspire & H+Tele & Tok$\to$Jt & G & \xmark \\
DexCap~\cite{wang2024dexcap} & 2024 & LEAP$\times$2 & H & W+Rt & M & \xmark && VITRA~\cite{li2025scalable} & 2025 & XHAND1 & H+Tele & W+Rt & M & \xmark \\
HATO~\cite{lin2024visuotactile} & 2024 & Ability$\times$2 & Tele & Jt & M & T && EgoVLA~\cite{yang2025egovla} & 2025 & Inspire$\times$2 & H+S & W+Rt & M & \xmark \\
DexForce~\cite{chen2025dexforce} & 2025 & Allegro & Tele & Tip & M & F && OmniVTLA~\cite{cheng2025omnivtla} & 2025 & 4-finger (unspec.) & Tele & Jt & G & T \\
ManiFlow~\cite{yan2025maniflow} & 2025 & Ability$\times$2, Inspire$\times$2 & Tele & Jt & M & \xmark && EgoScale~\cite{zheng2026egoscale} & 2026 & Sharpa$\times$2 & H+Tele & W+Rt & M & \xmark \\
DexWild~\cite{tao2025dexwild} & 2025 & LEAP V2 Advanced & H+Tele & W+Rt & M & \xmark && UniDex-VLA~\cite{zhang2026unidex} & 2026 & Inspire, etc. & H+Tele & Fn & M & \xmark \\
ViTacFormer~\cite{heng2025vitacformer} & 2025 & Sharpa$\times$2 & Tele & Jt & M & T && GR-Dexter~\cite{wen2026grdexter} & 2025 & ByteDexter$\times$2 & R+H+Tele & Jt+Tip & M & \xmark \\
DexUMI~\cite{xu2025dexumi} & 2025 & XHAND1, Inspire & H & Jt & M & T && Being-H0.5~\cite{luo2026beingh05} & 2026 & Inspire, etc. & R+H+\allowbreak S+Tele & Sl & M & \xmark \\
KineDex~\cite{zhang2025kinedex} & 2025 & XHAND1 & Tele & Jt+F & M & T && XL-VLA~\cite{jiang2026xlvla} & 2026 & 4 hands & Tele & Lt & G & \xmark \\
DexScrew~\cite{hsieh2026dexscrew} & 2026 & XHAND1 & S+Tele & Jt & M & T && InDex~\cite{pang2026index} & 2026 & Inspire & R+Tele & In & G & \xmark \\
Contact-Grounded Policy~\cite{xu2026cgp} & 2026 & Allegro V5 & Tele & Jt & I & T && DeCAL~\cite{fu2026decal} & 2026 & Sharpa$\times$2 & R+Tele & Jt & M & T \\
\multicolumn{7}{@{}l}{\hspace{1em}Real-world post-training} && Hand-in-the-Loop~\cite{li2026handitl} & 2026 & ByteDexter V2$\times$2 & Tele+I & Jt & M & \xmark \\
FISH~\cite{haldar2023teach} & 2023 & Allegro & Tele+RL & Jt & I & \xmark && MoDE-VLA~\cite{tang2026modevla} & 2026 & Sharpa$\times$2 & Tele & Jt & M & T+F \\
Residual RL~\cite{ankile2025residual} & 2025 & OyMotion$\times$2 & Tele+RL & Jt & M & \xmark && VLA post-training~\cite{zhu2026vlapost} & 2026 & Wuji$\times$2 & Tele+I+RL & Jt & I & \xmark \\
RFS~\cite{su2026rfs} & 2026 & LEAP & S+I+RL & Jt & G & \xmark && \multicolumn{7}{@{}l}{\textit{\rev{World action models} (WAM)}} \\
PlayPolicy~\cite{he2026playpolicy} & 2026 & Sharpa & Tele+A & Jt & I & \xmark && VPP~\cite{hu2024video} & 2024 & XHAND1 & VG+Tele & Jt & M & \xmark \\
\multicolumn{7}{@{}l}{\hspace{1em}Grasp generation} && mimic-video~\cite{pai2025mimicvideo} & 2025 & mimic hand$\times$2 & VG+Tele & Jt & G & \xmark \\
UniDexGrasp~\cite{xu2023unidexgrasp} & 2023 & Shadow (sim) & S & Gp & G & \xmark && TacSushi~\cite{hu2026tacsushi} & 2026 & Shadow (4-finger) & VG+Tele & Jt & M & T \\
DexDiffuser~\cite{weng2024dexdiffuser} & 2024 & Allegro & S & Gp & G & \xmark && ME-Dex 1.0~\cite{zhang2026medex} & 2026 & Xynova Flex2 & VG+R+S & Jt & G & T$^\dagger$ \\
D(R,O)~\cite{wei2024mathcaldro} & 2024 & LEAP (+3 sim) & S & Gp & G & \xmark && DexTacWAM~\cite{yuan2026dextacwam} & 2026 & Sharpa$\times$2 & VG+Tele & Jt & M & T \\
DexGraspNet 2.0~\cite{zhang2024dexgraspnet} & 2024 & LEAP & S & Gp & G & \xmark && PointWAM~\cite{park2026pointwam} & 2026 & Inspire$\times$2 & H+Tele & 3D & M & \xmark \\
Dexonomy~\cite{chen2025dexonomy} & 2025 & Shadow & S & Gp & G & \xmark && P$^3$-WAM~\cite{wu2026p3wam} & 2026 & Unspec. (qual.) & VG+H & W+Rt & G & \xmark \\
T(R,O) Grasp~\cite{fei2025trograsp} & 2025 & XHAND1, LEAP (+3 sim) & S & Gp & G & \xmark && GR00T 2~\cite{nvidia2026gr00t2} & 2026 & Sharpa$\times$2; XHAND1 \mbox{Pro-U$\times$2} & R+H+Tele & W+Jt & M & \xmark \\
\bottomrule
\end{tabularx}
\tabnote{a) Groups as in Secs.~\ref{sec:s1-il}--\ref{sec:s1-wam}. Data: Tele real-robot demos; H human video/mocap; R cross-embodiment robot; VG video-generation pretraining; S sim; RL real-world RL; I intervention; A autonomous. Output: Jt joints; Tip fingertips; F fingertip forces; W wrist; Rt retargeted fingers; Gp grasp pose; Tok$\to$Jt hand tokens $\to$ joints; Fn function-aligned; Sl action slots; Lt latent actions; In grasp intent; 3D 3D trajectories. Task: G pick-and-place; M tool/bimanual; I in-hand. T/F (tactile/force input): T touch; F force/torque; $^\dagger$ leaderboard omits current touch. EgoVLA: sim only.}
\end{table}

\subsection{Specialist Policies}
\label{sec:s1-il}

Specialist policies are trained for a single task or task family and typically consist of a visual or point-cloud encoder and an action-prediction head (Fig.~\ref{fig:policy}(a)); the encoder may reuse pretrained visual representations. By learning paradigm and output form, we divide them into imitation learning, real-world post-training, and grasp generation (Table~\ref{tab:s1-census})\rev{, and discuss the tasks and limitations of each}.

\lead{Imitation learning.} Low-cost teleoperation (Sec.~\ref{sec:data-routes}) has turned imitation learning from a means of accelerating reinforcement learning into a paradigm of its own, with representative works including DIME~\cite{arunachalam2022dexterous} and single-camera teleoperation transferable across dexterous hands~\cite{qin2022one}; DexCap uses portable motion capture to collect demonstrations without the robot~\cite{wang2024dexcap}. Building on this, generative policies represent the multiple feasible motions under one observation as an action distribution: DP3 (3D Diffusion Policy) learns dexterous skills from few demonstrations with compact point-cloud features~\cite{ze20243d}, and ManiFlow generates high-dimensional dexterous actions in one or two steps via consistency flow training~\cite{yan2025maniflow}.

Contact-rich skills depend on both motion and force; using only the executed trajectory as the action label loses the force control needed to produce it. DexForce builds force-informed fingertip position targets from the motion and force observations of kinesthetic demonstrations and executes them with an impedance controller~\cite{chen2025dexforce}. KineDex also uses hand-over-hand kinesthetic teaching, recording vision, proprioception, and touch synchronously; its policy predicts both actions and fingertip target forces, executed with force control at deployment; on nine contact-rich XHAND1 tasks, its average success rate is 74.4\%, 57.7 percentage points above a variant without force control (16.7\%)~\cite{zhang2025kinedex}. DexScrew combines simulation and demonstration: it first learns a finger-rotation skill by reinforcement learning in simulation with simplified object models, then uses it as a skill primitive in teleoperation to collect real-world tactile data and train a tactile behavior-cloning policy; in real-world screwing on XHAND1, the full model reaches a progress ratio of 95.0\%, falling to 69.2\% without tactile and history inputs~\cite{hsieh2026dexscrew}. Other policies take touch as an observation alongside vision and proprioception, for in-hand rotation~\cite{yuan2023robot}, bimanual skills~\cite{lin2024visuotactile}, and fine manipulation~\cite{heng2025vitacformer}. For example, in a step where the XHAND1 fingers are occluded and hand shape alone cannot tell whether salt has been picked up, touch raises DexUMI's cumulative success rate up to that stage from 15\% to 75\%~\cite{xu2025dexumi}. Contact-Grounded Policy jointly predicts future robot states and touch, which a learned contact-consistency mapping converts into compliance-controller targets; on real-world in-hand box flipping with the Allegro hand, its success rate is 80\% (15 consecutive trials), versus 60\% for a visuotactile diffusion policy~\cite{xu2026cgp}.

\lead{Real-world post-training.} Imitation learning is bounded by demonstration quality, which real-world reinforcement learning can partly remedy. FISH fine-tunes an imitation policy on hardware with interactive residual learning~\cite{haldar2023teach}; Residual off-policy RL learns residuals for high-DoF dexterous hands on top of a frozen behavior-cloning policy~\cite{ankile2025residual}, RFS adapts a flow-matching policy on the LEAP Hand via residual flow steering~\cite{su2026rfs}, and human intervention can directly supply corrective data~\cite{li2026handitl}. PlayPolicy first clones a play policy from a few minutes of human teleoperated ``play'' data, which then autonomously collects hours of interaction data to train a world model that guides model predictive control; in arbitrary-goal reorientation with the Sharpa hand, its simulated success rate (0.6\,rad tolerance) is 91.4\%, versus 53.9\% for hindsight-relabeled behavior cloning, and it matches reinforcement learning with about 1/490 of the interaction data; its real-world success rate is 90.0\%~\cite{he2026playpolicy}.

\lead{Grasp generation.} Grasping is the most studied skill among specialist policies, and its core is determining the hand shape at contact. Grasp generation has shifted from analytical and optimization methods to generative ones: ContactGrasp and Grasp'D synthesize grasps driven by contact~\cite{brahmbhatt2019contactgrasp,turpin2022graspd}, DexDiffuser samples grasps with a diffusion model~\cite{weng2024dexdiffuser}, UniDexGrasp learns a grasping policy that generalizes across objects~\cite{xu2023unidexgrasp}, and GenDexGrasp, D(R,O), and CEDex use cross-hand contact or interaction representations so that one model serves different hands~\cite{li2022gendexgrasp,wei2024mathcaldro,wu2025cedex}. T(R,O) Grasp performs diffusion over a graph of hand--object spatial transformations; evaluated with 10 unseen objects and 100 real-world grasps on each of XHAND1 and LEAP, it achieves success rates of 91\% and 90\%~\cite{fei2025trograsp}. These models train mainly on large-scale simulated grasp data (Sec.~\ref{sec:data-matrix}) and output grasp poses or proposals, \rev{giving targets for approach and contact}.

\subsection{Vision-Language-Action Models}
\label{sec:s1-fm}

VLAs generate actions from vision, language, and robot state, typically by attaching an action head to a large pretrained vision-language backbone and predicting action chunks via diffusion, flow matching, or direct regression~\cite{wen2025dexvla,wen2026grdexter,yang2025egovla,jiang2026xlvla}. They combine general pretraining with target-task adaptation, supplement robot demonstrations with human video, cross-embodiment robot data, or image-text data, and their action outputs fulfill the role of System~1 (Fig.~\ref{fig:policy}(b)). Compared with grippers, dexterous hands pose three difficulties for VLAs. First, actions are high-dimensional and hand-specific. Gripper actions are usually a wrist pose and an opening width, whereas dexterous-hand actions also include many finger joints whose number and arrangement vary across hands; bimanual action representations can approach a hundred dimensions, e.g., GR-Dexter's 88-dimensional action covers arm and hand joints, end-effector poses, and fingertip positions~\cite{wen2026grdexter}. Different dexterous hands differ in joint count, ordering, and kinematics, so cross-hand training must align these representations. Second, dexterous-hand robot data are scarce, and supplementing motion experience with human video requires handling the morphological gap between human and robot hands. Third, contact states are hard to observe and change quickly. Finger contact occurs at the millimeter scale and is often occluded by the hand itself, so action chunks must be corrected promptly from contact feedback during execution; \rev{this can be done by the VLA itself or delegated to System~0}.

\lead{Hand action representations.} For the first difficulty, existing works use five types of hand action representation. The first directly outputs the joints of a specific hand~\cite{wen2025dexvla}; GR-Dexter also outputs fingertip positions as explicit geometric auxiliary targets~\cite{wen2026grdexter}. The second outputs human-hand parameters that are retargeted to robot joints via Eq.~(\ref{eq:retarget}): EgoScale supervises relative wrist motion and 21 human-hand keypoints, then retargets them by optimization into the 22-dimensional joint space of the Sharpa hand~\cite{zheng2026egoscale}; EgoVLA represents the fingers with 15 principal components of the MANO hand model and, at deployment, maps fingertip positions to Inspire-hand joint commands with a small network~\cite{yang2025egovla}. The third maps different hands into a shared space. UniDex-VLA assigns functionally equivalent joints (e.g., index flexion or thumb opposition) to common coordinates~\cite{zhang2026unidex}; Being-H0.5 aligns the human wrist pose to an end-effector subspace and writes finger joints into reserved ``fine manipulation'' slots, so that all embodiments share one action vector~\cite{luo2026beingh05}; XL-VLA trains an encoder--decoder pair per hand and builds a shared latent action space with a reconstruction loss and a cross-hand pinch-distance alignment loss; on 10 real-world tasks with four hands (Ability, Inspire, XHAND1, and Paxini DexH13), it raises the average success rate from 0.32 for $\pi_0$ fine-tuned in the raw joint space to 0.72~\cite{jiang2026xlvla}. The fourth tokenizes hand motion at the part level and maps the tokens to robot joints with a regression head~\cite{luo2025being}. The fifth reuses the end-effector motion representation of gripper VLAs and additionally predicts a scalar ``grasp intent'', from which a conditional diffusion decoder generates multi-joint hand actions. InDex thereby transfers a gripper-pretrained VLA to the 6-DoF Inspire hand, raising the average success rate of $\pi_{0.5}$ from 50.3\% to 85.8\% in simulation and from 71\% to 83\% on hardware~\cite{pang2026index}. The action representation thus determines both which data can jointly supervise the policy and how its outputs map to the target hand.

\lead{Incorporating human data.} For the second difficulty, most dexterous-hand VLAs pretrain on human video or motion capture and transfer human-hand motion to robot hands through the representations above: EgoScale and EgoVLA by retargeting~\cite{zheng2026egoscale,yang2025egovla}, VITRA by treating the human hand directly as a dexterous end effector~\cite{li2025scalable}, Being-H0 and Being-H0.5 by motion tokens and unified action slots, respectively~\cite{luo2025being,luo2026beingh05}, and GR-Dexter by mixing hundreds of hours of egocentric human data with 3D hand tracking with cross-embodiment robot data and teleoperation data~\cite{wen2026grdexter}. In EgoVLA's simulated evaluation, removing human-video pretraining lowers the success rate on short-horizon tasks with seen backgrounds from 77.8\% to 64.6\%, and the model without robot-data fine-tuning has zero success~\cite{yang2025egovla}. Human data provide motion and interaction priors, and robot data adapt these priors to the target platform (Sec.~\ref{sec:data-matrix}).

\lead{Contact and post-training.} For the third difficulty, existing works feed touch directly into VLAs. OmniVTLA unifies vision-based and force-based tactile sensors with a semantically aligned tactile encoder~\cite{cheng2025omnivtla}; DeCAL, on a bimanual Sharpa Wave platform, modulates the strength of tactile injection with contact-aware gating and jointly predicts future visual and tactile latents during training, reaching an average success rate of 71\% on six tasks, about 15 percentage points above the strongest baseline~\cite{fu2026decal}. The benefit of touch, however, also depends on the division of decisions and the fusion scheme: in a shared-autonomy study, adding touch directly to a unified arm--hand VLA lowers the success rate from 95\% to 82\%, whereas adding it to a dedicated hand policy improves performance~\cite{cui2025sharedautonomy}. MoDE-VLA injects force and touch into a pretrained VLA residually and uses IMCopilot, an in-hand rotation skill trained by reinforcement learning in simulation, as a callable low-level skill, completing long-horizon tasks such as apple peeling~\cite{tang2026modevla}. Another work builds a post-training pipeline from a hand-action codec, supervised fine-tuning, DAgger, and latent-space residual reinforcement learning, succeeding in all 20 trials on each of five real-world tasks, including in-hand reorientation~\cite{zhu2026vlapost}.

\subsection{\rev{World Action Models}}
\label{sec:s1-wam}

WAMs combine future-state prediction with action learning, using predicted images, touch, or 3D trajectories to aid skill-action generation (Fig.~\ref{fig:policy}(c)). Future predictions can serve as action conditions at deployment or as auxiliary supervision in training. By contrast, video rollouts in System~2 serve as subtask plans executed by a separate lower-level policy (Sec.~\ref{sec:s2-dual}). The core difficulty of WAMs is aligning predictive representations with high-dimensional hand actions: video latents describe spatiotemporal changes over the whole frame, whereas action generation must extract fine-grained arm and hand motion from them, especially finger motion, which occupies a small part of the image and is often occluded.

\lead{Architecture and coupling.} Most video-driven dexterous-hand WAMs build on a pretrained video-generation backbone, attach an action expert or decoder, and adapt it with robot demonstrations~\cite{pai2025mimicvideo,zhang2026medex,yuan2026dextacwam,wu2026p3wam}; future prediction couples to action learning in three ways: predictive features, joint denoising, or auxiliary supervision. In the first, an action decoder reads video latents: mimic-video maps the motion in video latents to robot commands with an inverse-dynamics decoder~\cite{pai2025mimicvideo}; VPP aggregates the predictive features of a video diffusion model with a Video Former and outputs actions with a diffusion policy, training prediction and action in two stages, and is validated on the 12-DoF XHAND1~\cite{hu2024video}. In the second, video and actions are denoised jointly: GR00T 2 denoises future video latents and actions with one diffusion Transformer, letting action tokens attend to the future frames being generated~\cite{nvidia2026gr00t2}; ME-Dex 1.0 has video, tactile, and action experts that share attention in intermediate layers and are denoised together~\cite{zhang2026medex}; P$^3$-WAM attaches an action expert to the Wan2.2 video diffusion model via low-rank adaptation and supports three modes in one model: recovering hand motion from video, generating video from hand motion, and generating both jointly~\cite{wu2026p3wam}. In the third, future prediction provides auxiliary supervision in training: TacSushi uses future frames, task progress, contact risk, and tactile summaries as auxiliary prediction targets, with the prediction decoders used only in training; in ablations, removing this supervision lowers the in-distribution success rate from 68.3\% to 36.7\%~\cite{hu2026tacsushi}\rev{, showing that these auxiliary targets contribute substantially to policy learning}.

\lead{Aligning hand actions.} The hand action representation determines how a WAM uses human video and robot demonstrations. One line has the model predict human-hand motion, which is then retargeted to robot actions: P$^3$-WAM represents both hands with MANO parameters and assigns one action token each to the camera and the two hands per frame~\cite{wu2026p3wam}; PointWAM takes colored point clouds as input and jointly predicts the 3D trajectories of scene points and both hands~\cite{park2026pointwam}. Hand trajectories extracted from human video can thus supervise the model together with scene changes; human-video pretraining raises PointWAM's average success rate on DexJoCo by 56.9 percentage points~\cite{park2026pointwam}. Another line outputs robot joints directly, with the action expert learning the mapping between video latents and joints from a few real-world demonstrations~\cite{pai2025mimicvideo,zhang2026medex,yuan2026dextacwam}.

\lead{Tactile observation and prediction.} Vision can hardly observe contact and force at occluded locations, so several recent works include touch in the model's observations and predictions~\cite{hu2026tacsushi,zhang2026medex,yuan2026dextacwam}. TacSushi fuses fingertip touch by gating rather than direct concatenation~\cite{hu2026tacsushi}. DexTacWAM encodes touch per fingertip, aggregates it into a tactile latent with a finger- and hand-pose-aware compressor, and injects it into a video diffusion model; on six contact-rich tasks, its average score is 70.6 versus 38.0 for the strongest baseline, and removing tactile modeling lowers the average score on four tasks from 74.7 to 26.6~\cite{yuan2026dextacwam}. ME-Dex 1.0 maps tactile sensors of different hands and layouts into a shared space with a canonical hand model and a unified tactile autoencoder, and jointly generates future touch and actions~\cite{zhang2026medex}. However, its public RoboTwin leaderboard configuration zeroes the current tactile frame~\cite{machedex2026code}, so that result does not reflect real-time tactile feedback.

\section{System~2: The Task-Semantics Layer}
\label{sec:s2}

System~2 makes task decisions: given an instruction and a scene, it determines which object and part to manipulate, which skills to use, and in what order. By form, the structures taking on this role fall into two classes, corresponding to the two forms on the right of Fig.~\ref{fig:policy}. One is the dual-system model: a slow module (a vision-language model (VLM), a video generation model, or a general-purpose foundation model) decomposes the instruction into subtasks, object-level goals, or skill calls, rehearses future scenes, or outputs feature vectors internal to the model (latent representations), on which a trained action policy then acts. The other is general-purpose foundation models intervening directly in the lower layers: generating rewards and tasks for them (mainly at training time), or directly outputting or correcting actions at runtime. The two are not mutually exclusive, since the planner in a dual-system model may itself be an off-the-shelf general-purpose model. We classify works by what they deliver downward: those delivering subtasks or skill calls are dual-system models, and those generating rewards or directly outputting or correcting actions belong to the second class. This section reviews the two in turn and then analyzes the trend of System~2 and System~1 merging. Table~\ref{tab:s2-census} lists the representative systems validated on dexterous hands covered in this survey, grouped to match Secs.~\ref{sec:s2-dual}--\ref{sec:s2-general}.

\begin{table}[tp]
\caption{Representative System~2 works validated on dexterous hands, grouped by form\textsuperscript{a)}}
\label{tab:s2-census}
\scriptsize
\setlength{\tabcolsep}{2.2pt}
\begin{tabularx}{\textwidth}{@{}Q{26mm}cQ{20mm}cQ{18mm}ccZQ{21mm}@{}}
\toprule
System & Year & Dexterous hand & \makecell{Explicit\\decomp.} & Delivers & \makecell{Joint\\training} & \makecell{Acts\\at} & S2 / S1 rate & S0 \\\midrule
\multicolumn{9}{@{}l}{\textit{Dual-system models (Fig.~\ref{fig:policy}(d))}} \\
DexGraspVLA~\cite{zhong2025dexgraspvla} & 2025 & PsiBot & \cmark & Bounding box & \xmark & Run & Event-triggered / 20\hz & --- \\
RoboDexVLM~\cite{liu2025robodexvlm} & 2025 & Inspire & \cmark & Skill calls & \xmark & Run & 18$\sim$36\,s/inference / --- & Force-threshold closure \\
Large Video Planner~\cite{chen2025lvp} & 2025 & Inspire (G1) & \cmark & Human-hand video & \xmark & Run & 3\,s clip (min.\ to gen.) / open loop & --- \\
TC-IDM~\cite{mi2026tcidm} & 2026 & BrainCo, Inspire (qual.) & \cmark & Tool traj.\ / human-hand video & \xmark & Run & --- & --- \\
DexHoldem~\cite{chen2026dexholdem} & 2026 & Shadow (real) & \cmark & Primitive calls & \xmark & Run & --- / 10\hz & --- \\
GR00T N1~\cite{bjorck2025gr00t} & 2025 & Fourier (GR-1) & \xmark & Latent & \cmark & Run & 10 / 120\hz & --- \\
Helix~\cite{figure2025helix} & 2025 & Figure 02 & \xmark & Latent & \cmark & Run & 7$\sim$9 / 200\hz & --- \\
$\Psi_0$~\cite{wei2026psi0} & 2026 & Dex3-1 (G1) & \xmark & Latent & \xmark & Run & --- / 30\hz & Sim RL (lower body only) \\
Helix 02~\cite{figure2026helix02} & 2026 & Figure 03 & \xmark & Latent & --- & Run & --- / 200\hz & Learned whole-body ctrl, 1\khz \\
\multicolumn{9}{@{}l}{\textit{General-purpose foundation models (Fig.~\ref{fig:policy}(e))}} \\
Eureka~\cite{ma2023eureka} & 2023 & Shadow (sim) & \xmark & Reward & \xmark & Train & n/a & Sim RL \\
Language to Rewards~\cite{yu2023language} & 2023 & Shadow (Franka, sim) & \xmark & Reward & \xmark & Run & Once per instr.\ / MPC per step & MPC \\
GPT-6 Astra (as policy)~\cite{galbot2026astra} & 2026 & Sharpa, Allegro (sim) & \xmark & Actions / corrections & \xmark & Run & 20\hz steps; sim paused at inference & --- \\
GPT-6 Astra (in-context learning)~\cite{sensenova2026astra} & 2026 & DexJoCo, Bench2Dex (sim); Wuji (real) & Partial & Actions / code & \xmark & Run & Paused at inference; exec.\ 20$\sim$30\hz & --- \\
\bottomrule
\end{tabularx}
\tabnote{a) Selected works. Explicit decomp.: readable subtask/goal output. Delivers: latent = features passed inside the model; skill/primitive calls = invoking predefined skills or action primitives; actions include corrections and executable code. Acts at: Run, runtime; Train, training only. S0: low-level hand control stated in the source. --- = not stated; n/a = not meaningful for this method class; Partial = subgoals from the foundation model only in some settings. Abbrev.: traj., trajectory; instr., instruction; exec., execution; ctrl, control. DexHoldem: GPT-5.5 decides, fine-tuned $\pi_0$ executes.}
\end{table}

Since Table~\ref{tab:s2-census} is a selection, it supports only qualitative conclusions, with three main points. First, among the works covered here, few systems plan explicitly at runtime and are validated on dexterous hands, and these concentrate on grasping tasks or humanoid platforms; on the latter, the dexterous hand is usually a platform component rather than the subject of study. Second, interfaces are fragmented: latent representations, language or skill calls, video, and rewards each account for a share. Third, few systems explicitly describe hand contact control: most papers do not state how the fingers are controlled at the low level; RoboDexVLM ends finger closure with a force threshold~\cite{liu2025robodexvlm}; and the System~0 of Helix~02 is a whole-body controller with neither touch nor object state as input~\cite{figure2026helix02}, so it is not a hand-level System~0 in our sense \rev{(correcting execution from contact feedback)}.

\subsection{Dual-System Models}
\label{sec:s2-dual}

A dual-system model uses a slow module as System~2 and a fast action policy as System~1 (Fig.~\ref{fig:policy}(d)); models differ in what System~2 delivers downward: language or object-level goals, rehearsed future frames, or latent representations. The ``Explicit decomp.'' column of Table~\ref{tab:s2-census} marks whether the deliverable can be inspected on its own. Below, by planner type, we review planning with vision-language models and rehearsal with video\rev{, and compare what each delivers downward}.

\lead{Planning with vision-language models.} Robot policy models have explicitly adopted dual-process terminology: GR00T~N1 and Helix both use a slow VLM as System~2 and a fast action policy as System~1 (rates in Table~\ref{tab:s2-census}), with System~2 passing feature vectors to the action policy~\cite{bjorck2025gr00t,figure2025helix}. Functionally, these models output no separately inspectable language subtasks or goals, so how System~2 decomposes the instruction is unclear. Structurally, they resemble the VLAs with action experts in Sec.~\ref{sec:s1-fm}; following their own descriptions, we list them as implicit dual-system models. Explicit decomposition appears in grasping and long-horizon tasks. DexGraspVLA uses a VLM to decompose an instruction into object-level grasp goals, passes them to the controller as bounding boxes, and monitors execution~\cite{zhong2025dexgraspvla}; RoboDexVLM handles task planning and failure recovery~\cite{liu2025robodexvlm}. The planner can also be an off-the-shelf general-purpose foundation model: in DexHoldem, an agent benchmark of real-world manipulation with a Shadow hand, a closed-loop system in which GPT-5.5 decides and a fine-tuned $\pi_0$ executes action primitives completes only 4 of 33 games (12.1\%), only 1 of them without retries or requests for human help~\cite{chen2026dexholdem}.

\lead{Rehearsal with video.} In another class of dual-system models, System~2 first generates a video of the future scene, which the lower layer then executes. Since the WAMs of Sec.~\ref{sec:s1-wam} also predict future frames, the two must be distinguished. Sec.~\ref{sec:interfaces} separates System~2 from System~1 by responsibility rather than module; for video models, the primary criterion is the \emph{deliverable}: System~2 delivers the generated video itself or targets extracted from it (e.g., hand trajectories or final object states), forming a separately inspectable plan; a WAM delivers action chunks, with video prediction only an intermediate representation that need not be decoded into frames and may even be removed at deployment. Three further differences (time scale, coupling with the lower layer, and whether task decisions are made) are given in Appendix~\ref{supp:interfaces}. In short, video handed to the lower layer as a plan belongs to System~2; video that is only an intermediate prediction for action output belongs to System~1.

By this criterion, Large Video Planner belongs to System~2: from the image and task description, it generates a 3\,s video plan of human-hand manipulation, estimates hand and camera motion with HaMeR and MegaSaM, maps them via Dex-Retargeting to the joints of the Inspire hands on a G1's arms, and executes open-loop. Across 8 dexterous-hand tasks, its successes range from 2/10 (opening a box) to 5/5 (sweeping tennis balls), but generating one plan takes several minutes~\cite{chen2025lvp}. TC-IDM is tool-centric: it segments the tool in the generated video and estimates its point-cloud trajectory, which a decoupled action head maps to 6-D end-effector motion and control signals; its quantitative experiments are mainly on grippers, with only qualitative demonstrations on dexterous hands~\cite{mi2026tcidm}. In contrast, VPP also uses a video diffusion model but takes only its predictive representation and runs together with the action head at 7$\sim$10\hz, making it a System~1 WAM by this criterion (Table~\ref{tab:s1-census}). P$^3$-WAM generates a full video and hand trajectory and executes them open-loop; its deliverable and time scale are characteristic of System~2, so it can be seen as merging $\mu_2$ and $\mu_1$ in one model; since video and actions are generated jointly, we classify it as a WAM~\cite{wu2026p3wam}. At present, video delivered downward as a plan mainly provides visual and geometric information: it can specify an object's target position but hardly the contact forces the fingers need. WAMs that jointly predict touch (Sec.~\ref{sec:s1-wam}) and the TouchWorld planning layer, which predicts tactile subgoals~\cite{zhou2026touchworld}, have begun to fill this gap. The use of video and world models to generate training data is discussed in Sec.~\ref{sec:data-matrix}.

\lead{Limitations.} Explicit decomposition and rehearsal bring limited benefit on dexterous hands. Language subtasks typically have the granularity of ``pick up the cup'' or ``open the drawer'', whereas the difficulty for dexterous hands lies within subtasks: hand-shape selection during approach, in-hand adjustment, and contact maintenance. A grasp intent from System~2, even if semantically correct, may be unreachable for a given hand or impossible to hold under load. Detecting such failures requires execution feedback from the lower layers. Existing methods feed System~1 execution outcomes back to System~2, but interfaces through which System~0 passes contact state upward remain rare\rev{, and no general feedback format has emerged} (Sec.~\ref{sec:interfaces}).

\subsection{General-Purpose Foundation Models: Reward Design and Direct Control}
\label{sec:s2-general}

General-purpose foundation models enter dexterous manipulation in two ways (Fig.~\ref{fig:policy}(e)). The first generates rewards and tasks for the lower layers, mainly at training time. Eureka uses a large language model to write reward code and trains a pen-spinning skill for the Shadow Hand in simulation~\cite{ma2023eureka}; Language to Rewards has a large language model specify reward parameters that a controller then optimizes, with simulation experiments that include the Shadow hand~\cite{yu2023language}; DrEureka extends Eureka to domain randomization for sim-to-real transfer~\cite{ma2024dreureka}; and HumanoidGen uses large-language-model reasoning to generate tasks and demonstrations for humanoid dual arms with dexterous hands~\cite{jing2025humanoidgen}. In these uses, the foundation model outputs no actions but supplies rewards and tasks to System~0 and System~1 (Language to Rewards optimizes its rewards online with MPC; \rev{the other methods use theirs for policy training} in simulation).

The second acts directly as a policy at runtime. The latest general-purpose models have strong visual reasoning and tool use~\cite{openai2026gpt6astra,anthropic2026opus55}, and 2026 saw a wave of evaluations using them directly as robot policies. In several evaluations on gripper platforms, these models can complete some tasks but are clearly weaker on contact-rich, precision-sensitive, and bimanual tasks, and are highly sensitive to whether the evaluation provides information such as viewpoints and object poses~\cite{zhang2026unexpected,yang2026robotworld,wang2026spatialharness}. Such evaluations are mostly organized as agent frameworks (harnesses): the framework provides perception and control tools, and the model issues waypoints or code directly or invokes post-trained VLAs and WAMs as execution tools. AMP1, with no preset grasping, pushing, or placing skills, reaches a zero-shot success rate of 85.6\% on RoboLab-120, above the 49.2\% of the strongest VLA~\cite{chen2026amp}; in EBench, GPT-6 Astra issuing waypoints directly performs on par with post-trained policies overall but is weaker on long-horizon and high-precision contact tasks; when allowed to invoke a VLA or WAM, it reaches the overall success rate of the strongest post-trained policy, the remaining gap coming mainly from poorly timed invocations and from breaking the grasp when taking back control~\cite{yao2026ebench}. By our division of responsibilities, an agent issuing waypoints or code directly takes on both System~2 and System~1, whereas one invoking post-trained policies takes on only System~2. These frameworks, however, have so far been validated mostly on gripper platforms\rev{, with little systematic validation on dexterous hands}.

On dexterous hands, a systematic evaluation on simulated Sharpa and Allegro hands~\cite{galbot2026astra} shows that a hybrid policy in which GPT-6 Astra reviews and corrects the actions of $\pi_{0.5}$ scores 61.6 on 10 self-built tasks (5 trials each, partial credit from 0 to 100, simulation paused during inference), above the 44.2 of $\pi_{0.5}$, whereas GPT-6 Astra outputting actions directly scores only 16.6. In continuous in-hand rotation of a cylinder, a reinforcement-learning policy stays within the target tolerance in 76.9\% of steps, GPT-6 Astra in only 0.51\%; the authors suggest that maintaining existing support is easier than reorganizing finger contacts, which may explain the near-zero in-hand rotation performance. Another evaluation allows in-context learning from training-set demonstrations and many more execution steps; under this protocol, GPT-6 Astra reaches 87.3\% success on DexJoCo and 61.5\% on Bench2Dex. In real-world grasping with a Wuji hand, however, it failed all 3 trials without a predefined grasp primitive and succeeded in all 3 with a hand-written one; the authors also note that physical constraints prevent trading longer execution time for higher success~\cite{sensenova2026astra}. By comparison, without demonstrations, an un-fine-tuned GPT-6 Astra succeeds on only 5.2\% of the HandsOn Core-50 task set~\cite{luo2026handson}. Embodied First Exam compares agents including GPT-6 Astra, Claude Opus 5.5, and Gemini 4 Argon on simulation benchmarks with dexterous-hand tasks (DexHandExam, DexToolBench, and DexJoCo): moving from a privileged setting with full state and arbitrary resets to a standard setting with only sensor observations and simulation paused between requests raises failure rates by 24$\sim$46 percentage points in fine phases requiring tight fits, target poses, or contact with moving objects, but by only 1$\sim$20 points in coarse phases~\cite{wang2026embodiedfirst}. Commenting on GPT-6 Astra, one researcher noted that contact-rich manipulation, touch, and high-DoF dexterous control remain open problems, and that Astra's strength on them lies not in controlling the hand directly but in setting up simulations, writing rewards, and running reinforcement learning to produce policies on its own~\cite{zhu2026astrablog}.

Taken together, the evidence suggests that these models' contact-level limitations have at least two sources. The first is control capability. The dexterous-hand results above were mostly obtained with simulation paused or stepped during inference, excluding inference latency, and failures still concentrate on stages that require continuously coordinating contacts as the object moves~\cite{galbot2026astra}. The second is deployment latency. In the humanoid locomotion-control experiments of the same evaluation, one call takes about 40\,s on average~\cite{galbot2026astra}, and even calls without reasoning run at only about 0.2$\sim$0.4\hz~\cite{anthropic2026robotics}, far slower than the System~0 policy period. Fast models for structured decisions have begun to narrow this gap: Jev uses parallel sampling to directly output typed decisions with confidence, with a vendor-reported latency of 70$\sim$500\,ms per decision~\cite{typesafe2026jev}; developers have used it on a gripper arm to select step by step among predefined skills, with motion still executed by grasp-planning and kinematics modules~\cite{agilex2026jev}. Such models, however, output discrete skill choices rather than continuous actions, thus still sitting at System~2, and lack public quantitative evaluation. For now, therefore, these models can enter System~2 and partly take on System~1 under paused or stepped conditions, but cannot yet take on System~0 in real time. Their contribution to the execution layer more likely comes from building simulations and rewards at training time, generating specialized controllers on demand, or invoking existing ones; which route is best remains open.

\subsection{Merging System~2 and System~1}
\label{sec:s2-merge}

In current mainstream practice, System~2 and System~1 still divide labor by responsibility: the former decomposes instructions and orchestrates skills, the latter completes individual skills. Their boundary has weakened at both the architectural and capability levels, though the evidence remains limited (Appendix~\ref{supp:interfaces}); at the data level, however, they remain clearly distinct: the semantic and planning part inherits internet-scale image-text and video pretraining, whereas the action part needs final adaptation on far smaller real-robot data. This contrasts with the boundary between System~1 and System~0: even when both are implemented at dual rates in one model (Sec.~\ref{sec:interfaces}), the fast loop that corrects execution from contact feedback and the slow loop that replans from vision remain functionally separate, with time scales one to two orders of magnitude apart; whether they reside in separate modules depends on the implementation\rev{ and does not affect this functional boundary}.

\viewpoint{2}{\textbf{The capability bottleneck of dexterous manipulation is shifting from task understanding at the upper layers to contact execution at the lowest layer.} Secs.~\ref{sec:s0}--\ref{sec:s2} give three pieces of evidence: first, VLAs and WAMs have shown generalization across layouts, objects, or embodiments in several works, but their real-robot tasks are mainly pick-and-place, tool use, and bimanual coordination, rarely in-hand manipulation (Table~\ref{tab:s1-census}); second, representative in-hand manipulation results come mostly from simulation-based reinforcement learning, and such policies merge System~1 and System~0 under a fixed intent (Secs.~\ref{sec:s0-implicit} and~\ref{sec:s0-observe}); third, general-purpose foundation models can already enter the upper two layers but cannot yet take on System~0 in real time (Sec.~\ref{sec:s2-general}). Further gains in dexterity therefore depend on a general-purpose System~0 that the upper layers can invoke, which awaits experiments that ``fix System~1 and swap System~0''.}

\section{Data for Dexterous Manipulation}
\label{sec:data}

Research routes in dexterous manipulation rely on different data sources (Fig.~\ref{fig:roadmap}): simulated interaction supports reinforcement learning, robot teleoperation and human capture provide demonstrations, and large-scale human video extends visual pre-training. These sources do not map one-to-one onto routes but complement one another at different levels. A previous survey described the embodied data ecosystem as a pyramid~\cite{ye2026pyramid}; for dexterous hands, what matters more is which layer the data can supervise. Accordingly, this section compares datasets, discusses capture routes and human-to-robot hand retargeting, and analyzes data layer by layer; Appendix~\ref{supp:s5} covers evaluation.

\subsection{Overview of Dexterous Manipulation Datasets}
\label{sec:data-glance}

Table~\ref{tab:datasets} lists representative datasets for training dexterous systems by source. For comparability, the table reports scale in hours where possible and marks the source of action labels: whether they were measured or generated on the robot embodiment or come from human hands, and whether human-hand labels were measured by motion capture or data gloves or estimated from images by models. These two properties, together with whether contact is recorded, determine which layer a dataset can supervise.
We assess each dataset by the following \emph{layer-supervision criteria}:
\begin{itemize}
\item[(1)] A dataset that records time-varying actions, states and contact signals on the robot embodiment can directly supervise the per-cycle execution of System~0. Contact signals may come from real tactile, force or torque measurements, or from simulated contact quantities; the value of the latter depends on whether the simulation model and signals have been validated. Static grasp poses cannot supervise closed-loop correction. Contact measured on human hands reflects the human side of the interaction; after human--robot alignment it can serve as a contact target or reward for System~0, but cannot replace contact measured on the robot (denoted S0$^*$\rev{, as marked in the supervisable-layers column of Table~\ref{tab:datasets}}).
Given the pose and surface geometry of the hand and object, contact regions can be inferred and tracked with synchronized motion annotations. Such contact estimates provide positional constraints for motion retargeting; their accuracy depends on hand and object pose errors \rev{and on surface reconstruction quality}.
\item[(2)] A dataset that provides actions executable on a robot hand, whether recorded or generated on the robot embodiment or retargeted from human-hand motion (measured or estimated), can supervise System~1; the more human-hand labels rely on model estimation, the noisier they are;
\item[(3)] A dataset with task structure, language or diverse behaviors, used by its source paper to train VLAs, WAMs, planners or world models, can supervise System~2 \rev{in task decomposition and planning}.
\end{itemize}

\begin{table}[tp]
\caption{Dexterous datasets at a glance\textsuperscript{a)}}
\label{tab:datasets}
\scriptsize
\setlength{\tabcolsep}{3.6pt}
\begin{tabularx}{\textwidth}{@{}Q{41mm}cZrrccc@{}}
\toprule
Dataset & Year & Embodiment & \makecell[r]{Duration\\(h)} & \makecell[r]{Scale\\(items)} & \makecell{Action\\labels} & Contact & \makecell{Supervisable\\layers} \\\midrule
\multicolumn{8}{@{}l}{\textit{Simulation and generation}} \\
DexGraspNet~\cite{wang2022dexgraspnet} & 2022 & Shadow (sim) & --- & 1.32M & Rs & \pmark & S1 \\
DexGraspNet 2.0~\cite{zhang2024dexgraspnet} & 2024 & LEAP (sim) & --- & 427M & Rs & \pmark & S1 \\
DexMimicGen~\cite{jiang2025dexmimicgen} & 2024 & Inspire$\times$2, Fourier$\times$2 (sim) & --- & 21K & Rs & $\diamond$ & S0, S1 \\
Dexonomy~\cite{chen2025dexonomy} & 2025 & Shadow (sim) & --- & 9.5M & Rs & \pmark & S1 \\
DexVLG~\cite{he2025dexvlg} & 2025 & Shadow (sim) & --- & 170M & Rs & \pmark & S1, S2 \\
DexManipNet~\cite{li2025maniptrans} & 2025 & Inspire$\times$2 (sim) & $\sim$6.2$^\dagger$ & 3,300 & Rs & $\diamond$ & S0, S1 \\
Dex1B~\cite{ye2025dex1b} & 2025 & Shadow, Inspire, Ability (sim) & --- & 1B & Rs & $\diamond$ & S0, S1 \\
DexVerse~\cite{yao2026dexverse} & 2026 & 6 hands (Sharpa, Wuji, Shadow, etc.; sim) & --- & 3,180 & Rs & $\diamond$ & S0, S1 \\
GNR (HOT3D)~\cite{gao2026gnr} & 2026 & Tesollo DG-5F (sim) & --- & 223K & Rs & $\diamond$ & S0, S1 \\
\addlinespace[2pt]
\multicolumn{8}{@{}l}{\textit{Robot teleoperation}} \\
RoboMIND (dex.\ subset)~\cite{wu2025robomind} & 2024 & Inspire RH56DFX$\times$2 & --- & 15,187 & Rr & \xmark & S1 \\
Fourier ActionNet~\cite{fourier2025actionnet} & 2025 & Fourier (6/12 DoF)$\times$2 & 140 & $\sim$30K & Rr & \xmark & S1 \\
Humanoid Everyday~\cite{zhao2025humanoideveryday} & 2025 & Dex3-1$\times$2, Inspire$\times$2 & $\sim$28$^\dagger$ & 10.3K & Rr & \cmark & S0, S1, S2 \\
T-Rex data~\cite{niu2026trex} & 2026 & Sharpa$\times$2 & 100 & 7,755 & Rr & \cmark & S0, S1 \\
RoboTacDex~\cite{wang2026robotacdex} & 2026 & BrainCo Revo2$\times$2 & $\sim$25 & $\sim$6K & Rr & \cmark & S0, S1 \\
SharpaDex v1.0~\cite{sharpa2026sharpadex} & 2026 & Sharpa$\times$2 & 300 & 28,993 & Rr & \cmark & S0, S1 \\
\addlinespace[2pt]
\multicolumn{8}{@{}l}{\textit{Annotated human capture}} \\
ContactPose~\cite{brahmbhatt2020contactpose} & 2020 & Human hand & --- & 2,306 & He & \cmark & S0$^*$, S1 \\
HOI4D~\cite{liu2022hoi4d} & 2022 & Human hand & $\sim$22.2$^\dagger$ & 4,000 & He & \pmark & S1 \\
ARCTIC~\cite{fan2022arctic} & 2022 & Human hand & $\sim$2.2$^\dagger$ & 339 & Hm & \pmark & S1 \\
OakInk2~\cite{zhan2024oakink2} & 2024 & Human hand & $\sim$9.3$^\dagger$ & 627 & Hm & \pmark & S1, S2 \\
EgoPressure~\cite{zhao2024egopressure} & 2024 & Human hand & 5 & 1,344 & He & \cmark & S0$^*$, S1 \\
HOT3D~\cite{banerjee2024hot3d} & 2024 & Human hand & 13.9 & 425 & Hm & \pmark & S1 \\
GigaHands~\cite{fu2025gigahands} & 2024 & Human hand & 34 & 14K & He & \xmark & S1, S2 \\
EgoExplorer~\cite{zhou2026egoexplorer} & 2026 & Human hand & 100 & 2,715 & Hm & \cmark & S0$^*$, S1, S2 \\
\rev{HumanCOIN~\cite{wu2026humancoin}} & \rev{2026} & \rev{Human hand} & \rev{12,500} & \rev{---} & \rev{He} & \rev{\xmark} & \rev{S1, S2} \\
\addlinespace[2pt]
\multicolumn{8}{@{}l}{\textit{Human video}} \\
HoloAssist~\cite{wang2023holoassist} & 2023 & Human hand & 166 & 2,221 & He & \xmark & S1, S2 \\
EgoDex~\cite{hoque2025egodex} & 2025 & Human hand & 829 & 338K & He & \xmark & S1 \\
VITRA~\cite{li2025scalable} & 2025 & Human hand & $\sim$240$^\dagger$ & 1M & He & \xmark & S1, S2 \\
EgoScale~\cite{zheng2026egoscale} & 2026 & Human hand & 20,854 & --- & He$\to$R & \xmark & S1, S2 \\
UniDex-Dataset~\cite{zhang2026unidex} & 2026 & 8 hands (Inspire, Wuji, etc.) & --- & 50K & He$\to$R & \xmark & S1, S2 \\
DreamDojo-HV~\cite{gao2026dreamdojo} & 2026 & Human hand & 43,827 & 1.135M & La & \xmark & S2 \\
\bottomrule
\end{tabularx}
\tabnote{a) $\times$2 bimanual; (sim) simulated. Duration as reported; $^\dagger$ from frame counts (DexManipNet at 60\,fps). Scale: trajectories, clips or grasps. Labels: Rr/Rs robot measured/simulated; Hm/He human measured/image-estimated; He$\to$R retargeted; La latent. Contact: \cmark{} measured; $\diamond$ sim; \pmark{} inferable from hand--object geometry; \xmark{} none. Humanoid Everyday: touch on Dex3-1 only; EgoExplorer: $\sim$41\% with touch; \rev{HumanCOIN: kinematics measured only in a 500\,h subset; sEMG/EEG are intent proxies.} S0$^*$: human-hand contact, supervising System~0 only after alignment (Sec.~\ref{sec:data-glance}). ---: not reported/applicable.}
\end{table}

Table~\ref{tab:datasets} shows four patterns. First, scale differs sharply across sources: simulation generates hundreds of millions to a billion grasps, dexterous teleoperation data reach the order of a hundred hours, and human video reaches tens of thousands of hours. Second, System~2 training data mostly attach language, steps or task structure to existing video or teleoperation records rather than being captured for reasoning. Third, the larger the dataset, the more its action labels typically rely on model inference or retargeting: robot teleoperation records embodiment actions directly, whereas hand motion in human video is mostly model-estimated and must be retargeted into robot commands. Fourth, System~0 is limited by both scarce contact data and heterogeneous labels. Among the representative robot datasets covered here (not exhaustive), those recording both actions and real-robot contact are T-Rex data, SharpaDex v1.0, Humanoid Everyday and RoboTacDex. Simulated trajectories (e.g., DexMimicGen, DexManipNet, Dex1B and DexVerse) also provide synthetic contact labels, but their reliability depends on how faithfully interaction dynamics and sensory signals are simulated. SharpaDex v1.0, open-sourced in October 2026, reports 300\,h of bimanual teleoperation data with 6-D force and tactile images recorded synchronously at all ten fingertips~\cite{sharpa2026sharpadex}; even so, its duration is only about 1/146 of the largest human video dataset in the table, DreamDojo-HV (43,827\,h). This comparison concerns duration only; the two kinds of data supervise different layers.

\viewpoint{3}{\textbf{Contact data will become a key resource constraining dexterous manipulation.} Our data analysis offers two grounds. First, human video provides large-scale visual-behavioral data for System~1 and System~2 but no measured robot contact. Second, the largest robot dataset with measured contact covered here (300\,h) is only about 1/146 of the largest human video dataset (43,827\,h) (Table~\ref{tab:datasets}), while simulated contact labels and human contact information differ in evidential nature and error sources. Datasets should therefore be assessed by what they observe and which layers they can supervise.}

\subsection{Capture Routes}
\label{sec:data-routes}

Data capture for dexterous hands must record wrist motion, multi-joint finger motion and contact together. The same trackers and data gloves can record a human manipulating objects directly or drive a robot, so routes are best distinguished by where the physical interaction occurs: on the human hand or the robot hand. This determines both whose contact is recorded and the source of the action labels in Table~\ref{tab:datasets}. In cost and feedback, visual teleoperation is cheapest to set up but gives no contact feedback; gloves, exoskeletons or VR interfaces with force or tactile feedback relay robot contact to the operator at higher setup cost; direct human capture scales most easily but records contact only with added tactile or pressure sensors. Representative systems, pros and cons of direct human capture, real-time teleoperation, mechanically aligned demonstration and kinesthetic teaching, and calibration and timing requirements are given in Appendix~\ref{supp:collection}.

\subsection{Mapping Human Hands to Robot Hands: Retargeting}
\label{sec:data-retarget}

Human data must be retargeted before use on robots, yet human and robot hands do not correspond one-to-one.
With the full axis-angle representation, 3 of the 48 pose parameters of the MANO hand model describe the global wrist rotation and 45 describe the local rotations of 15 finger joints. Fitting manipulation sequences usually adds 3 translation parameters to locate the wrist in the reference frame~\cite{romero2017mano}.
Common dexterous hands have only 6$\sim$22 active degrees of freedom and differ in finger count, link proportions and joint axes. Kinematic retargeting typically takes the form
\begin{equation}
\min_{\bm{q},\bm{T}}\ \sum_i w_i\big\|\bm{p}_i^{\rm robot}(\bm{q},\bm{T})-\widehat{\bm{p}}_i^{\rm human}\big\|^2+\lambda\|\bm{q}-\bm{q}_{\rm prev}\|^2,
\qquad \bm{q}_{\min}\leqslant\bm{q}\leqslant\bm{q}_{\max},
\label{eq:retarget}
\end{equation}
where $\bm{q}$ is the robot hand configuration, $\bm{T}$ aligns the wrist frames, $\bm{p}_i$ are fingertip or keypoint positions, and the second term penalizes abrupt changes~\cite{lakshmipathy2024kinematic,yin2025geometric,antotsiou2018task,xin2025analyzing}. Kinematic retargeting, however, often breaks contact: small fingertip errors do not guarantee that a grasp holds under load. Physics-aware retargeting therefore tracks the human reference and object state in simulation and outputs contact-consistent robot motion, as in DexMachina, SPIDER, ManipTrans, TopoRetarget and DexTrack~\cite{mandi2025dexmachina,pan2025spider,li2025maniptrans,wu2026toporetarget,liu2025dextrack}. Physics-aware retargeting is in essence an offline System~0 controller that can also run online; Appendix~\ref{supp:retarget} discusses \rev{its computational cost and acceleration methods}.

\subsection{Data by Layer}
\label{sec:data-matrix}

This subsection summarizes how each data source supervises each layer (representative works per source and layer are given in Appendix~\ref{supp:datamatrix}). System~0 has the most constrained data sources: human video carries no force or touch, and current video generation and world models cannot yet produce contact forces, so System~0 data can come only from robots, simulation or sensorized human capture (the last as indirect supervision), and only sensorized human capture scales with the number of collectors rather than robots.

\lead{Simulation and generation.} Simulation and geometric editing synthesize large amounts of data at low cost, but mainly kinematically and physically feasible grasps and trajectories rather than measured contact. Growth in grasp data comes almost entirely from simulated synthesis: the DexGraspNet series and Dexonomy provide millions to hundreds of millions of grasps~\cite{wang2022dexgraspnet,zhang2024dexgraspnet,chen2025dexonomy}; demonstration generators expand a few human demonstrations into large datasets, with DexMimicGen and DemoGen transforming and recombining existing demonstrations in simulation or point-cloud space~\cite{jiang2025dexmimicgen,xue2025demogen} and Dex1B synthesizing a billion grasping and articulated-manipulation demonstrations with generative models~\cite{ye2025dex1b} (scale in Table~\ref{tab:datasets}). Such data broaden motion coverage but lack measured contact, so they mainly serve System~1; trajectories with simulated contact labels (Table~\ref{tab:datasets}) can also supervise System~0 if simulation fidelity has been validated; simulation data for System~0 mostly take the form of online reinforcement learning. Physics-aware retargeting is the exception: it turns human demonstrations into contact-consistent robot trajectories in simulation, optionally with per-frame contact-force labels (Sec.~\ref{sec:data-retarget}). Video generation and world models offer another way to augment data. DreamGen generates new manipulation videos with a video world model and recovers pseudo-actions with inverse dynamics or latent action models to augment data for humanoids with dexterous hands~\cite{jang2025dreamgen}; DreamDojo, DexWM and Dexterous World Models learn the visual dynamics of hand--object interaction from human video or hand motion~\cite{gao2026dreamdojo,goswami2025world,kim2025dexterous}. These models generate vision and geometry, not contact forces; like human video, they mainly serve Systems~1 and~2.

\lead{Robot teleoperation.} Robot teleoperation records actions and states directly on the embodiment; it is the main data source for System~1 post-training and currently the main source of real-robot contact recordings (Sec.~\ref{sec:data-glance}). As pre-training shifts to human data, robot data move toward alignment and post-training: a small amount of human--robot alignment data with matched viewpoints and geometry, plus task-specific real-robot demonstrations, binds general priors to specific hands, cameras and objects. This is the data signature that sets System~1 apart from the layers above and below: it needs real-robot data, but at modest scale. Its limitations are that scale grows linearly with the number of robots and that operators usually cannot feel \rev{contact} (Sec.~\ref{sec:data-routes}).

\lead{Annotated human capture.} Annotated human capture records hand motion and contact with motion capture, data gloves or tactile gloves; it scales with the number of collectors, but its contact occurs on the human hand. \rev{HumanCOIN records manipulation intent in tiers through gaze, surface EMG and EEG, totaling 12,500\,h, but does not measure contact forces~\cite{wu2026humancoin}.} Scaling tactile data faces two obstacles. First, sensors are heterogeneous: optical, capacitive and piezoresistive sensors differ in transduction principle, layout, resolution and dynamics, and models trained on one rarely transfer to another~\cite{li2025classification,chen2026tacross}. Second, touch lacks a data source comparable to internet video (Table~\ref{tab:datasets}). Human tactile gloves with cross-sensor alignment~\cite{yin2025osmo,wi2026tactalign,chen2026tacross} are one route to scalable tactile data.

\lead{Human video.} Human video is the largest data source for System~1 and System~2.
For policy learning, human manipulation video is used in two main ways.
One treats the human hand as the embodiment, using hand images as observations and wrist motion and MANO finger-joint rotations as action supervision~\cite{li2025scalable}. For example, EgoScale pre-trains on over twenty thousand hours of egocentric video with action annotations and finds that validation loss falls log-linearly with human data scale and correlates with real-robot performance~\cite{zheng2026egoscale}.
The other converts human manipulation video into video of a target dexterous hand by generative image editing~\cite{xu2025dexumi}. For example, UniDex derives robot data covering 8 hands from egocentric video~\cite{zhang2026unidex}.
Both mainly use human video for policy pre-training; post-training usually still fine-tunes the policy on observations and actions collected with the target hand in real manipulation.

\section{Toward Next-Generation Dexterous Manipulation Systems}
\label{sec:next}

Building on the analysis of the three layers and of data, this section first discusses what the development of foundation models implies for dexterous manipulation, \rev{then analyzes several trends in the field, }then summarizes the essentials of next-generation systems, and finally poses open questions.

\subsection{Lessons from Foundation Models}
\label{sec:next-inspiration}

Among the lessons from foundation models, scaling is borrowed most often, but it must be re-examined in light of the specifics of dexterous manipulation. A study on human-video pretraining observed that validation loss decreases with data scale and reported its correlation with real-robot performance (Sec.~\ref{sec:data-matrix}); however, human video provides motion priors rather than robot contact data, and scale does not automatically yield measured contact (View~3). Moreover, the events that decide success---slip onset, edge contact during insertion, a tool meeting resistance---are infrequent and poorly covered in passively collected data. Just as long-tail scenarios in autonomous driving require targeted coverage~\cite{li2023opensourced}, dexterous manipulation must actively collect or simulate these events rather than simply add free-space motion data.

\rev{The second lesson is the division of labor between pretraining and post-training. Large language models are pretrained on large corpora to acquire general representations and then aligned with small amounts of high-quality data and reinforcement learning. A similar pipeline has emerged in dexterous manipulation: motion priors are pretrained on human video and cross-embodiment data, supervised fine-tuning uses a few real-robot demonstrations, and residual corrections are then learned from real-robot interaction~\cite{haldar2023teach,ankile2025residual,zhu2026vlapost}. The difference is that the errors corrected in dexterous post-training stem mainly from mismodeled contact dynamics, so the role of reinforcement learning is shifting from training whole policies in simulation to local corrections of contact execution on real hardware. The third lesson is interface standardization. Foundation models can be reused across systems because their input and output formats are relatively uniform; likewise, composing and swapping layer modules in dexterous manipulation requires specifying the form of commands System~1 issues and the content of state System~0 reports (Sec.~\ref{sec:form-interfaces}).}

\rev{\subsection{Trends in the Field}
\label{sec:next-trends}

This subsection starts from the three views put forward in Secs.~\ref{sec:formulation}--\ref{sec:data} and extrapolates their long-term implications for the field. The following three assessments go beyond the direct reach of current evidence and are our predictions; we also give experiments that could test or falsify each.

\lead{Trend 1: System~0 will define the action space of upper-layer models, and the dexterous hand will evolve from an actuator into a self-contained module with contact intelligence.} View~1 draws the boundary between System~1 and System~0 at the interaction-feedback loop. Extrapolating along this boundary yields a stronger conclusion: the inter-layer interface is not merely an engineering convention but will become the action space of upper-layer models. Cross-embodiment transfer is currently a main obstacle for VLAs: dexterous hands differ in joint dimensionality and kinematics, and existing work bridges the gap with retargeting or cross-hand latent action representations~\cite{jiang2026xlvla}. If System~0 accepts embodiment-independent commands (object motion, fingertip trajectories or contact goals) and maps them to joint torques itself~\cite{yin2025dexteritygen,wan2026dexflex,li2026teledexter}, embodiment differences are encapsulated in System~0, and an upper-layer model learns once in that command space and deploys to different hands through different System~0 controllers. Because the System~0 loop is bound by the time scale of contact events~\cite{jian2026slipsense}, its computation and tactile processing also have reason to move into the hand itself, reducing transmission and scheduling latency. We infer that the dexterous hand will shift from ``an actuator driven by an external controller'' to ``a self-contained module with a built-in contact controller and a standard command interface'', much like the whole-body controller that is gradually becoming independent in humanoid robots~\cite{he2024omnih2o}. The key test: take an upper-layer policy trained in a fixed command space, swap the hand and its System~0 without retraining, and measure how well task performance is retained.

\lead{Trend 2: capability gains will come increasingly from contact-layer pretraining, and a reliable System~0 will reduce the required scale of upper-layer models.} View~2 holds that the capability bottleneck is moving down to contact execution. Taken further, the optimal allocation of compute and data in dexterous systems will change. The upper two layers draw their capabilities mainly from internet-scale visual and language data, whereas for System~0 the only scalable data source is parallel simulation: policies trained purely in simulation have performed in-hand reorientation and solved a Rubik's Cube on physical hands~\cite{openai2018dexterous,akkaya2019rubik}, and their transfer is limited mainly by mismatch in contact and actuator models~\cite{liu2025dexndm,jing2026contact}. Simulation thus is to System~0 what internet corpora are to language models; the fidelity of contact and tactile simulation, and the ability to calibrate its errors with a few real-robot signals, will set the capability ceiling of System~0 and may matter more than the parameter count of upper-layer models. Conversely, EBench shows that a general foundation model allowed to invoke lower-layer policies matches the overall success rate of the strongest post-trained policy~\cite{yao2026ebench}; this suggests that when the lower layers are reliable enough, the upper layers mainly decompose tasks and select skills, with lower demands on model scale and real-time performance. We therefore make a falsifiable prediction: on contact-rich tasks, fixing System~1 and replacing System~0 with a stronger version will yield a larger gain than scaling System~1 up by an order of magnitude.

\lead{Trend 3: contact will become a native modality of foundation models, and contact data will come from everyday wearables rather than laboratories.} View~3 holds that contact data will become a key resource. The deeper implication is that contact should be not merely a training label for System~0 but something foundation models model directly. Existing world action models mostly predict future frames to aid action generation, yet frames cannot express force, friction and slip, which are exactly what decide dexterous manipulation. Recent work has begun to predict or fuse tactile signals in world action models~\cite{yuan2026dextacwam,zhang2026medex,hu2026tacsushi}; we expect this to grow into ``contact world models'' that predict the evolution of contact state: not where an object appears in the image, but how contact points, contact forces and slip change under an action, so that a contact sequence can be checked for feasibility before execution. On the data side, visual foundation models scaled on images continuously produced by everyday devices; likewise, contact data may scale through everyday wearable tactile capture devices rather than robots~\cite{zhou2026egoexplorer,yin2025osmo}. If so, the field's core problem will shift from ``how to collect more robot data'' to ``how to align human-hand contact to robot hands'', that is, cross-morphology, cross-sensor contact alignment~\cite{wi2026tactalign,chen2026tacross}; this problem will hold at the contact level the place that motion retargeting holds at the motion level.}

\subsection{Essentials of Next-Generation Systems}
\label{sec:next-essentials}

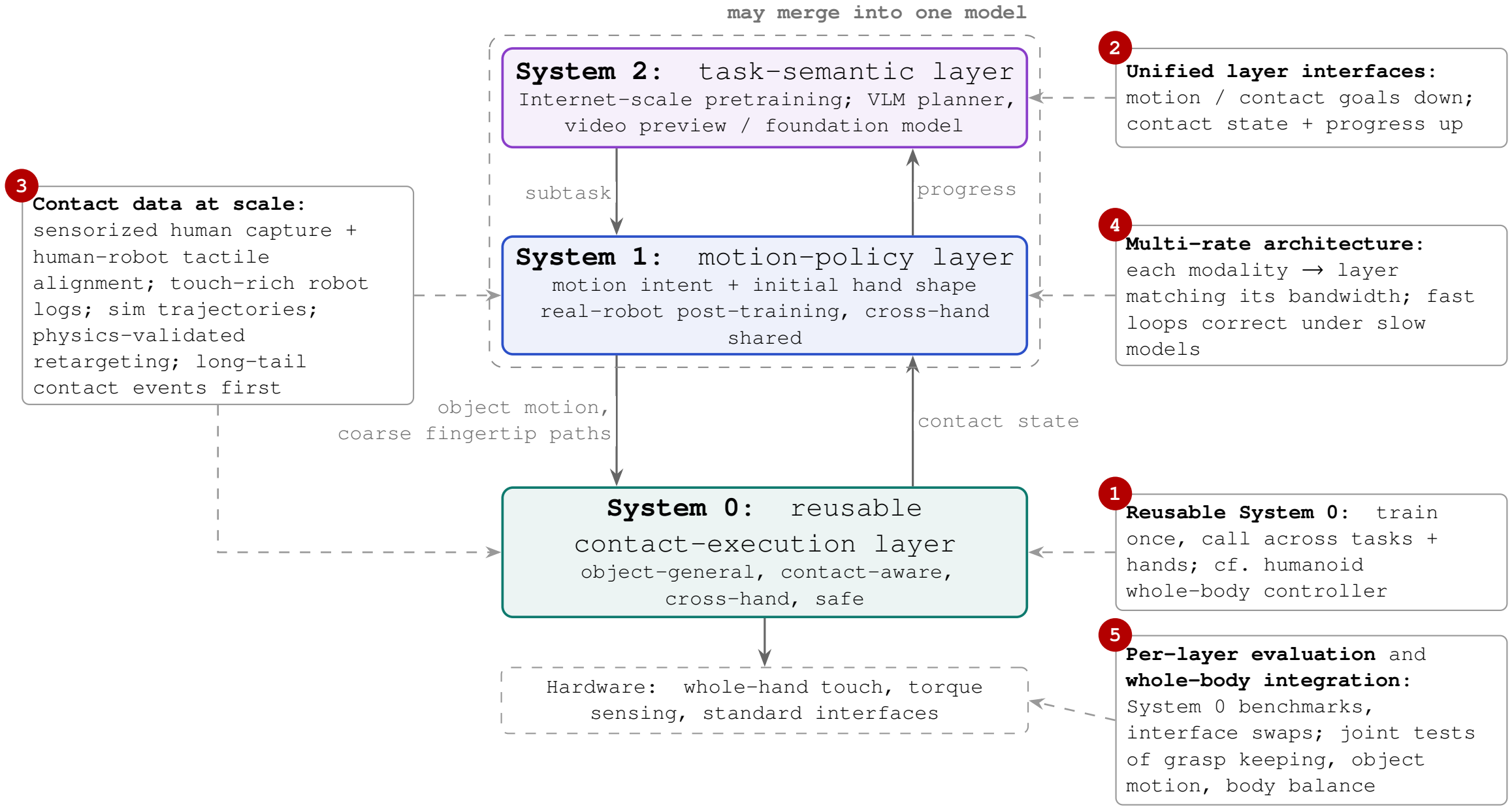
\begin{figure}[tp]
\centering
\begin{adjustbox}{max width=\linewidth}\begin{tikzpicture}[font=\scriptsize,
  lay/.style={draw=#1, fill=#1!8, rounded corners=3pt, line width=0.7pt, text width=5.1cm, align=flush center, minimum height=1.0cm, inner sep=3pt},
  ess/.style={draw=black!40, fill=white, rounded corners=2pt, text width=3.75cm, align=flush left, inner sep=3pt, font=\tiny, minimum height=1.0cm},
  num/.style={circle, fill=red!70!black, text=white, font=\tiny\bfseries, inner sep=0.5pt, minimum size=3.4mm},
  lk/.style={-{Stealth[length=1.6mm]}, line width=0.5pt, black!40, dashed},
  arr/.style={-{Stealth[length=1.8mm]}, line width=0.6pt, black!60}]
\node[lay=stwo] (s2) at (0,4.0) {\textbf{System~2}: task-semantic layer\\{\tiny Internet-scale pretraining; VLM planner, video preview / foundation model\par}};
\node[lay=sone] (s1) at (0,2.0) {\textbf{System~1}: motion-policy layer\\{\tiny motion intent + initial hand shape\\real-robot post-training, cross-hand shared\par}};
\node[lay=szero] (s0) at (0,-0.6) {\textbf{System~0}: reusable contact-execution layer\\{\tiny object-general, contact-aware, cross-hand, safe\par}};
\node[draw=black!40, dashed, rounded corners=2pt, text width=5.1cm, align=flush center, minimum height=0.6cm, font=\tiny] (hw) at (0,-2.1) {Hardware: whole-hand touch, torque sensing, standard interfaces};
\draw[arr] ([xshift=-1.5cm]s2.south) -- node[left, font=\tiny, fill=white, inner sep=1pt]{subtask} ([xshift=-1.5cm]s1.north);
\draw[arr] ([xshift=-1.5cm]s1.south) -- node[left, font=\tiny, align=flush right, fill=white, inner sep=1pt]{object motion,\\coarse fingertip paths} ([xshift=-1.5cm]s0.north);
\draw[arr] ([xshift=1.5cm]s1.north) -- node[right, font=\tiny, fill=white, inner sep=1pt]{progress} ([xshift=1.5cm]s2.south);
\draw[arr] ([xshift=1.5cm]s0.north) -- node[right, font=\tiny, fill=white, inner sep=1pt]{contact state} ([xshift=1.5cm]s1.south);
\draw[arr] (s0) -- (hw);
\draw[black!45, dashed, rounded corners=4pt] ([xshift=-0.12cm,yshift=0.12cm]s2.north west) rectangle ([xshift=0.12cm,yshift=-0.12cm]s1.south east);
\node[font=\tiny\bfseries, text=black!55, anchor=south east] at ([xshift=0.12cm,yshift=0.14cm]s2.north east) {may merge into one model};
\node[ess, anchor=east] (d) at (-3.55,2.0) {\textbf{Contact data at scale}: sensorized human capture + human--robot tactile alignment; touch-rich robot logs; sim trajectories; physics-validated retargeting; long-tail contact events first};
\node[num] at (d.north west) {3};
\node[ess, anchor=west] (e1) at (3.55,4.0) {\textbf{Unified layer interfaces}: motion / contact goals down; contact state + progress up};
\node[num] at (e1.north west) {2};
\node[ess, anchor=west] (e2) at (3.55,2.0) {\textbf{Multi-rate architecture}: each modality $\to$ layer matching its bandwidth; fast loops correct under slow models};
\node[num] at (e2.north west) {4};
\node[ess, anchor=west] (e3) at (3.55,-0.6) {\textbf{Reusable System~0}: train once, call across tasks + hands; cf.\ humanoid whole-body controller};
\node[num] at (e3.north west) {1};
\node[ess, anchor=west] (e4) at (3.55,-2.3) {\textbf{Per-layer evaluation} and \textbf{whole-body integration}: System~0 benchmarks, interface swaps; joint tests of grasp keeping, object motion, body balance};
\node[num] at (e4.north west) {5};
\draw[lk] (d.east) -- (s1.west); \draw[lk] (d.south) |- (s0.west);
\draw[lk] (e1.west) -- (s2.east); \draw[lk] (e2.west) -- (s1.east); \draw[lk] (e3.west) -- (s0.east); \draw[lk] (e4.west) -- (hw.east);
\end{tikzpicture}\end{adjustbox}
\caption{Blueprint of next-generation dexterous manipulation systems; numbers mark the essentials of Section~\ref{sec:next-essentials}.}
\label{fig:nextgen}
\end{figure}

Drawing on Secs.~\ref{sec:s0}--\ref{sec:data}, a next-generation dexterous manipulation system should have five elements (Fig.~\ref{fig:nextgen}). First, a reusable System~0, playing the role the whole-body controller plays for humanoid robots: object-general, contact-aware, transferable across hands, and able to accept intent commands and output contact-consistent motion; none yet meets all four, and contact awareness is the most lacking (Table~\ref{tab:s0-census}). Second, unified inter-layer interfaces: the lower layer receives commands expressing intent and decides how to realize them, while reporting compact contact state and execution progress upward, so the upper layer can invoke different lower layers without retraining (Sec.~\ref{sec:form-interfaces}). Third, contact data at scale: combining sensorized human collection with human--robot tactile alignment, touch-rich robot logs, simulated trajectories and physically verified retargeting, with priority on long-tail contact events. Fourth, a multi-rate architecture: a fast tactile loop corrects finger targets without waiting for slow models; if System~2 and System~1 merge into one model (Sec.~\ref{sec:s2-merge}), the multi-rate requirement will concentrate between that unified model and System~0. Fifth, layer-wise evaluation and whole-body integration: benchmarks that isolate System~0 are needed, along with interface evaluation protocols that fix the other layers and swap one (Appendix~\ref{supp:s5}); for humanoid robots, grasp maintenance, object motion and body balance must also be assessed in the same evaluation.

\subsection{Open Questions}
\label{sec:next-open}

\emph{Can human contact supervise robot contact?} Tactile gloves and wearable systems already record contact in a way that scales with the number of collectors~\cite{zhou2026egoexplorer,yin2025osmo}, and cross-sensor alignment has emerged~\cite{wi2026tactalign,chen2026tacross}, but whether such data can train a robot's System~0 at scale remains unverified. \emph{Which layer should hold embodiment differences?} In the hierarchical view, \rev{hand-hardware knowledge (kinematics, actuation and sensing configuration) should be concentrated in System~0, while coarse hand priors such as human hand motion can be carried by System~1}~\cite{wei2026one,wei2024mathcaldro,patel2024get}; testing this requires swappable System~0 controllers for controlled comparisons with the upper-layer policy fixed. \emph{Hierarchical or unified?} We expect the boundary between System~2 and System~1 to keep blurring~\cite{bjorck2025gr00t,intelligence202505,nvidia2026cosmos3}, while that between System~1 and System~0 persists (View~1). \emph{How can System~0 be made safe?} Whether learning-based dexterous-hand controllers can give verifiable force and stability guarantees must be answered before dexterous hands enter open environments. \rev{\emph{How can contact data be acquired continuously during deployment?} Large language models can keep expanding their training data through user interaction, whereas dexterous manipulation lacks mechanisms to automatically record, filter and collect contact data during deployment; whether long-tail contact events can be obtained cheaply from real deployments will affect how far contact data can scale.} Answering these questions requires an open, swappable System~0, a set of accepted inter-layer interfaces, and data and evaluation platforms that record both motion and contact.

\section{Conclusion}
\label{sec:conclusion}

Drawing on hierarchical control for humanoid robots, this survey divides a dexterous manipulation system into three layers, System~0 (contact execution), System~1 (motion policy), and System~2 (task semantics), defines each layer's responsibilities and boundaries, and uses this hierarchy to review dexterous manipulation models and data. For System~0, we classify existing implementations into four categories of increasing depth by the physical quantity through which contact feedback closes the control loop. On this basis, we draw three conclusions. First, a dexterous manipulation system should be layered by responsibility and feedback loop, with System~1 and System~0 separated by the interaction-feedback loop and System~2 and System~1 by responsibility. Second, the capability bottleneck of dexterous manipulation is shifting from task understanding at the upper layer to contact execution at the lowest layer, and a general System~0 that upper layers can invoke will be key to improving dexterity, a judgment that still awaits controlled experiments. Third, contact data will become the key resource constraining dexterous manipulation: the largest measured robot contact dataset covered here (300\,h) is only about 1/146 of the largest human video dataset (43,827\,h), and scaling video cannot make up for missing contact measurements. Next, dexterous manipulation research needs to build a reusable contact-execution layer, unify inter-layer interfaces, accumulate calibrated and validated contact data, and establish evaluations that separate each layer's contribution.

{\raggedright
}

\clearpage
\appendix
\setcounter{topnumber}{2}\setcounter{totalnumber}{2}
\setcounter{figure}{0}\renewcommand{\thefigure}{S\arabic{figure}}
\setcounter{table}{0}\renewcommand{\thetable}{S\arabic{table}}
\section*{Appendix Overview}
This supplement collects material that lies farther from the main line of the survey but helps in understanding dexterous manipulation. It has five parts: Section~\ref{supp:s1} supplements the three-layer framework, covering its relation to other hierarchical concepts (including the usage of System~0/1/2 across works) and inter-layer boundaries and interfaces (including the interfaces of learning-based dexterous-hand controllers and interface design principles); Section~\ref{supp:s2} discusses the requirements of dexterous tasks and the capability ladder; Section~\ref{supp:s3} covers hardware and sensing, including dexterous hand platforms and hardware rates, actuation and control modes (including contact regulation in the mechanism), sensing modalities and tactile sensors, tactile simulation fidelity, and hand--body coordination on humanoid robots; Section~\ref{supp:s4} compares data collection routes and systems, discusses physics-aware retargeting, summarizes each layer's data sources, and uses a data engine to show how the stages connect; Section~\ref{supp:s5} summarizes dexterous manipulation benchmarks and layer-wise metrics, and discusses evaluation endpoints, interface-level evaluation and a reporting checklist.

\begin{figure}[tp]
\centering
\begin{adjustbox}{max width=\linewidth}\begin{tikzpicture}[font=\scriptsize,
  box/.style={draw=#1, fill=#1!7, rounded corners=2.5pt, line width=0.7pt, align=center, inner sep=4pt, text width=4.3cm},
  ttl/.style={font=\footnotesize\bfseries},
  sub/.style={text=black!60},
  part/.style={font=\footnotesize\bfseries, text=inkgray, anchor=south west, inner sep=1pt},
  app/.style={draw=inkgray!70, fill=inkgray!5, rounded corners=2.5pt, line width=0.5pt, text width=2.75cm, minimum height=1.45cm, align=center, inner sep=3pt},
  arr/.style={-{Stealth[length=2mm]}, line width=0.6pt, inkgray!60}]
\node[part] at (0.05,5.95) {Foundations};
\node[part] at (5.55,5.95) {Layer-by-layer review};
\node[part] at (11.05,5.95) {Data};
\node[box=inkgray, minimum height=1.2cm] (s1) at (2.4,5.25) {{\footnotesize\bfseries\S1 Introduction}\\[2pt]{\color{black!60}four research lines}};
\node[box=viewc, line width=1.1pt, minimum height=2.8cm] (s2) at (2.4,2.85) {{\footnotesize\bfseries\S2 Formulation and\\hierarchy}\\[3pt]{\color{black!60}dynamics $\cdot$ three layers\\$\cdot$ interfaces}};
\node[box=stwo, text width=5.0cm, minimum height=1.2cm] (l2) at (7.9,5.25) {{\footnotesize\bfseries\S5 System~2}\\[2pt]{\color{black!60}dual-system $\cdot$ foundation models}};
\node[box=sone, text width=5.0cm, minimum height=1.2cm] (l1) at (7.9,3.65) {{\footnotesize\bfseries\S4 System~1}\\[2pt]{\color{black!60}specialist $\cdot$ VLA $\cdot$ WAM}};
\node[box=szero, text width=5.0cm, minimum height=1.2cm] (l0) at (7.9,2.05) {{\footnotesize\bfseries\S3 System~0}\\[2pt]{\color{black!60}four contact-feedback routes}};
\node[box=inkgray, minimum height=4.4cm] (d) at (13.4,3.65) {{\footnotesize\bfseries\S6 Data}\\[4pt]{\color{black!60}datasets\\[1pt]capture routes\\[1pt]retargeting\\[1pt]data by layer}};
\draw[arr] (s1) -- (s2);
\draw[arr] (s1.east) -- (l2.west);
\draw[arr] (s2.east|-l1.west) -- (l1.west);
\draw[arr] (s2.east|-l0.west) -- (l0.west);
\draw[arr] (l2.east) -- (l2.east-|d.west);
\draw[arr] (l1.east) -- (l1.east-|d.west);
\draw[arr] (l0.east) -- (l0.east-|d.west);
\node[draw=black!65, fill=black!3, rounded corners=2.5pt, line width=0.8pt, minimum width=15.6cm, minimum height=0.75cm, align=center] (n) at (7.9,0.65)
  {{\footnotesize\bfseries\S7 Next-generation systems}\quad{\color{black!60}lessons $\cdot$ trends $\cdot$ essentials $\cdot$ open questions}};
\draw[black!30, dashed, line width=0.5pt] (0.1,-0.2) -- (15.7,-0.2);
\node[part, anchor=north west] at (0.05,-0.3) {Appendix};
\foreach \i/\t/\c/\m in {0/A/{Framework notes}/\S2, 1/B/{Tasks and capabilities}/\S3--\S5, 2/C/{Hardware and sensing}/{\S2, \S3}, 3/D/{Data collection}/\S6, 4/E/{Evaluation and reporting}/{\S2, \S3, \S6, \S7}} {
  \node[app] at (1.55+\i*3.2, -1.65) {{\footnotesize\bfseries Appendix~\t}\\[2pt]\c\\[2pt]{\color{black!50}$\to$ \m}};
}
\end{tikzpicture}\end{adjustbox}
\caption{Survey organization. Top: main-text sections; bottom: appendices and the main-text sections they support.}
\label{fig:glance}
\end{figure}
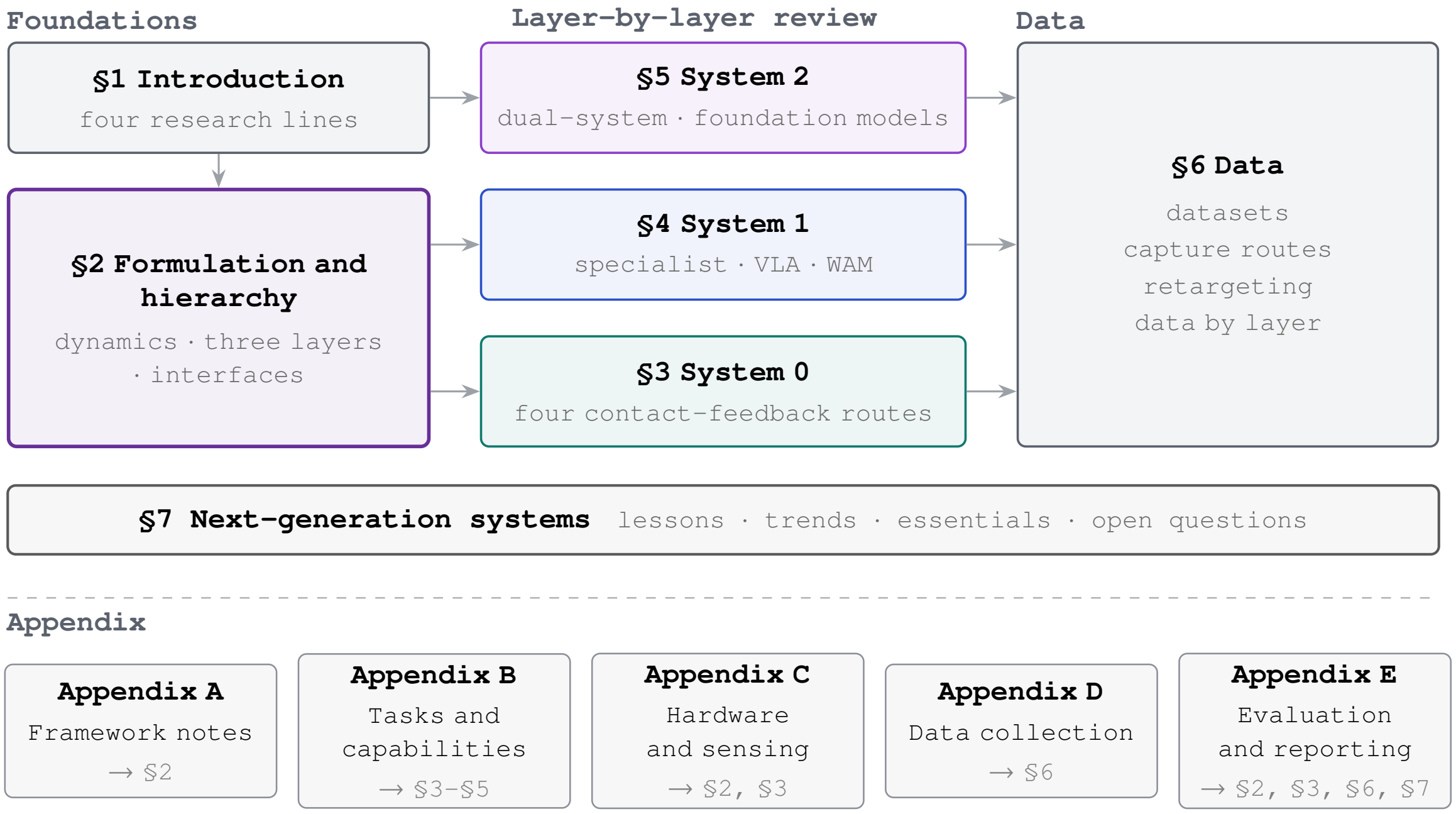

The overall architecture of the main text is shown in Fig.~\ref{fig:glance}.

\section{Supplementary Notes on the Three-Layer Framework}
\label{supp:s1}

This section supplements the three-layer framework of Section~\ref{sec:formulation}: we contrast it with existing hierarchical concepts, then discuss inter-layer boundaries, interfaces and their design principles.
\subsection{Relation to Existing Hierarchical Concepts}
\label{supp:relation}

Our three-layer framework (Section~\ref{sec:form-layers}) both matches and differs from several existing hierarchical concepts. First, the System~1/2 of dual-system models such as GR00T~N1 and Helix both take vision and language as input~\cite{bjorck2025gr00t,figure2025helix}; they roughly correspond to our System~1 and System~2 and can be seen as one realization of the framework's upper two layers. Our added System~0 addresses contact execution, which policy models seldom handle directly; relevant methods range from analytical control and mechanical compliance to simulation training, real-robot interaction and contact demonstrations. Second, the classical hierarchy of task and motion planning plus impedance control divides layers by planning abstraction (symbolic tasks, geometric paths, force-control parameters), with each layer usually hand-designed~\cite{lynch2017modern}; we instead divide layers by run-time responsibility and loop closure, use training data only to explain where each layer's capability comes from, and presuppose no implementation, so each layer may be analytical, learned or hybrid. Third, humanoid robotics often calls high-level planning and low-level motor control the ``brain'' and ``cerebellum''~\cite{miit2023humanoid}; our System~0 corresponds to the part of the ``cerebellum'' that handles contact and force, but we claim no one-to-one mapping between the three layers and the human nervous system: dual-process theory~\cite{kahneman2011thinking} and the ``cerebellum'' are borrowed only as names. End-to-end models are analyzed by the layers they functionally merge (Section~\ref{sec:form-layers}).

\lead{System~0/1/2 across works.} The same terms mean different things in different works. Helix~02 adds a System~0 below System~1/2: a learned controller running at 1\khz{} for whole-body balance and coordination, whose inputs are whole-body joint states and base motion, without touch or object state; fingertip touch and palm cameras feed the 200\hz{} System~1~\cite{figure2026helix02}. $\Psi_0$ also uses three systems; its System~0 is a lower-body tracking controller trained with reinforcement learning that takes an 8-dimensional command including torso pose, base height and locomotion velocity~\cite{wei2026psi0}, following AMO~\cite{li2025amo}, while finger joints are still output directly by the System~1 action expert. The TeleDexter paper does not use these terms; its team's project blog calls the hand controller, trained with simulated RL to track fingertip and object-pose targets, the hand's ``learned cerebellum''~\cite{li2026teledexter,bigai2026teledexterblog}.

\subsection{Inter-Layer Boundaries and Interfaces}
\label{supp:interfaces}

This subsection extends the boundary analysis of Section~\ref{sec:interfaces}, covering evidence for jointly implementing System~2 and System~1, the layer assignment of video models, and how interfaces handle embodiment differences (Table~\ref{tab:interfaces}).

\lead{Boundary between System~1 and System~0.} System~0 adjusts actions from interaction feedback between System~1 updates (Section~\ref{sec:interfaces}). ReTouch places tactile correction in a VLA's high-frequency action module~\cite{zhang2026retouch}, while Helix~02 feeds fingertip touch into its 200\hz{} System~1~\cite{figure2026helix02}. Evidence supports separating fast and slow loops but does not show that the fast loop must be a separately trained model; such work should also report the fast loop's update rate, latency and training source.

\lead{Boundary between System~2 and System~1.} Unlike the boundary above, this one shows signs of weakening in architecture, though the evidence is limited (see the next paragraph). In current practice, System~1 completes individual skills, while System~2 decomposes instructions and orchestrates skills. We therefore distinguish System~2 from System~1 by responsibility, not module (Section~\ref{sec:s2-merge}).

\lead{Architectural and capability evidence for merging System~2 and System~1.} Architecturally, $\pi_{0.5}$ predicts a language subtask and then generates action chunks with an action expert in the same model, running high-level reasoning only at a lower rate~\cite{intelligence202505}; GR00T~N1 optimizes its two modules jointly, with the language part kept frozen~\cite{bjorck2025gr00t}; Cosmos~3 puts the two in two towers of one model, but trains the towers separately and evaluates policies only on grippers~\cite{nvidia2026cosmos3}; $\Psi_0$ implements both layers in one model yet explicitly trains them in stages, freezing the vision--language backbone during post-training~\cite{wei2026psi0}. In capability, general-purpose foundation models such as GPT-6 Astra~\cite{galbot2026astra,zhang2026unexpected} can already handle both planning and action output under paused or stepped execution (Section~\ref{sec:s2-general}).

\lead{Layer assignment of video models.} Distinguishing System~2 from System~1 by responsibility needs refinement for video models. Section~\ref{sec:s2-dual} uses the \emph{deliverable} as the primary criterion to separate video rollouts acting as System~2 from WAMs, which belong to System~1: the former deliver a plan that can be inspected on its own, the latter deliver action chunks. The two also differ in three further respects. The first is \emph{time scale}: System~2 generates in one pass a rollout of several seconds covering a whole subtask, in principle regenerating it only when a new subtask begins or execution fails, while the lower layers run at their own rates in between; a WAM predicts only one action chunk's duration at a time and is called at the policy rate together with the actions. The second is \emph{coupling with the lower layers}: the video plan of System~2 is executor-independent, so changing the executor or hand needs no retraining of the video model; the video prediction of a WAM, even if pretrained separately, is read by the action head only as an internal representation and is thus tied to the target hand's action space. The third is \emph{whether it makes task decisions}: a System~2 rollout determines which object is manipulated and its goal location, and in principle could first be checked by a VLM and regenerated if implausible (existing work has not yet done this); a WAM's prediction serves only action generation.

\lead{Interface representations.} Section~\ref{sec:form-interfaces} describes the System~1--System~0 and System~2--System~1 interfaces. Table~\ref{tab:interfaces} summarizes existing interface representations and their properties.

\begin{table}[tp]
\caption{Interface representations between layers and their properties\textsuperscript{a)}}
\label{tab:interfaces}
\scriptsize
\setlength{\tabcolsep}{3pt}
\begin{tabularx}{\textwidth}{@{}Q{49mm}lZcccc@{}}
\toprule
Representation & Boundary & Examples & Contact & \makecell{Emb.-\\agnostic} & \makecell{Human\\data} & \makecell{Interpre-\\table} \\\midrule
Joint position targets & S1$\to$S0 & DP3~\cite{ze20243d}, DexVLA~\cite{wen2025dexvla} & \xmark & \xmark & \pmark & \cmark \\
Fingertip/keypoint targets & S1$\to$S0 & DexterityGen~\cite{yin2025dexteritygen}, DexFLEX~\cite{wan2026dexflex} & \xmark & \pmark & \cmark & \cmark \\
Object trajectory/pose & S1$\to$S0 & GOTT~\cite{liu2026gott}, SimToolReal~\cite{kedia2026simtoolreal} & \xmark & \cmark & \cmark & \cmark \\
Hand--object reference trajectory & S1$\to$S0 & GALATEA~\cite{wu2026galatea}, Dex-X~\cite{chen2026dexx} & \xmark & \pmark & \cmark & \cmark \\
Skill call & S1$\to$S0 & MoDE-VLA~\cite{tang2026modevla}, DexScrew~\cite{hsieh2026dexscrew} & \xmark & \pmark & \xmark & \cmark \\
Contacts + wrenches & S1$\to$S0 & CHORD~\cite{zhu2026dexterous}, FOMO-Dex~\cite{yuan2026force} & \cmark & \pmark & \pmark & \cmark \\
Grasp intent/pose & S2$\to$S1 & DexVLG~\cite{he2025dexvlg}, AffordDexGrasp~\cite{wei2025afforddexgrasp} & \xmark & \pmark & \pmark & \cmark \\
Language subtask/goal box/skill call & S2$\to$S1 & DexGraspVLA~\cite{zhong2025dexgraspvla}, RoboDexVLM~\cite{liu2025robodexvlm} & \xmark & \cmark & \cmark & \cmark \\
Future frames/video & S2$\to$S1 & Large Video Planner~\cite{chen2025lvp}, TC-IDM~\cite{mi2026tcidm} & \xmark & \cmark & \cmark & \cmark \\
Latent representations & S2$\to$S1 & GR00T N1~\cite{bjorck2025gr00t}, villa-X~\cite{chen2025villa} & \xmark & \pmark & \pmark & \xmark \\
Reward (training/online optimization) & S2$\to$S0/S1 & Eureka~\cite{ma2023eureka}, Language to Rewards~\cite{yu2023language} & \pmark & \cmark & \xmark & \cmark \\
\bottomrule
\end{tabularx}
\tabnote{a) Boundary: layers connected. Contact: directly specifies contact location/force; Emb.-agnostic (embodiment-agnostic): reusable on another hand without rewriting; Human data: supervision directly from human video/wearable recordings. \cmark{} yes, \xmark{} no, \pmark{} partial/method-dependent. Listed wrenches: training rewards or task config. FOMO-Dex: upper layer still sends motion commands. villa-X, GR00T N1: latents passed inside the model.}
\end{table}

\lead{Where embodiment differences reside.} Dexterous hands differ in finger count, kinematics, actuation and sensing. At System~2, embodiment differences are mostly abstracted away; at System~1, cross-embodiment learning relies on unified robot--object representations, human-like contact representations, morphology-conditioned eigengrasps, functionally aligned actuator coordinates and canonical hand parameterizations~\cite{wei2024mathcaldro,wu2025cedex,zhang2025machagrasp,zhang2026unidex,wei2026one}; at System~0, embodiment differences cannot be abstracted away but can be isolated: GOTT shares one contact-acquisition primitive across hands~\cite{liu2026gott}, GET-Zero adapts an in-hand rotation policy zero-shot to modified versions of the same hand~\cite{patel2024get}, and TeleDexter retrains the controller per hand with the same pipeline~\cite{li2026teledexter}. Hence kinematic and control details should gradually move down to System~0, while embodiment capabilities such as reachable hand shapes, payload and usable contacts must still be exposed upward.

\begin{figure}[tp]
\centering
\begin{adjustbox}{max width=\linewidth}\begin{tikzpicture}[font=\scriptsize, x=1cm, y=1cm,
  itf/.style={draw=#1!70, rounded corners=2pt, fill=white, text width=3.5cm, align=flush center, minimum height=1.3cm, inner sep=2pt},
  row/.style={font=\scriptsize\bfseries, anchor=west, inner sep=0pt},
  arr/.style={-{Stealth[length=2mm]}, line width=0.7pt, black!60}]
\fill[szero!8, rounded corners=3pt] (0,1.95) rectangle (16.4,3.95);
\node[row, text=szero!80!black] at (0.15,3.73) {System~1 $\to$ System~0 (run by System~0)};
\foreach \x/\t/\n in {2.1/{Contacts + wrenches}/{explicit, hard to label},
  6.17/{Joint targets}/{contact forces implicit},
  10.23/{Fingertips / keypoints}/{close to human data},
  14.3/{Object trajectory}/{System~0 makes own contacts}} {
  \node[itf=szero] at (\x,2.8) {\textbf{\t}\\[1pt]{\tiny\textcolor{black!60}{\n}\par}};
}
\fill[stwo!8, rounded corners=3pt] (0,-0.25) rectangle (16.4,1.8);
\node[row, text=stwo!80!black] at (0.15,1.58) {System~2 $\to$ System~1 (run by System~1)};
\foreach \x/\t/\n in {1.66/{Grasp intent}/{may be unreachable},
  4.93/{Language subtask}/{interpretable, coarse},
  8.2/{Future frames}/{no forces},
  11.47/{Latent action / plan}/{learnable, opaque},
  14.74/{Reward}/{mainly training; also System~0}} {
  \node[itf=stwo, text width=2.95cm] at (\x,0.6) {\textbf{\t}\\[1pt]{\tiny\textcolor{black!60}{\n}\par}};
}
\draw[arr] (0,-0.55) -- (16.4,-0.55);
\node[anchor=north west, font=\tiny, text=black!70] at (0,-0.6) {Physically explicit};
\node[anchor=north east, font=\tiny, text=black!70] at (16.4,-0.6) {Semantically abstract};
\end{tikzpicture}\end{adjustbox}
\caption{The spectrum of interface representations between layers. Top: interfaces executed by System~0, where more abstract commands leave more contact decisions to the lower layer; bottom: interfaces executed by System~1, reflecting the trade-off between interpretability and learnability. From left to right, interfaces become less physically explicit and more semantically abstract.}
\label{fig:interfaces}
\end{figure}
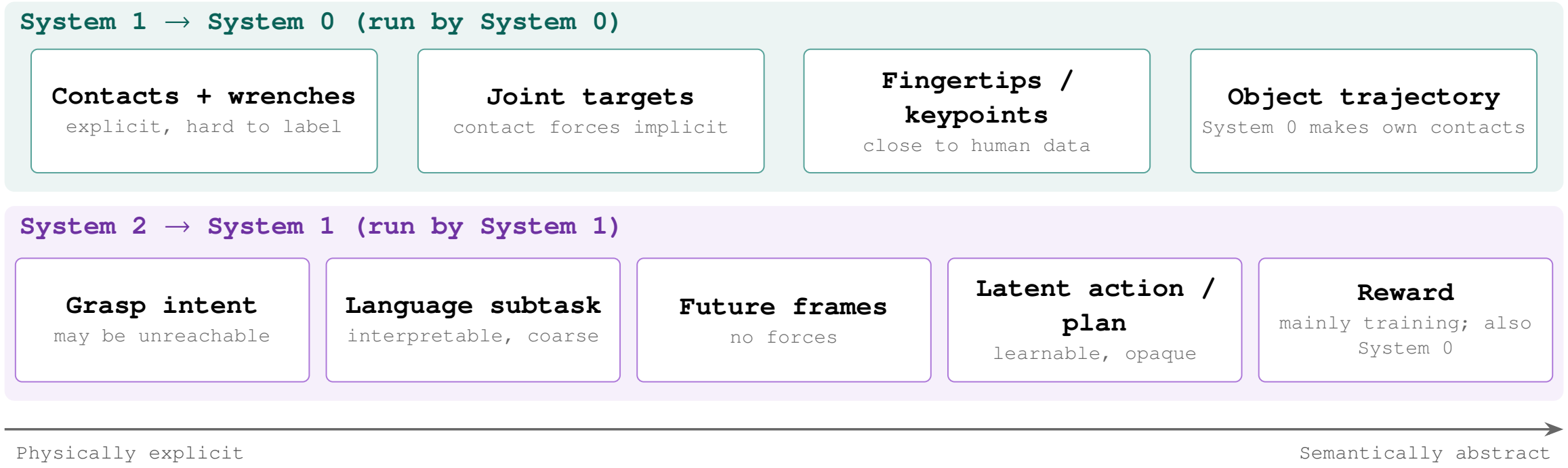

\lead{Interface design principles.} Expanding on ``unified inter-layer interfaces'' in Section~\ref{sec:next-essentials}, we summarize four interface design principles. (1) Send intent, not joint-by-joint trajectories: the lower layer receives commands stating intent (object motion, coarse fingertip trajectories, contact targets) and decides how to realize them~\cite{wan2026dexflex,liu2026gott}; one feasible organization combines motion references that describe geometric motion with contact targets that describe interaction, while System~0 locally corrects, from interaction feedback, execution deviations caused by retargeting errors, object pose errors and contact changes. (2) Feed execution information upward. System~0 returns contact-state summaries and System~1 returns progress or failure signals, so that upper layers can adjust skills or plans. (3) Match signals to rates: high-frequency tactile, force and proprioceptive signals are handled in the fast loop of System~0, contact states or events let System~1 update actions, and semantic contact outcomes let System~2 adjust plans; the dual-rate structure of T-Rex (an asynchronous tactile expert refines a 16-step action chunk every 4 steps) instantiates the first two levels~\cite{niu2026trex}. (4) Isolate embodiment differences at the bottom: hand-specific knowledge belongs in System~0, so that System~1 and System~2 can be shared across hands~\cite{wei2026one,liu2026gott}. Fig.~\ref{fig:interfaces} arranges the interface representations along a spectrum by physical explicitness and embodiment dependence.

\section{Dexterous Tasks and Capabilities}
\label{supp:s2}

This section analyzes what dexterous tasks require of hand hardware and of control at each layer, and organizes tasks of varying difficulty into a capability ladder, as task background for the layer-by-layer review. Tasks demand different things of the hand: grasping establishes contact with an object, transport maintains the object--hand relation, in-hand manipulation changes this relation, and tool use additionally changes another object or process. Task definitions must respect the evaluation boundary: a policy that starts with the object in the palm is untested on acquiring it from the table, and placing a tool at the intended pose does not mean the tool has performed its function. The difficulty of each task class lies in coordinating contact modes. When the index finger moves around a cylinder, for example, the other fingers must first take the load; squeezing too hard blocks rotation, while releasing too early loses support; rolling, sliding and breaking contact correspond to different feasible motions, and the controller must coordinate both finger positions and switches between contact modes~\cite{lynch2017modern}. In tool use, a grasp that holds the tool's weight may still fail under reaction forces from pressing, cutting or twisting once the tool contacts the workpiece. These requirements also depend on hardware: keeping a load while one finger moves requires enough independent joints and sustained fingertip force, modulating squeezing force requires actuators that accept force or impedance commands, and catching the onset of slip requires sufficiently fast contact sensors.
\subsection{The Capability Ladder of Dexterous Manipulation}

\begin{figure}[tp]
\centering
\resizebox{\linewidth}{!}{%
\begin{adjustbox}{max width=\linewidth}\begin{tikzpicture}[font=\scriptsize, x=1cm, y=1cm,
  cell/.style={rounded corners=1.5pt, minimum width=2.8cm, minimum height=0.85cm, text width=2.7cm, align=flush center, inner sep=1pt, font=\tiny},
  newc/.style={cell, draw=#1, fill=#1!12, line width=0.6pt, text=black},
  oldc/.style={cell, draw=black!18, fill=black!3, text=black!45},
  n2/.style={newc=stwo}, n1/.style={newc=sone}, n0/.style={newc=szero},
  rowlab/.style={font=\scriptsize\bfseries, anchor=east}]
\def\W{2.95}\def\H{0.45}
\foreach \i/\name/\ex in {
  0/Grasping/{DexGraspNet,\\Dexonomy,\\DexGraspVLA},
  1/{In-hand\\manipulation}/{Dactyl, Hora,\\AnyRotate},
  2/{Tools and\\articulated\\objects}/{DexArt,\\SimToolReal,\\Play2Perfect},
  3/{Bimanual and\\long-horizon}/{Bi-DexHands,\\DexCap, EgoScale},
  4/Humanoids/{GR00T N1,\\OmniH2O, FAME}} {
  \pgfmathsetmacro{\xx}{\i*\W}
  \pgfmathsetmacro{\yy}{1.15+\i*\H}
  \pgfmathtruncatemacro{\shade}{6+\i*4}
  \fill[sone!\shade] (\xx,0) rectangle (\xx+\W,\yy);
  \draw[black!45] (\xx,\yy) -- (\xx+\W,\yy);
  \node[font=\footnotesize\bfseries, anchor=south west, align=flush left, inner sep=2pt] at (\xx+0.05,\yy+0.02) {\name};
  \node[font=\scriptsize, text=black!60, align=flush left, anchor=south west, inner sep=2pt] at (\xx+0.05,0.05) {\ex};
}
\draw[black!45] (0,0) -- (5*\W,0);
\node[rowlab, text=stwo] at (-0.1,-0.55) {System~2};
\node[rowlab, text=sone] at (-0.1,-1.5) {System~1};
\node[rowlab, text=szero] at (-0.1,-2.45) {System~0};
\foreach \i/\sa/\ta/\sb/\tb/\sc/\tc in {
  0/n2/{Target object}/n1/{Approach pose + grasp shape}/n0/{Stable multi-point contact},
  1/oldc/{Kept: target object}/n1/{Target object orientation}/n0/{Occluded switching;\\controlled sliding},
  2/oldc/{Kept: target object}/n1/{Functional grasp + tool / joint motion}/n0/{Force on world via tool / joint},
  3/n2/{Long-horizon skill chaining; hand roles}/n1/{Bimanual motion coordination}/oldc/{Kept: single-hand\\contact, tool force},
  4/n2/{Loco-manipulation\\planning}/n1/{Arm--torso--hand goal coordination}/n0/{Hand load $\leftrightarrow$ walking balance}} {
  \pgfmathsetmacro{\cx}{\i*\W+\W/2}
  \node[\sa] at (\cx,-0.55) {\ta};
  \node[\sb] at (\cx,-1.5) {\tb};
  \node[\sc] at (\cx,-2.45) {\tc};
}
\draw[-{Stealth[length=2mm]}, line width=0.7pt, black!60] (0,-3.1) -- node[below, font=\scriptsize]{Each rung: new requirements on $\geq$1 layer} (5*\W,-3.1);
\node[n0, minimum width=0.5cm, text width=0.4cm, minimum height=0.28cm] (lg1) at (3.6,-3.85) {};
\node[anchor=west, font=\scriptsize] at (lg1.east) {New at this rung};
\node[oldc, minimum width=0.5cm, text width=0.4cm, minimum height=0.28cm] (lg2) at (7.6,-3.85) {};
\node[anchor=west, font=\scriptsize] at (lg2.east) {Carried over from rung below};
\end{tikzpicture}\end{adjustbox}%
}
\caption{The capability ladder of dexterous manipulation. Top: five rungs of tasks with representative works; bottom: the requirements each rung places on System~2, System~1 and System~0, colored where new at that rung and gray where carried over from the rung below. Success at one rung does not directly compose into capability at the next.}
\label{fig:ladder}
\end{figure}
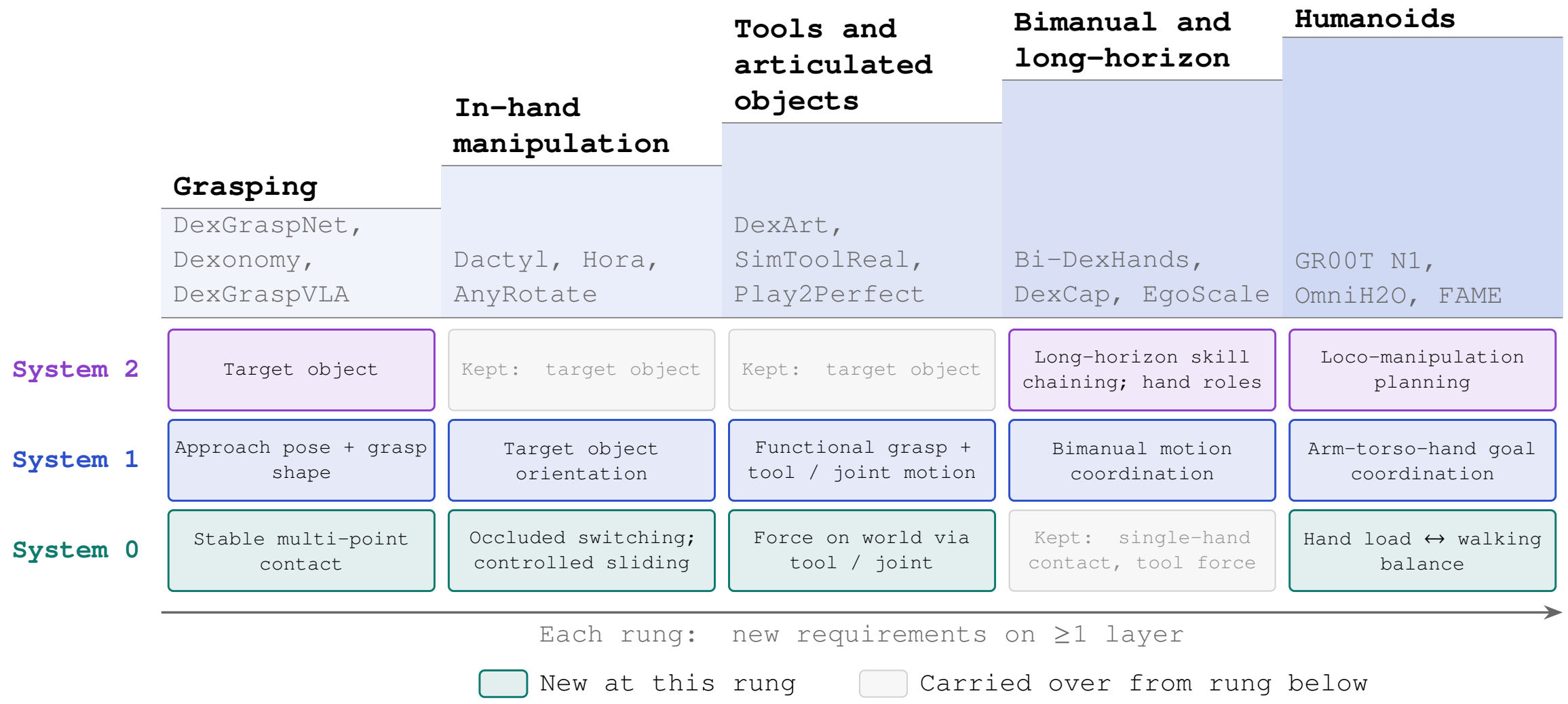

The same class of methods is often applied to tasks of very different difficulty. Fig.~\ref{fig:ladder} arranges these tasks into a ladder (ordered by increasing requirements on the layers, not a strict ranking of overall difficulty) and lists, rung by rung, the requirements on System~2, System~1 and System~0: each step up adds a new requirement on at least one layer; Table~\ref{tab:s1-tasks} further compares initial conditions, loop signals, outputs and evaluation endpoints by task type. The higher the rung, the closer the output is to action chunks rather than joint targets closed-loop at every cycle, and the more evaluation relies on staged progress rather than reached poses; the humanoid rung currently has the fewest available public benchmarks.

\begin{table}[tp]
\caption{Skills by task type: initial condition, loop signals, output, endpoint and benchmarks\textsuperscript{a)}}
\label{tab:s1-tasks}
\scriptsize
\setlength{\tabcolsep}{3pt}
\begin{tabularx}{\textwidth}{@{}Q{31mm}Q{13mm}lQ{28mm}lZc@{}}
\toprule
Task type & Initial condition & \makecell[l]{Loop\\signals} & Output & Endpoint & Representative benchmarks/datasets & \makecell{Main\\layer} \\\midrule
Dexterous grasping & Tabletop & D (+L) & Grasp pose & Pose & DexGraspNet~\cite{wang2022dexgraspnet}, Dexonomy~\cite{chen2025dexonomy} & S1 \\
In-hand reorientation & In palm & P (+D, T) & Joint targets, per-cycle closed loop & Pose & Shadow Hand tasks~\cite{plappert2018multi}, RGMC~\cite{yu2025robotic} & S0 \\
Tool/instrument use & Tabletop & V, P & Object targets & Effect & DexBioLab~\cite{wu2026autobio} & S1, S2 \\
Articulated objects & Tabletop & D, P & Joint targets & Effect & DexArt~\cite{bao2023dexart} & S1 \\
Bimanual coordination & Tabletop & V, P & Bimanual action chunks & Progress & Bi-DexHands~\cite{chen2022human}, HumanoidBench~\cite{sferrazza2024humanoidbench} & S0, S1 \\
Long-horizon + language & Tabletop & V, L & Subtasks + action chunks & Progress & DexVerse~\cite{yao2026dexverse}, DexJoCo~\cite{wang2026dexjoco}, DexBioLab~\cite{wu2026autobio} & S2, S1 \\
Humanoid loco-manipulation & Moving & V, P & Whole-body + hand targets & \makecell[tl]{Effect +\\balance} & HumanoidBench~\cite{sferrazza2024humanoidbench} & S0$\sim$S2 \\
\bottomrule
\end{tabularx}
\tabnote{a) Loop signals: main-text codes plus L (V RGB, D depth/point cloud, P proprioception, T tactile, L language). Endpoint: Pose = target pose/configuration reached; Effect = function achieved (driving in, insertion, opening/closing); Progress = staged score.}
\end{table}

\lead{Composing capabilities.} Results on one rung do not directly compose into capabilities on the next. For example, a grasp good enough to lift an object may occupy exactly the fingers needed to operate the tool's handle; integration may then require reorienting the object in hand, regrasping, or first setting the tool on a support surface. An in-hand rotation result provides evidence for one such transition only under its tested initial conditions and does not demonstrate a complete ``acquire--manipulate'' sequence. Composability is a property of the interfaces between skills and between layers, not of individual skills, and still largely lacks systematic, direct testing.

\section{Hardware and Sensing}
\label{supp:s3}

This section reviews common dexterous hand platforms, actuation and control modes, mechanical compliance, sensing modalities and tactile simulation, and hand--body coordination on humanoid robots, as hardware and sensing background for the layer-wise discussion.
\subsection{Dexterous Hand Platforms and Hardware Rates}

\lead{Evolution of dexterous hand platforms.} Table~\ref{tab:hand-platforms} and Fig.~\ref{fig:gallery} list chronologically the hands common in learning research that have public kinematic models, revealing three trends. First, high-DoF hands have moved from expensive research platforms (Shadow Hand) to mass-producible commercial products (Wuji Hand and Sharpa Wave have 20 and 22 active DoFs), and more hands use independent per-joint actuation. Second, cost has fallen from specialized research platforms to the order of a few thousand US dollars, enabling open-source designs and reproduction~\cite{shaw2023leap}. Third, sensing has expanded from joint positions alone to current, joint torque and fingertip touch, as in new products such as Revo 3, Sharpa Wave and XHAND1 PRO~\cite{brainco2026revo3,sharpa2026w02,robotera2026xhandpro}. The latter two trends give dexterous hands, for the first time, the hardware to support System~0 learning, while platform differences in actuation, control interfaces and sensing make cross-hand transfer a pressing problem. Research platforms focused on mechanism design, such as compliant underactuated hands and hands with tactile skin, are covered in Section~\ref{supp:mech}.

\begin{table}[tp]
\caption{Dexterous hand platforms commonly used in learning research, ordered by release\textsuperscript{a)}}
\label{tab:hand-platforms}
\scriptsize
\setlength{\tabcolsep}{2.6pt}
\begin{tabularx}{\textwidth}{@{}Q{18mm}ccQ{21mm}cQ{27mm}ZQ{17.5mm}@{}}
\toprule
Hand & Year\textsuperscript{b)} & \makecell{Fingers /\\DoFs} & \makecell[l]{Actuation and\\transmission\textsuperscript{c)}} & \makecell{Back-\\drivable} & Joint control interface & Force and tactile sensing & \makecell[l]{Mass /\\tip force} \\\midrule
Shadow Hand~\cite{shadow2024hand,kochan2005shadow} & 2005 & 5 / 20 & Antagonistic tendons (motors + tendons) & \cmark\textsuperscript{d)} & Joint pos. & Joint pos.; 40 tendon-tension sensors; fingertip tactile (std.\ thumb/index, optional others) & 4.3\,kg / --- \\
Allegro~\cite{wonik2024allegro,qi2022hand} & 2012 & 4 / 16 & Rotary motors + reducers & --- & Host-side PD torque; policies often send pos.\ at 20\hz & Joint pos. & 1.08\,kg / --- \\
Inspire RH56~\cite{inspire2024rh56,inspire2026rh56dfx} & 2019 & 5 / 6 & Linear servos + linkages (underact.) & \xmark\textsuperscript{e)} & Pos.\ + force ctrl, RS485/CAN & Force sensor/finger; optional tactile (some models) & 0.54\,kg / 15\,N thumb, 10\,N others (RH56DFX) \\
Ability Hand~\cite{psyonic2022ability} & 2021 & 5 / 6 & Rotary motors + linkage coupling & --- & Pos./vel./torque ctrl & 30 tactile sensors (6/finger) & $\approx$0.49\,kg / --- \\
LEAP Hand~\cite{shaw2023leap} & 2023 & 4 / 16 & Rotary servos (motor + gears) & --- & Pos.; current ctrl + limiting & Joint pos.\ + currents & 0.60\,kg / --- \\
Unitree Dex3\nobreakdash-1~\cite{unitree2024dex3} & 2024 & 3 / 7 & 6 direct-drive + 1 geared & --- & Hybrid force--pos.\ ctrl & 33 tactile sensors & 0.71\,kg / --- \\
XHAND1~\cite{robotera2026xhandmanual,robotera2024xhandprotocol,robotera2026xhandweb} & 2024 & 5 / 12 & Rotary motors + gears (per joint) & \cmark & Pos., current-loop force, hybrid force--pos.; settable stiffness/\allowbreak damping/\allowbreak feedforward torque & Motor currents; fingertip arrays ($>$100 taxels/finger, 3D force) & 1.1\,kg / 15\,N \\
Wuji Hand~\cite{wuji2026v1manual} & 2025 & 5 / 20 & Rotary direct drive, self-locking & \xmark & Pos.\ ctrl, 1\khz$\times$20 axes & None built in; optional full-palm tactile add-on ($>$400 taxels, 120\hz) & 0.58\,kg / 15\,N \\
Sharpa Wave~\cite{sharpa2026manual} & 2025 & 5 / 22 & --- & \cmark\textsuperscript{d)} & Pos./\allowbreak admittance/\allowbreak impedance/\allowbreak zero-force, 500\hz & 5 torque sensors; 5 visuotactile fingertips (30\hz/50\,ms or 180\hz/20\,ms) & 1.3\,kg / 20\,N \\
Revo 3~\cite{brainco2026revo3} & 2026 & 5 / 21 & Per-joint direct-drive motors & \cmark & EtherCAT/CAN FD/RS-485, 500\hz & By model: none / fingertip 3D force (5) / full-palm piezoresistive (451 taxels) / palm piezoresistive (336 taxels) + fingertip visuotactile & --- / $\geq$25\,N \\
Wuji Hand 2~\cite{wuji2026hand2docs} & 2026 & 5 / 20 & Rotary direct drive & \cmark & MIT mode (default) + pos.\ ctrl, 1\khz$\times$20 axes & None built in (current beta) & 0.80\,kg\textsuperscript{f)} / --- \\
XHAND1 PRO~\cite{robotera2026xhandpro} & 2026 & 5 / 21 & Rotary motors + gears (quasi-direct drive) & \cmark & MIT/zero-force/pos.\ ctrl & Full-palm capacitive, 18 regions (5 fingertip, 10 finger-pad, 3 palm) + proximity & 0.88\,kg / 15\,N \\
\bottomrule
\end{tabularx}
\tabnote{a) From vendor documents or cited papers; not independently verified, and test conditions differ. Fingers / DoFs counts active DoFs (total joints: Shadow 24, Inspire 12, Ability 10). MIT mode: joint impedance with position, velocity, stiffness, damping and feedforward torque. pos./vel.: position/velocity; underact.: underactuated; std.: standard; ---: not reported. b) First release or delivery; Inspire: 2019 product certification, used on a dual-arm robot in 2020~\cite{liang2021dmp}. c) Back-drivability per vendor; Wuji Hand is the first generation (second generation: see Wuji Hand~2). d) Joints move freely in zero-force mode. e) Self-locks when unpowered. f) With padding and cables; bare hand 0.65\,kg.}
\end{table}

\input{en/figures/fig_gallery}

\lead{Hardware rates.} The rates of control loops and sensing streams set the feedback latency available to System~0. Consider the public configuration of Sharpa Wave: the joint loop runs at 500\hz; the vision-based fingertip tactile sensors output processed force and deformation at 30\hz{} with about 50\,ms latency in standard mode, and in high-performance mode output raw images at up to 180\hz, processed on the host GPU, with about 20\,ms latency~\cite{sharpa2026manual}. These latencies equal roughly 25 and 10 joint control cycles (Fig.~\ref{fig:rates}); the numbers reflect only specific sensor and processing configurations, and whether a policy can use this information also depends on observation update timing and the execution interface. The first-generation Wuji hand provides a 1\khz{} joint interface; XHAND1 reports motor currents, with a vendor-stated whole-hand control frequency of 83\hz~\cite{robotera2026xhandweb}. In standard configurations, Sharpa Wave, Wuji Hand and XHAND1 have no sensing on the palm or inner phalanges, so loads transmitted there are unobservable; newer products have begun to add palm and phalanx touch (see Table~\ref{tab:hand-platforms})~\cite{robotera2026xhandpro,sharpa2026w02,wuji2026v1manual}.

\input{en/figures/fig_rates}

\subsection{Actuation and Control Modes}
\label{supp:drive}
\label{supp:mech}

The contact force from a given position command depends on the actuation mechanism, control mode, gains and actual contact conditions (Section~\ref{sec:form-dynamics}). The first-generation Wuji hand uses self-locking direct-drive joints under position control, so the controller must actively move the target position to yield to an external load~\cite{wuji2026v1manual}; Sharpa Wave offers position, admittance and impedance modes and a back-drivable zero-force mode~\cite{sharpa2026manual}, and in impedance mode the force of a blocked finger grows with the position error and the set stiffness; XHAND1 accepts joint targets in position mode and allows setting joint PID gains and torque limits~\cite{robotera2024xhandprotocol}; hence the control mode, gains and torque limits used during collection are part of the action and, like camera intrinsics, should be recorded, used as training conditions and reproduced at deployment; otherwise reliable sim-to-real transfer and cross-platform reproduction are hard to achieve.

\lead{Contact regulation in the mechanism.} Underactuated and elastic structures can also perform much contact regulation passively in the mechanism (Section~\ref{sec:s0-compliance}). Underactuated compliant hands such as the i-HY hand~\cite{odhner2013compliant} and the BRL/Pisa/IIT SoftHand~\cite{li2022brlpisaiit} conform passively to objects and grasp robustly without any high-frequency controller. Recent designs place compliance and sensing selectively, or co-optimize morphology and control for adaptability and control~\cite{lin2026craft,kang2026plato,yuan2025development,zhao2024embedding,fay2025house,bai2025design}.

\subsection{Sensing Modalities and Tactile Sensors}
\label{supp:sensing}

The layers differ not only in rate but also in what they sense. Complementing ``observation modalities'' in Section~\ref{sec:form-layers}, this subsection focuses on touch, force and object state; Table~\ref{tab:modalities} gives the roles of the other modalities. Touch matters most: it is both what distinguishes dexterous hands from grippers and the modality with the most inconsistent evidence so far.

\begin{table}[tp]
\caption{Modalities and the layers they serve. \cmark: primary input in current work; \pmark: used by some; \xmark: rarely used}
\label{tab:modalities}
\scriptsize
\setlength{\tabcolsep}{4pt}
\begin{tabularx}{\textwidth}{@{}Q{53mm}cccZ@{}}
\toprule
Modality & S0 & S1 & S2 & Main limitations for dexterous hands \\\midrule
Vision (RGB/depth/point cloud) & \pmark & \cmark & \cmark & Hand occludes own contacts; S0 uses it mainly for object state \\
Object state (pose/keypoints/geometry) & \cmark & \pmark & \pmark & Extra sensing + calibration; large errors under occlusion \\
Proprioception + joint torque & \cmark & \cmark & \xmark & Most low-cost hands lack torque sensing \\
Tactile & \cmark & \pmark & \pmark & Heterogeneous sensors; latency; costly simulation; scarce data \\
Force/wrench & \cmark & \pmark & \xmark & Rarely measured in demos \\
Sound/vibration & \pmark & \pmark & \xmark & Few systems; generality unclear \\
Language & \xmark & \pmark & \cmark & Usually task goals, not contact states/target forces \\
\bottomrule
\end{tabularx}
\end{table}

\lead{Sensors.} Optical tactile sensors image the deformation of a soft skin. DIGIT achieves high-resolution touch in a compact form usable for in-hand manipulation~\cite{lambeta2020digit}; later work improved field of view, shape reconstruction and size, but mostly without validation on dexterous hands~\cite{padmanabha2020omnitact,do2022densetact,andrussow2023minsight,li2025classification,li2024when}. Fingertip sensors miss contacts on the palm and phalanges, which dominate power grasps and tool use; whole-hand touch (e.g., the F-TAC Hand) can support adaptive grasping~\cite{zhao2024embedding}. Sensors should be compared by the contact decisions they support, not only by resolution: a fingertip contact flag detects contact but cannot resolve shear or object pose, whereas binary contact signals distributed over the fingers and palm suffice for in-hand rotation learned on real objects~\cite{yin2023touch}.

\lead{Force and language.} Force can be measured directly by wrist or fingertip force sensors or estimated indirectly from joint torques or motor currents; indirect estimates require a transmission model and validation against independent loads, and should not be conflated with raw tactile signals. DexForce shows that forces measured during kinesthetic demonstration can serve both to construct force-informed action targets and as policy observations, with their effect depending on the training and deployment configuration~\cite{chen2025dexforce}. Language is the usual instruction interface of System~2 and can also condition System~1~\cite{yan2025maniflow,wen2025dexvla}.

\lead{Representations of object state.} Object-state representations available to System~0 include object poses or keypoints (TeleDexter's observations and targets both include object pose~\cite{li2026teledexter}; SimToolReal and GOTT condition on object pose sequences and object trajectories~\cite{kedia2026simtoolreal,liu2026gott}), point clouds or depth (Visual Dexterity closes the loop on depth point clouds~\cite{chen2022visual}), geometric models such as meshes or URDFs, and latent representations encoded from video. Some policies, such as Hora~\cite{qi2022hand}, infer object state from proprioceptive history alone; Table~\ref{tab:s0-census} lists the feedback used by each work.

\lead{Contact observations, mechanical estimates and control uses.} The loop-signal codes T, F and J in Table~\ref{tab:s0-census} mark only input categories; signals under the same code need not measure the same physical quantity. Table~\ref{tab:s0-signal-map} separates what sensors observe directly, what algorithms can estimate or infer, what should be independently validated, and typical control uses; comparisons across works should state the signals actually used, the physical quantities independently validated, and how these serve to detect contact and slip, regulate contact force or adjust contact locations.

\begin{table}[tp]
\caption{Contact observations, force-related estimates and their control uses\textsuperscript{a)}}
\label{tab:s0-signal-map}
\scriptsize
\setlength{\tabcolsep}{3pt}
\begin{tabularx}{\textwidth}{@{}Q{25mm}Q{44mm}Q{44mm}Z@{}}
\toprule
Directly observed signal & Estimable/inferable quantities & Quantities to validate independently & Typical control uses \\\midrule
Binary contact/contact region & Contact presence, location or mode & Detection accuracy, location error, event latency & Contact onset/switching; slip-event detection \\
Tactile image/taxel response & Local deformation, contact distribution; normal/tangential load (calibrated) & Load--signal map, normal-force error; shear magnitude, signed tangential components (separately) & Contact stability, slip detection, contact-location adjustment/compliant correction \\
Fingertip F/T sensor & Local resultant F/T (sensor frame); multi-contact distribution needs inference & Range, resolution, frame transform, error under independent loads & Force regulation, contact-load management, force--position coordination \\
Joint torque/motor current & Joint-chain load; external contact force/location usually model-estimated & Friction, temperature, dynamics model, contact-location uncertainty & Indirect contact detection, load estimation, active compliance \\
Proprioception + state history & Latent est./prediction of contact mode, object state, slip risk & Est.\ error vs.\ independent state labels; downstream control gain & State maintenance under occlusion, candidate-action evaluation, recovery \\
\bottomrule
\end{tabularx}
\tabnote{a) A device may output raw or processed quantities; entries follow cited papers' configuration. Sensor specs, estimation accuracy and task success are not interchangeable. F/T: force/torque; est.: estimation.}
\end{table}

\subsection{Fidelity of Tactile Simulation}
\label{supp:tacsim}

Section~\ref{sec:s0-observe} decomposes the error of tactile-related simulation into four stages: hand--object and actuator dynamics, sensing-layer mechanics, signal generation, and estimation and control. Table~\ref{tab:s0-simchain} lists, for each stage, what is simulated, the calibration basis, independently validated quantities and common residual errors, against which we compare the trade-offs of existing tools and works.

TacSL simulates both visuotactile images and contact-force distributions on the GPU, covering signal generation, and mainly targets visuotactile sensors on parallel grippers~\cite{akinola2024tacsl}; the force-commanded grasping work in Section~\ref{sec:s0-force} instead generates touch by approximating the distance from virtual taxels to the object surface with linear springs, without simulating elastomer deformation or optical imaging, and gives only a qualitative comparison of simulated and real contact regions~\cite{zhao2026closing}. Such geometric approximations suffice for its observations at the level of contact regions and resultant forces, but do not directly extend to tasks that depend on shear direction or local stress distribution. Tactile Genesis simulates over twenty thousand environments in parallel on a single GPU, offers sensor models of different fidelity (contact probes, kinematic taxels and elastomer taxels), and compares sensor type, coverage, resolution and noise on several hands, finding whole-hand coverage better than fingertip-only coverage~\cite{chung2026tactilegenesis}. The XHAND1 SDK provides both raw three-axis readings for individual taxels and an aggregate signal for each fingertip; lacking the taxel positions and response characteristics needed to register individual taxels to the simulated probes, the team used the per-finger aggregate signal in its XHAND1 real-robot validation, under which the policy achieved 1$\sim$2 consecutive rotations before dropping the object.

Moreover, tasks place different demands on each stage: detecting contact mainly relies on contact timing and location; estimating normal or shear force magnitude requires a calibrated load--signal mapping; and recovering directed tangential forces, predicting slip or deciding when to adjust finger contact locations further require trustworthy tangential signals and dynamic response.

\begin{table}[tp]
\caption{Error stages in tactile-related simulation and what each requires for validation\textsuperscript{a)}}
\label{tab:s0-simchain}
\scriptsize
\setlength{\tabcolsep}{3pt}
\begin{tabularx}{\textwidth}{@{}Q{20mm}Q{33mm}Q{30mm}Q{34mm}Z@{}}
\toprule
Stage & What is simulated & Calibration basis & Independently validated quantities & Common residual errors \\\midrule
Hand--object + actuator dynamics & Rigid contact, friction, joint servos, latency, backlash, torque saturation & System identification, domain-randomization ranges & Object trajectory, contact timing, joint tracking error & Friction/soft-contact model errors; unmodeled actuator dynamics \\
Sensing-layer mechanics & Elastomer/soft-skin deformation under load & Material parameters + geometry; finite-element or simplified elastic model & Surface deformation, indentation depth under known loads & Material nonlinearity, viscoelasticity, hysteresis; loads beyond calib.\ range \\
Signal generation & Optical imaging or capacitive/piezoresistive/etc.\ electrical response & Lighting/camera and electrode/transduction models; fit to real signals & Sim--real signal gap, same load & Device variation; noise, drift, temperature \\
Estimation + control & Contact/force est.\ from signals + decisions & Load--signal map calib. & Est.\ error: normal force, shear magnitude, signed tangential components; closed-loop task metrics & Est.\ error propagating to control; task success masking est.\ bias \\
\bottomrule
\end{tabularx}
\tabnote{a) Evidence is not interchangeable across stages. A work need not cover all stages but should name those its task depends on and report calibration basis, validated quantities and residual errors per stage. calib.\ calibration; est.\ estimation.}
\end{table}

\subsection{Hand--Body Coordination on Humanoid Robots}

Humanoid robots are the most important carriers of dexterous hands and have the most complete body-side hierarchy: whole-body teleoperation and imitation learning already drive Unitree H1 and G1 with dexterous hands~\cite{he2024omnih2o,fu2024humanplus,li2025amo,ben2025homie}, and $\Psi_0$ and Helix~02 achieve language-driven long-horizon loco-manipulation~\cite{wei2026psi0,figure2026helix02}; yet in these systems the body side has its own System~0, while finger targets are mostly given directly by the upper-layer policy and executed by position controllers. Complementing ``differences from humanoid whole-body control'' in Section~\ref{sec:form-dynamics}, we note that the System~0 of a humanoid robot comprises two parts that must stay consistent, a controller that maintains body balance and one that maintains the grasp: when a held object accelerates with the body, the required resultant contact force changes; when both hands hold one object, their forces jointly determine its resultant wrench, and components that cancel at the object still change the internal grasp forces~\cite{bicchi1994forces}. Work on driving dexterous hands atop whole-body controllers and compensating body balance for hand loads has emerged~\cite{he2024omnih2o,ben2025homie,li2025amo,he2025viral,pudasaini2026fame,li2026coordex}, but hand-side contact control and body-side load compensation are still studied separately, and no integrated System~0 for humanoid dexterous hands has been evaluated on tasks requiring ``maintaining the grasp, moving the object and keeping balance at the same time''.

\section{Data Collection and Data Engines}
\label{supp:s4}

This section supplements Section~\ref{sec:data}: it compares collection routes and representative systems for dexterous data, adds the computational cost of physics-aware retargeting and representative works for each layer's data sources, and uses a data engine to show how the stages connect.
\subsection{Collection Routes and Collection Systems}
\label{supp:collection}

Consistent with Section~\ref{sec:data-routes}, collection routes are best distinguished by where physical interaction occurs: when a human manipulates objects directly, the human-side contact is recorded; in teleoperation, the robot's own response is recorded; mechanically aligned demonstration moves the human--robot hand correspondence into the mechanism; in kinesthetic demonstration, the operator directly guides the robot hand into contact with objects while the robot records motion and touch synchronously (e.g., KineDex~\cite{zhang2025kinedex}), so the recorded contact is again robot-side. Table~\ref{tab:collection} lists representative collection systems by workflow, with device form in a separate column: the same device (e.g., an exoskeleton) can serve both real-time teleoperation and demonstration without a robot, so devices should not be classified by appearance. If System~0 corrects the operator's commands from robot feedback during collection (Section~\ref{sec:s0-compliance}), the original reference, the corrected command sent and the actual state should all be recorded, so that later learning can separate operator intent, controller intervention and actual execution outcomes.

\begin{table}[tp]
\caption{Representative dexterous data collection systems, grouped by collection workflow\textsuperscript{a)}}
\label{tab:collection}
\scriptsize
\setlength{\tabcolsep}{3pt}
\begin{tabularx}{\textwidth}{@{}Q{28mm}cQ{23mm}Zccccc@{}}
\toprule
System & Year & Device form & Hand motion capture & \makecell{Real-time\\drive} & \makecell{Feels\\contact} & \makecell{Records\\contact} & \makecell{No\\robot} & \makecell{In the\\wild} \\\midrule
\multicolumn{9}{@{}l}{\textit{Direct human collection}} \\
DexCap~\cite{wang2024dexcap} & 2024 & Glove & Portable mocap glove + cameras & \xmark & \cmark & \xmark & \cmark & \cmark \\
DexWild~\cite{tao2025dexwild} & 2025 & Wearable & Wearable hand tracking & \xmark & \cmark & \xmark & \cmark & \cmark \\
OSMO~\cite{yin2025osmo} & 2025 & Tactile glove & Tactile glove + existing hand tracking & \xmark & \cmark & \cmark & \cmark & \cmark \\
EgoExplorer~\cite{zhou2026egoexplorer} & 2026 & Glove + wearable & Data glove + whole-body tracking + egocentric video & \xmark & \cmark & \cmark & \cmark & \cmark \\
\midrule
\multicolumn{9}{@{}l}{\textit{Real-time teleoperation}} \\
DexPilot~\cite{handa2019dexpilot} & 2019 & Vision & Markerless cameras, bare hand & \cmark & \xmark & \xmark & \xmark & \xmark \\
AnyTeleop~\cite{qin2023anyteleop} & 2023 & Vision & Camera hand-pose estimation & \cmark & \xmark & \xmark & \xmark & \xmark \\
OPEN TEACH~\cite{iyer2024open} & 2024 & VR & VR headset hand tracking & \cmark & \xmark & \xmark & \xmark & \xmark \\
Bunny-VisionPro~\cite{ding2024bunny} & 2024 & VR & VR headset hand tracking & \cmark & \cmark\textsuperscript{b)} & \xmark & \xmark & \xmark \\
ACE~\cite{yang2024ace} & 2024 & Exoskeleton & Hand camera + exoskeleton & \cmark & \xmark & \xmark & \xmark & \xmark \\
DOGlove~\cite{zhang2025doglove} & 2025 & Force-feedback glove & 21-DoF mocap glove & \cmark & \cmark\textsuperscript{b)} & \xmark & \xmark & \xmark \\
\midrule
\multicolumn{9}{@{}l}{\textit{Mechanically aligned demonstration (no robot)}} \\
DexUMI~\cite{xu2025dexumi} & 2025 & Exoskeleton & Fit to target-hand kinematics & \xmark & \cmark & \cmark & \cmark & --- \\
DEXOP~\cite{fang2025dexop} & 2025 & Exoskeleton & Passive, mechanically coupled to robot fingers & \xmark & \cmark & \cmark & \cmark & \cmark \\
DexEXO~\cite{zhu2026dexexo} & 2026 & Exoskeleton & Appearance + kinematics aligned & \xmark & \cmark & \xmark & \cmark & \cmark \\
GEAR\newline DexUMI~\cite{nvidiagear2026dexumi} & 2026 & Exoskeleton & Bimanual, target-hand kinematics; 15 joint encoders/hand & \xmark & \cmark & \cmark & \cmark & --- \\
\midrule
\multicolumn{9}{@{}l}{\textit{Kinesthetic demonstration (robot present)}} \\
KineDex~\cite{zhang2025kinedex} & 2025 & Robot itself & Operator hand-guides robot hand & \cmark & \cmark & \cmark & \xmark & \xmark \\
\bottomrule
\end{tabularx}
\tabnote{a) Real-time drive: robot driven live. No robot: none needed. Feels contact: direct collection, own hand; teleoperation, only via haptic/force feedback. Records contact: touch/pressure/force logged in sync. ``---'' not reported or N/A. mocap: motion capture. b) Robot contact rendered by feedback device.}
\end{table}

\lead{Direct human collection} is cheapest per unit time and needs no robot, so it most easily covers diverse scenes and behaviors. Portable motion capture~\cite{wang2024dexcap}, in-the-wild collection devices co-trained with robot data~\cite{tao2025dexwild}, tactile gloves~\cite{yin2025osmo}, and wearable observation systems that record egocentric video, whole-body motion, finger joints and touch on one clock~\cite{zhou2026egoexplorer} all fall into this category. However, such contact data can serve System~0 only through human--robot tactile alignment~\cite{wi2026tactalign,chen2026tacross}.

\textbf{In real-time teleoperation}, the robot's real-time response checks whether a geometrically plausible demonstration actually forms the intended grasp. A typical setup pairs a wrist tracker with a data glove: the tracker locates the hand in the workspace, and the glove resolves finger motion relative to the hand. Vision-based systems need only cameras~\cite{handa2019dexpilot,qin2023anyteleop}; VR interfaces~\cite{iyer2024open,ding2024bunny} and exoskeletons or force-feedback gloves~\cite{yang2024ace,zhang2025doglove} trade higher setup cost for accuracy. However, unless the interface renders the robot's contacts, the operator cannot perceive them, so the contact information System~0 needs is largely missing from teleoperation data. The assisted teleoperation and shared autonomy of Section~\ref{sec:s0-compliance} are System~0 instances that fill this gap at the collection end.

\lead{Mechanically aligned demonstration} solves the human--robot correspondence problem by mechanism design: DexUMI fits the exoskeleton to the target hand's kinematics~\cite{xu2025dexumi}, DEXOP couples human and robot fingers through a passive exoskeleton~\cite{fang2025dexop}, and DexEXO drives a passive hand that matches the deployed hand in appearance and kinematics~\cite{zhu2026dexexo}. GEAR DexUMI, an extension of DexUMI, shows that mechanically aligned demonstrations can support post-training transfer of pretrained models: GR00T 2, post-trained for the task only on such demonstrations, transferred to the XHAND1 Pro-U~\cite{nvidiagear2026dexumi,nvidia2026gr00t2}. The experiment adopts the Adaptive Compliance Policy (ACP), converting recorded fingertip forces and motion offline into stiffness and virtual-target labels for learning compliant actions; these labels serve only as action supervision during training and should be distinguished from configurations in which the deployed policy takes real-time force feedback as input. Mechanical alignment imposes kinematic constraints on motion already at collection, but cannot guarantee that the robot can bear the demonstrated loads, and nominally identical devices drift with their load history.

\lead{Calibration and timing.} Whatever the route, calibration and time synchronization directly determine data usability. The two kinds of calibration serve different ends: the tracker-to-hand and tracking-frame-to-robot transforms determine the wrist target, while hand-shape calibration and retargeting determine the finger targets. Even with accurate finger joint estimates, a misaligned wrist tracker offsets every fingertip. Timestamps matter most at contact transitions: if a finger-closing action is paired with an image captured after contact, the state it assumed has already changed.

\subsection{Physics-Aware Retargeting}
\label{supp:retarget}

Section~\ref{sec:data-retarget} introduced physics-aware retargeting; here we add its computational cost and acceleration methods. These methods solve each trajectory separately, so their cost grows linearly with data volume. GNR trains a flow-matching model conditioned on human hand motion on a few feasible trajectories from MPC, turning retargeting into sampling: on out-of-distribution objects and motions from HOT3D, it reaches 56.2\% success with about 8.5\% of MPC's samples (27.2\% for DIAL-MPC, which supplied the training trajectories), and is used to generate 223k DG-5F trajectories with contact-force labels; these results are so far validated only in simulation~\cite{gao2026gnr}.

\subsection{Data Sources for Each Layer}
\label{supp:datamatrix}

Section~\ref{sec:data-matrix} discussed the role of each data type layer by layer. As a supplement, Table~\ref{tab:datamatrix} summarizes which data sources currently supervise each layer, listing representative works in each cell.

\begin{table}[tp]
\caption{Data sources for each layer (shaded cells mark gaps)}
\label{tab:datamatrix}
\scriptsize
\setlength{\tabcolsep}{3pt}
\begin{tabularx}{\textwidth}{@{}Q{13mm}>{\hsize=1.22\hsize}Z>{\hsize=1.1\hsize}Z>{\hsize=1.0\hsize}Z>{\hsize=0.86\hsize}Z>{\hsize=0.82\hsize}Z@{}}
\toprule
 & Simulation & Teleoperation & Sensorized human collection & Human video & Generative and world models \\\midrule
\textcolor{stwo}{\textbf{System~2}} & Reward + task synthesis~\cite{ma2023eureka,jing2025humanoidgen} & Cross-embodiment pretraining~\cite{bjorck2025gr00t,wen2025dexvla} & Step-annotated wearable recordings (dataset)~\cite{zhou2026egoexplorer} & Egocentric pretraining~\cite{zheng2026egoscale,zhang2026unidex,luo2025being} & World models + video rollouts~\cite{gao2026dreamdojo,goswami2025world} \\
\textcolor{sone}{\textbf{System~1}} & Synthetic grasps~\cite{wang2022dexgraspnet,chen2025dexonomy}; demo generation~\cite{jiang2025dexmimicgen,ye2025dex1b} & Teleoperated imitation + real-robot post-training~\cite{arunachalam2022dexterous,ding2024bunny,ankile2025residual} & Motion capture + wearables~\cite{wang2024dexcap,tao2025dexwild}; aligned exoskeletons~\cite{xu2025dexumi} & Video-to-policy~\cite{qin2021dexmv,lum2025crossing}; hand-trajectory prediction~\cite{hoque2025egodex} & Video-generated data augmentation~\cite{jang2025dreamgen} \\
\textcolor{szero}{\textbf{System~0}} & In-hand policies~\cite{openai2018dexterous,qi2022hand}; reusable hand controllers~\cite{yin2025dexteritygen,li2026teledexter}; trajectory-optimization data~\cite{yang2025physics}; physics-based retargeting data~\cite{gao2026gnr}; tactile simulation~\cite{zhao2026closing} & Tactile-rich robot data~\cite{niu2026trex}; force-aware teleoperation~\cite{yuan2026force}; SharpaDex teleoperation dataset with contact~\cite{sharpa2026sharpadex} & Tactile gloves + alignment~\cite{yin2025osmo,wi2026tactalign,chen2026tacross} & \cellcolor{black!8}Gap: video has no force/touch & \cellcolor{black!8}Gap: no generative model of contact forces yet \\
\bottomrule
\end{tabularx}
\end{table}

\subsection{Case Study: A Data Engine for Dexterous Hands}

\begin{figure}[tp]
\centering
\begin{adjustbox}{max width=\linewidth}\begin{tikzpicture}[font=\scriptsize, node distance=0.22cm,
  st/.style={draw=black!55, fill=black!3, rounded corners=2pt, align=flush center, text width=2.85cm, minimum height=2.35cm, inner xsep=2pt, inner ysep=4pt},
  ly/.style={draw=#1, fill=#1!10, rounded corners=2pt, align=flush center, text width=2.85cm, minimum height=1.2cm, inner xsep=2pt, inner ysep=4pt, font=\scriptsize},
  arr/.style={-{Stealth[length=2mm]}, line width=0.6pt, black!55}]
\node[st] (c) {\textbf{Collection}\\[1pt]Human video; data gloves; wearables; teleoperation};
\node[st, right=of c] (s) {\textbf{Sync \& calibration}\\[1pt]Shared clock; wrist + hand calibration; step labels};
\node[st, right=of s] (r) {\textbf{Reconstruction \& retargeting}\\[1pt]Hand + body + object; physics-aware retargeting};
\node[st, right=of r] (v) {\textbf{Physical validation}\\[1pt]Sim tracking; drop / repair infeasible contacts};
\node[st, right=of v] (a) {\textbf{Augmentation}\\[1pt]Real$\to$sim$\to$real; demo generation};
\node[ly=stwo, below=0.6cm of s] (l2) {\textbf{System~2}: task structure \& language};
\node[ly=sone, below=0.6cm of r] (l1) {\textbf{System~1}: executable robot actions};
\node[ly=szero, below=0.6cm of v] (l0) {\textbf{System~0}: contact-\\consistent motion};
\node[st, below=0.55cm of l1, text width=9.4cm, minimum height=0.62cm, fill=black!6] (d) {\textbf{Deployment \& logging}: failures, human interventions, contact events $\to$ back to collection};
\draw[arr] (c) -- (s); \draw[arr] (s) -- (r); \draw[arr] (r) -- (v); \draw[arr] (v) -- (a);
\draw[arr, stwo] (s) -- (l2); \draw[arr, sone] (r) -- (l1); \draw[arr, szero] (v) -- (l0);
\draw[arr] (a.south) |- (d.east);
\draw[arr] (l1) -- (d);
\draw[arr] (d.west) -| (c.south);
\end{tikzpicture}\end{adjustbox}
\caption{A data engine for dexterous hands. Each stage provides supervision for a different layer: synchronized recordings with task annotations serve System~2, retargeted actions serve System~1, and physically validated, contact-consistent motion serves System~0; deployment logs close the loop.}
\label{fig:engine}
\end{figure}
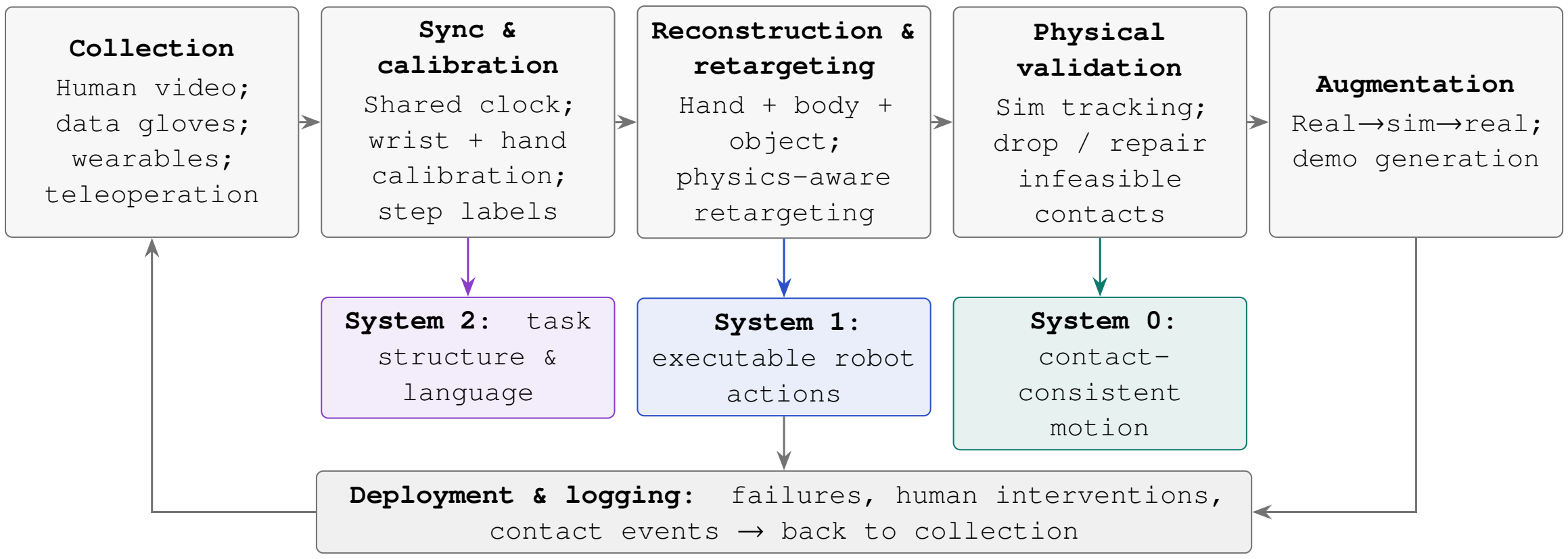

Fig.~\ref{fig:engine} uses a data engine to show how the above collection, retargeting and verification stages form a pipeline that continuously produces data for all three layers (the figure separates collection from synchronization and calibration). Its stages are: (1) \emph{collection on one clock}: human recordings supervise Systems~1 and~2 and serve System~0 indirectly through human--robot alignment; wearable systems that synchronously record video, body, fingers and touch~\cite{zhou2026egoexplorer} capture all these signals in one session; (2) \emph{reconstruction and retargeting}: human motion is converted into robot motion using the target hand's model and contact terms; (3) \emph{physics verification}: retargeted motion is replayed in simulation by a cooperative tracking controller, and segments whose contacts cannot be reproduced are discarded or repaired; TeleDexter-style controllers~\cite{li2026teledexter} and physics-aware retargeting~\cite{pan2025spider} act as data filters here, and retargeting methods that amortize per-trajectory solving with generative models reduce the cost~\cite{gao2026gnr}; (4) \emph{augmentation}: real-to-sim-to-real engines calibrate simulation with measured geometry and dynamics to multiply verified demonstrations, while demonstration generators mainly target rigid-body tasks~\cite{jiang2025dexmimicgen,xue2025demogen}; (5) \emph{deployment and logging}: real-robot post-training and finger-level repair~\cite{li2026redex} produce especially valuable data on the current system's failures, annotated with the contact events that caused them.

\section{Evaluation and Reporting}
\label{supp:s5}
\begin{figure}[tp]
\centering
\begin{adjustbox}{max width=\linewidth}\begin{tikzpicture}[font=\scriptsize,
  L/.style={draw=#1, fill=#1!8, rounded corners=2pt, line width=0.6pt, text width=1.45cm, align=flush center, minimum height=0.75cm},
  M/.style={draw=black!35, fill=white, rounded corners=2pt, text width=6.55cm, align=flush left, minimum height=1.95cm, inner xsep=3pt, inner ysep=5pt, anchor=west},
  V/.style={draw=black!45, dashed, rounded corners=2pt, text width=2.1cm, align=flush center, minimum height=0.75cm, fill=black!3},
  arr/.style={-{Stealth[length=1.6mm]}, line width=0.55pt, black!55}]
\node[font=\footnotesize\bfseries] at (4.35,4.35) {(a) Per-layer metrics};
\node[L=stwo] (e2) at (0.85,3.1) {System~2};
\node[L=sone] (e1) at (0.85,0.8) {System~1};
\node[L=szero] (e0) at (0.85,-1.6) {System~0};
\node[M] at (1.85,3.1) {Instruction / task generalization; object, part + skill selection correctness; \textbf{share of commands executable by lower layers}};
\node[M] at (1.85,0.8) {Success across object instances + categories; robustness to pose / appearance / dynamics shift; data efficiency; cross-embodiment transfer};
\node[M] at (1.85,-1.6) {Disturbance + slip recovery; force-tracking error, peak contact force; stability under degraded commands; contact-to-response latency; robustness to object-state estimation error};
\node[font=\footnotesize\bfseries] at (12.8,4.35) {(b) Interface-swap tests};
\foreach \n/\t [count=\k] in {a/Teleoperator, b/Imitation policy, c/{VLA / WAM}} {
  \node[V] (u\n) at (10.3+2.5*\k-2.5,3.25) {\t};
}
\node[L=szero, text width=7.0cm] (sx) at (12.8,1.75) {Same System~0 controller};
\foreach \n in {a,b,c} \draw[arr] (u\n) -- (u\n |- sx.north);
\node[V] (h1) at (11.4,0.3) {Hand A};
\node[V] (h2) at (14.2,0.3) {Hand B};
\draw[arr] (sx.south -| h1) -- (h1); \draw[arr] (sx.south -| h2) -- (h2);
\node[text=black!65, text width=7.0cm, align=flush center, anchor=north] at (12.8,-0.4) {Fix one layer, swap neighbor / hardware: performance holds $\to$ interface composable. Likewise: fix System~1, swap System~0 controller.};
\end{tikzpicture}\end{adjustbox}
\caption{Per-layer and per-interface evaluation. (a) Metrics that isolate the contribution of each layer; (b) interface-swap tests\rev{ that check interface composability}.}
\label{fig:eval}
\end{figure}
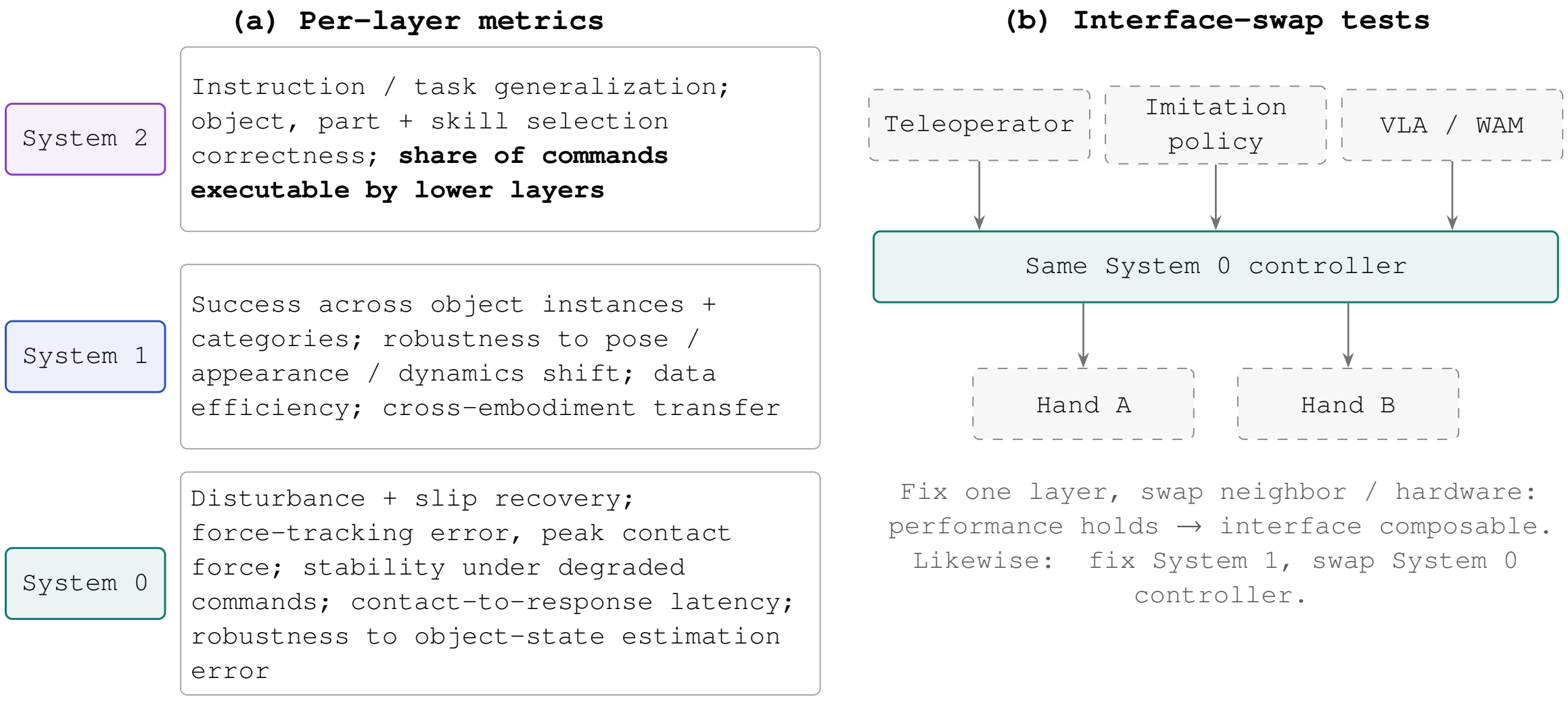

This section covers evaluation, whose layer-wise requirements the main text only outlines in Section~\ref{sec:next-essentials}. We first summarize multi-fingered hand benchmarks and layer-wise metrics, then discuss differences in evaluation endpoints and interface-level evaluation, and finally give a reporting checklist.
\subsection{Dexterous Manipulation Benchmarks and Layer-Wise Evaluation}
\label{supp:bench}

Evaluation is the least standardized part of dexterous manipulation research. Most papers report task success on their own hardware and tasks, which conflates the contributions of the three layers and hinders cross-paper comparison. A prior review advocates multi-dimensional evaluation of dexterity with dedicated benchmarks~\cite{shilati2026benchmarking}. Table~\ref{tab:benchmarks} lists benchmarks for multi-fingered dexterous hands. Early in-hand and bimanual reinforcement learning benchmarks in effect test task-specific System~0, newer multi-task and multi-embodiment benchmarks mainly evaluate System~1, and a few have begun to include language and task reasoning. Large-scale benchmarks from the second half of 2026 show that VLAs, WAMs and general-purpose foundation models alike are far from saturating benchmarks on dexterous-hand tasks: the best VLA on BiDex-100 achieves under 6\% success out of distribution~\cite{wang2026bidex100}; on the HandsOn Core-50 task set, the best multi-task policy, OpenWAM, reaches 29.1\%, while GPT-6 Astra, without fine-tuning or demonstrations, reaches only 5.2\% (under not entirely identical evaluation conditions)~\cite{luo2026handson}. However, no benchmark yet evaluates a reusable System~0 or inter-layer interfaces.

\begin{table}[tp]
\caption{Overview of dexterous manipulation benchmarks (multi-fingered hands only)\textsuperscript{a)}}
\label{tab:benchmarks}
\scriptsize
\setlength{\tabcolsep}{3pt}
\begin{tabularx}{\textwidth}{@{}Q{35mm}cZcccccc@{}}
\toprule
Benchmark & Year & Dexterous hand & Real & \makecell{Bi-\\manual} & \makecell{Multi-\\hand} & \makecell{Long-\\horizon} & \makecell{Whole-\\body} & \makecell{Main\\layer} \\\midrule
Shadow Hand tasks~\cite{plappert2018multi} & 2018 & Shadow & \xmark & \xmark & \xmark & \xmark & \xmark & S0 \\
ROBEL~\cite{ahn2019robel} & 2019 & D'Claw (3-finger) & \cmark & \xmark & \xmark & \xmark & \xmark & S0 \\
In-hand benchmark~\cite{cruciani2020benchmarking} & 2020 & Any (e.g., Allegro, YuMi gripper) & \cmark & \xmark & \cmark & \xmark & \xmark & S0, S1 \\
TriFinger~\cite{funk2021benchmarking} & 2021 & TriFinger (3-finger) & \cmark & \xmark & \xmark & \xmark & \xmark & S0, S1 \\
Bi-DexHands~\cite{chen2022human} & 2022 & Shadow$\times$2 & \xmark & \cmark & \xmark & \xmark & \xmark & S0, S1 \\
DexArt~\cite{bao2023dexart} & 2023 & Allegro & \xmark & \xmark & \xmark & \xmark & \xmark & S1 \\
HumanoidBench~\cite{sferrazza2024humanoidbench} & 2024 & Shadow$\times$2 (H1) & \xmark & \cmark & \pmark & \cmark & \cmark & S0$\sim$S2 \\
RGMC in-hand track~\cite{yu2025robotic} & 2025 & Any & \cmark & \xmark & \cmark & \xmark & \xmark & S0, S1 \\
DexJoCo~\cite{wang2026dexjoco} & 2026 & Allegro & \xmark & \pmark & \xmark & \cmark & \xmark & S1, S2 \\
DexJoCo-X~\cite{jiang2026dexjoco} & 2026 & 7 hands & \xmark & \pmark & \cmark & \pmark & \xmark & S1 \\
DexVerse~\cite{yao2026dexverse} & 2026 & 6 hands & \xmark & \pmark & \cmark & \cmark & \xmark & S1, S2 \\
DexBioLab~\cite{wu2026autobio} & 2026 & Wuji, XHAND1, Shadow & \pmark & \pmark & \cmark & \pmark & \xmark & S1, S2 \\
POMDAR~\cite{liconti2026pomdar} & 2026 & ORCA (4 DoF configs) & \cmark & \xmark & \pmark & \xmark & \xmark & Hardware, S0 \\
TactiDex~\cite{ni2026tactidex} & 2026 & Inspire$\times$2 & \pmark & \cmark & \xmark & \cmark & \xmark & S0, S1 \\
Bench2Dex~\cite{yang2026bench2dex} & 2026 & 12 hands (Sharpa, Allegro, LEAP, Shadow, etc.) & \xmark & \cmark & \cmark & \cmark & \xmark & S1 \\
BiDex-100~\cite{wang2026bidex100} & 2026 & Sharpa$\times$2 & \xmark & \cmark & \xmark & \cmark & \pmark & S1, S2 \\
HandsOn~\cite{luo2026handson} & 2026 & 6 hands (Wuji, Sharpa, etc.) & \pmark & \cmark & \cmark & \pmark & \xmark & S1, S2 \\
DexHoldem~\cite{chen2026dexholdem} & 2026 & Shadow & \cmark & \xmark & \xmark & \cmark & \xmark & S2 \\
KaRMA~\cite{peticco2026karma} & 2026 & 16 hands (14 robot + 2 human models; kinematic analysis) & --- & --- & \cmark & --- & --- & Hardware \\
\bottomrule
\end{tabularx}
\tabnote{a) Main layer: layer mainly measured. \cmark{} yes, \xmark{} no, \pmark{} some tasks/optional, ``---'' N/A. Real: physical-hand evaluation (\pmark{} qualitative demos or some tasks only); Whole-body: torso or mobile-base coordination beyond the arms, regardless of real-robot evaluation.}
\end{table}

\lead{Layer-wise evaluation.} Where feasible, we recommend metrics that isolate each layer's contribution:
\begin{itemize}
\item[(1)] \textbf{System~0}: recovery from external disturbances and slip; force tracking error and peak contact force; stability under degraded upstream commands (e.g., DexFLEX~\cite{wan2026dexflex}); latency from contact event to response; robustness to errors in object-state observation (pose noise, occlusion).
\item[(2)] \textbf{System~1}: success rates across object instances and categories; robustness to shifts in pose, appearance and dynamics; data efficiency; cross-embodiment transfer.
\item[(3)] \textbf{System~2}: instruction and task generalization; correctness of the selected objects, parts and skills; feasibility of issued commands, i.e., the fraction the lower layers can execute.
\item[(4)] \textbf{Interfaces}: performance after replacing one layer with another implementation, e.g., the same System~1 policy running on two System~0 controllers, or the same System~0 controller taking commands from teleoperation, an imitation-learning policy and a VLA/WAM. DexFLEX's evaluation in degraded-command simulation, real-robot shared control (teleoperation) and visuomotor policy learning~\cite{wan2026dexflex}, and TeleDexter's use of one controller for both teleoperation and autonomous policy training~\cite{li2026teledexter}, are early examples.
\end{itemize}

\lead{Evaluating reusability.} For the reusable System~0 discussed in Section~\ref{sec:s0-reuse}, reusability should be evaluated with fixed controller weights on unseen references, changed contact targets and external disturbances, with execution quality measured by task completion rate, drops, collisions and correction magnitude. Transfer to new objects or embodiments also requires examining differences in geometry, physical properties and actuation. In a full arm--hand system, evaluation should also cover arm reachability, torque limits, table and self-collisions, and hand--object and object--environment contacts.

\subsection{Evaluation Endpoints and Interface-Level Evaluation}
\label{supp:eval}

System~0 and System~1 studies report rotation completion, progress along demonstrated tool trajectories, insertion success rate, task completion scores and cumulative success over a sequence, with different dexterous hands, arms, cameras, objects and numbers of trials. The conclusions a study's primary metric can support are often narrower than its claims. For example, task progress counted by demonstrated object poses reached does not measure whether a hammer has driven in a nail~\cite{kedia2026simtoolreal}. Evidence for a complete task requires grasp acquisition, contact transitions, manipulation and recovery to succeed together under a declared protocol, with the cost of the human assistance required also reported.

An end-to-end failure may stem from a wrong semantic decision, a wrong skill action or a slipping contact; only by fixing the other layers and replacing one (Fig.~\ref{fig:eval}(b)) can one tell where an improvement comes from and test whether inter-layer interfaces truly compose.

\subsection{Reporting Checklist}
\label{supp:checklist}

To make results comparable across works, we recommend that dexterous manipulation papers report the following (Section~\ref{supp:drive} gives the rationale for item (3)):
\begin{itemize}
\item[(1)] \textbf{Initial condition}: whether the object starts on the table, in the palm, or is handed over;
\item[(2)] \textbf{Endpoint}: the pose reached, the effect achieved (nail driven in, cap unscrewed), or both;
\item[(3)] \textbf{System~0 configuration}: control mode, gains, torque or current limits, and loop rates;
\item[(4)] \textbf{Signals actually used by the policy}, as distinct from the sensors the hand provides;
\item[(5)] \textbf{Assistance}: who is in control in each time segment in shared or assisted settings;
\item[(6)] \textbf{Trial protocol}: trials per condition, object instances, and how failures and timeouts are counted, with blind evaluation and statistical confidence~\cite{tri2025lbm}.
\end{itemize}

\end{document}